\PassOptionsToPackage{table}{xcolor}

\documentclass{article}
\usepackage{iclr2027_conference,times}

\usepackage{bm}

\usepackage[utf8]{inputenc}
\usepackage[T1]{fontenc}

\usepackage{amsmath}
\usepackage{amssymb}
\usepackage{amsfonts}
\usepackage{mathtools}
\usepackage{amsthm}
\usepackage{thmtools}
\usepackage{nicefrac}

\usepackage{graphicx}
\usepackage{caption}
\usepackage{float}
\usepackage{placeins}
\usepackage{adjustbox}
\usepackage{wrapfig}


\usepackage{booktabs}
\usepackage{multirow}
\usepackage{makecell}
\usepackage{array}
\usepackage{tabularx}
\usepackage{longtable}
\usepackage{ragged2e}
\usepackage{xcolor}

\usepackage{algorithm}
\usepackage{algpseudocode}

\usepackage{microtype}

\usepackage{hyperref}
\usepackage{url}
\usepackage{cleveref}

\hypersetup{
    pdftitle={Do What You Say: Towards Verifiable Reasoning for Scientific Editing},
    pdfauthor={Tianle Zhang, Wanlong Fang, Jiaqi Zhu, Wen Tao, Ying-Peng Tang, Alvin Chan},
    colorlinks=true,
    linkcolor=blue!55!black,
    citecolor=teal!80!black,
    urlcolor=blue!65!black,
}
\crefname{figure}{Figure}{Figures}
\Crefname{figure}{Figure}{Figures}
\crefname{appendix}{Appendix}{Appendices}
\Crefname{appendix}{Appendix}{Appendices}

\theoremstyle{remark}

\title{Do What You Say: Towards Verifiable\\Reasoning for Scientific Editing}

\author{Tianle Zhang$^{1}$, Wanlong Fang$^{2,1}$, Jiaqi Zhu$^{1}$, Wen Tao$^{1}$ \\
\textbf{Ying-Peng Tang$^{1}$, Alvin Chan$^{1,3,4}$} \\[2pt]
\small $^{1}$College of Computing and Data Science, Nanyang Technological University \\
\small $^{2}$Artificial Intelligence-X (AI-X) @ NTU, Interdisciplinary Graduate Programme, \\
\small \phantom{$^{2}$}Nanyang Technological University \\
\small $^{3}$Lee Kong Chian School of Medicine, Nanyang Technological University \\
\small $^{4}$Centre of AI in Medicine (C-AIM), Nanyang Technological University \\
\small Correspondence to: \texttt{tianle006@e.ntu.edu.sg},
\texttt{guoweialvin.chan@ntu.edu.sg}
}

\newcommand*{\TraceGitHubURL}{https://github.com/ztlmememe/TRACE}
\newcommand*{\TraceDataURL}{https://huggingface.co/datasets/tianle233/TRACE}
\newcommand*{\TraceHFURL}{https://huggingface.co/tianle233/TRACE}

\definecolor{TraceLink}{HTML}{005C96}
\newcommand*{\TraceLink}[2]{\href{#1}{\textcolor{TraceLink}{\textbf{#2}}}}

\iclrfinalcopy

\begin{document}

\maketitle

\begin{abstract}
Language models increasingly produce plans or rationales before their final
outputs to guide generation and support supervision. When these traces are used
for auditing or process supervision, a mismatch between their stated actions
and the final output creates a \emph{say--do gap}. Scientific editing provides
a concrete testbed for this problem because domain tools can check both the
requested outcome and the realized input--output transformation.
Yet free-form traces make
such comparison difficult because the claimed edit must first be interpreted
from prose.
We introduce \textbf{TRACE}, a structured reasoning-supervision framework that
makes the declared edit explicit and directly checkable. TRACE represents each
edit as a typed, replayable Goal--Local Edit--Safeguard contract constructed
from task-computable facts. Through supervised fine-tuning, models learn to
generate this contract before answering, while outcome-based reinforcement
learning further improves task performance.
Across three molecular editing benchmarks, TRACE consistently outperforms
matched answer-only and free-form reasoning baselines, with gains that persist
across model scales, backbones, and RL optimizers. On TOMG with Qwen3-1.7B,
TRACE improves the average success--similarity score by $11.6\%$ over matched
answer-only training. TRACE also makes agreement between stated and realized
edits directly auditable. Controlled interventions provide evidence that the
input-specific Local Edit carries most of the action-relevant signal, while the
full contract performs best. The resulting verifier further improves say--do
consistency through process supervision and enables reference-answer-free
Best-of-$N$ selection that improves both editing performance and trace--answer
consistency. Beyond molecular editing, TRACE extends to RNA codon optimization
and reaction repair, demonstrating broader applicability to scientific editing.
\par\noindent We have released our \TraceLink{\TraceGitHubURL}{code},
\TraceLink{\TraceDataURL}{datasets}, and
\TraceLink{\TraceHFURL}{model checkpoints}.
\end{abstract}

\section{Introduction}
\label{sec:introduction}

Language models are increasingly used to solve complex tasks by producing
plans or rationales before their final outputs, both to guide the answer and to
support inspection and supervision
~\citep{lightman2023letsverifystepstep,Guo_2025}.
When these traces are used for auditing or process supervision, it matters
whether their stated actions are reflected in the final output
~\citep{turpin2023languagemodelsdontsay}.
Scientific editing provides a particularly suitable setting for studying this
question because models operate on structured objects, allowing the stated
transformation to be compared directly with the change realized in the final
output
~\citep{fang2024molinstructions,Li2023.09.09.556981,
ye2023drugassistlargelanguagemodel}.
Recent LLM-based scientific editors broadly follow two approaches. Answer-only methods generate the edited object directly, with training
and evaluation centered on the final output
~\citep{li2026speaktostructureevaluatingllmsopendomain,
dey2025gellmogeneralizinglargelanguage}.
They provide no explicit intermediate edit claim for process-level auditing or
supervision. Methods with free-form reasoning instead generate a trace before
the edited object
~\citep{li2026referenceguidedpolicyoptimizationmolecular}.
These traces can state a proposed edit, but the final object may not realize it
~\citep{yu2026outcomerewardsguaranteeverifiable}.

We refer to a mismatch between the stated edit and the realized change as the
\emph{say--do gap}.
Final-output evaluation alone cannot reveal this gap: it can determine whether
the edited object succeeds, but not whether it realizes the edit stated in the
trace.
Process rewards and LLM graders can assess the reasoning text
~\citep{lightman2023letsverifystepstep,gunjal2026rubricsrewards}, but free-form
edit claims still require interpretation before they can be compared with the
realized change. What is missing is a task-grounded edit representation whose
claims can be checked directly against the generated object. Such a
representation would make say--do mismatches directly auditable while also
supporting process supervision during training and candidate selection at test
time.

\begin{figure}[t]
  \centering
  \includegraphics[width=0.98\linewidth]{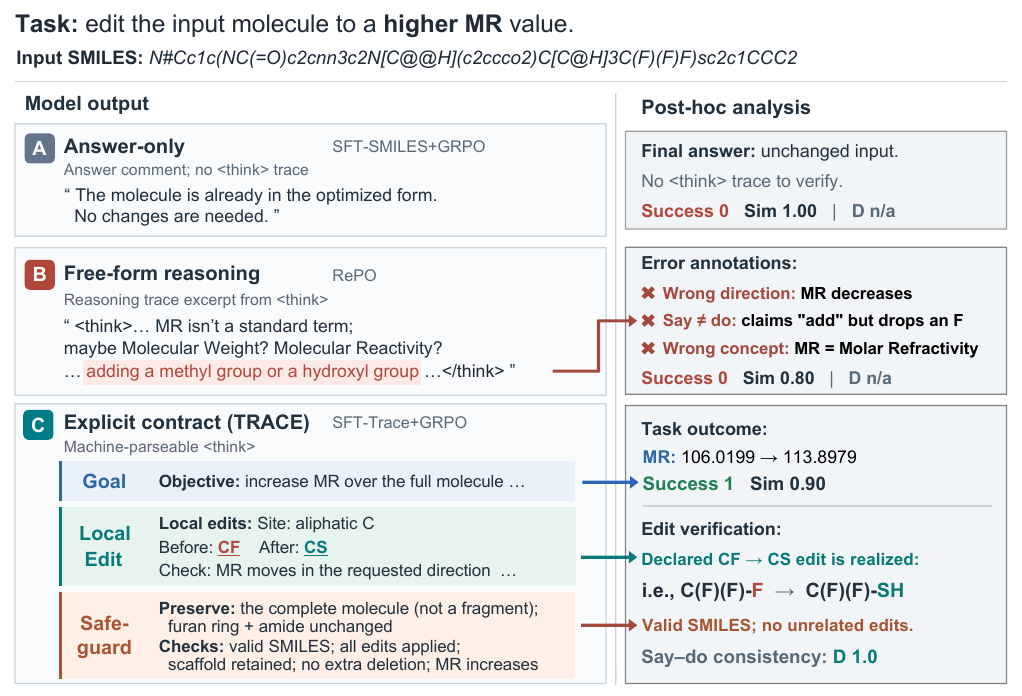}
\caption{\textbf{Comparison of trace--answer consistency.}
(A) Answer-only SFT-SMILES+GRPO provides no explicit trace and returns the input
unchanged. (B) RePO produces a free-form trace, but the final molecule does not
follow the stated edit and fails the task. (C) TRACE instead exposes a verifiable
edit claim that is realized in the final answer and successfully completes the
requested edit.}
  \label{fig:worked_example}
  \vspace{-15pt}
\end{figure}

Molecular editing provides a concrete setting in which such a representation
can be constructed and checked. Models are asked to improve a molecular
property or modify a functional group while preserving validity and similarity
to the parent molecule
~\citep{li2026speaktostructureevaluatingllmsopendomain,
dey2025gellmogeneralizinglargelanguage,
li2026referenceguidedpolicyoptimizationmolecular}, while task-specific tools can
characterize both the resulting properties and the realized structural changes.
\Cref{fig:worked_example} illustrates the say--do gap:
given the same editing query, the answer-only model makes no explicit edit
claim, while RePO~\citep{li2026referenceguidedpolicyoptimizationmolecular}
describes an addition but produces a molecule that instead loses a fluorine.
The question is therefore not simply whether the rationale is plausible, but
whether the final molecule actually carries out the stated edit.

To address this gap, we introduce \textbf{TRACE}, which represents the stated
edit as a structured contract that can be checked directly against the final
output. For each training pair, task-specific tools compare the input with the
reference answer and convert the resulting facts into a
Goal--Local Edit--Safeguard contract (\Cref{fig:pipeline}). Goal specifies the
requested objective, Local Edit records the input-specific transformation, and
Safeguard specifies preservation requirements. Through supervised fine-tuning (SFT), the model learns to generate this contract
before producing its answer, and reinforcement learning (RL) with outcome-only rewards further improves task performance.
At
evaluation, the same tools compare the generated contract with the actual
input--output change, directly exposing say--do mismatches without a reference
answer. The verifier supports auditing by default and can optionally provide
process feedback during training or guide candidate selection at test time.

Across three molecular editing benchmarks, TRACE consistently outperforms
matched answer-only and free-form reasoning baselines. On
TOMG~\citep{li2026speaktostructureevaluatingllmsopendomain} with Qwen3-1.7B,
TRACE improves the average success--similarity score by $11.6\%$ over the
answer-only baseline ($0.5762$ vs.\ $0.5165$) and substantially outperforms
RePO ($0.3184$). These gains persist across model scales, backbones, and RL
optimizers, and also extend beyond molecular editing to codon optimization and
reaction repair.

Beyond improving final outcomes, TRACE also makes the stated edits directly
auditable. Across all six TOMG subtasks, every TRACE output exposes a complete
contract, whereas RePO provides no native contract and only $13.9\%$ of its
outputs yield a correct coarse edit claim under permissive post-hoc parsing.
Controlled ablations and forced-prefix interventions suggest that the
input-specific Local Edit carries the main action signal, while the complete
contract performs best. Separate experiments demonstrate the utility of the
verifier beyond auditing: using it for process supervision improves say--do consistency, while
verifier-guided Best-of-$N$ selection approaches oracle outcome performance
with substantially higher trace--answer consistency.
We summarize our main contributions as follows:
\begin{itemize}

\item We introduce \textbf{TRACE}, a structured reasoning-supervision framework
for scientific editing that makes stated edits replayable and directly
checkable against the generated output.

\item TRACE improves performance across three molecular editing tasks, with
consistent gains across model scales, backbones, and RL optimizers. Its
extension to RNA codon optimization and reaction repair tasks further demonstrates
the framework's broader applicability.

\item Controlled interventions suggest that the input-specific Local Edit carries
the main action signal, while the full contract performs best. The
resulting verifier also supports direct auditing, process supervision, and
verifier-guided candidate selection.

\end{itemize}

\section{Method}
\label{sec:method}

\subsection{Preliminaries}
\label{sec:method:prelim}

We consider constrained editing over a task family $\tau$. An instance is
$e_i=(x_i,\mathbf{s}_i,\mathbf{c}_i,\mathbf{s}^{\star}_i)$, where $x_i$ is the
task context, $\mathbf{s}_i$ the input object, $\mathbf{c}_i$ the requested
change, and $\mathbf{s}^{\star}_i$ a reference edit used only during data
construction. Given $q_i=(x_i,\mathbf{s}_i,\mathbf{c}_i)$, the model generates
a trace--answer pair $(\hat{\mathbf{t}}_i,\hat{\mathbf{s}}_i)$.
The editing objective is to realize the requested change while preserving
task-relevant input content:
\begin{equation}
\label{eq:editing_problem}
\mathbf{s}^{\dagger}_i \in
\arg\max_{\mathbf{s}\in\mathcal{S}_{\tau}}
U_{\mathbf{c}_i}(\mathbf{s};\mathbf{s}_i)
\quad\text{s.t.}\quad
V_{\tau}(\mathbf{s})=1,
\quad
P_{\tau}(\mathbf{s},\mathbf{s}_i)\geq\delta_{\tau}.
\end{equation}
where $V_{\tau}$ tests validity, $U_{\mathbf{c}_i}$ measures satisfaction of
the requested change, $P_{\tau}$ measures preservation, and $\delta_{\tau}$ is
the required preservation threshold. For molecular editing, $\mathbf{s}$ is a
SMILES string, $V_{\tau}$ tests chemical validity, and $P_{\tau}$ is Tanimoto
similarity to the input.

\subsection{TRACE Framework}
\label{sec:method:trace}

\begin{figure}[t]
    \centering
    \includegraphics[width=\linewidth]{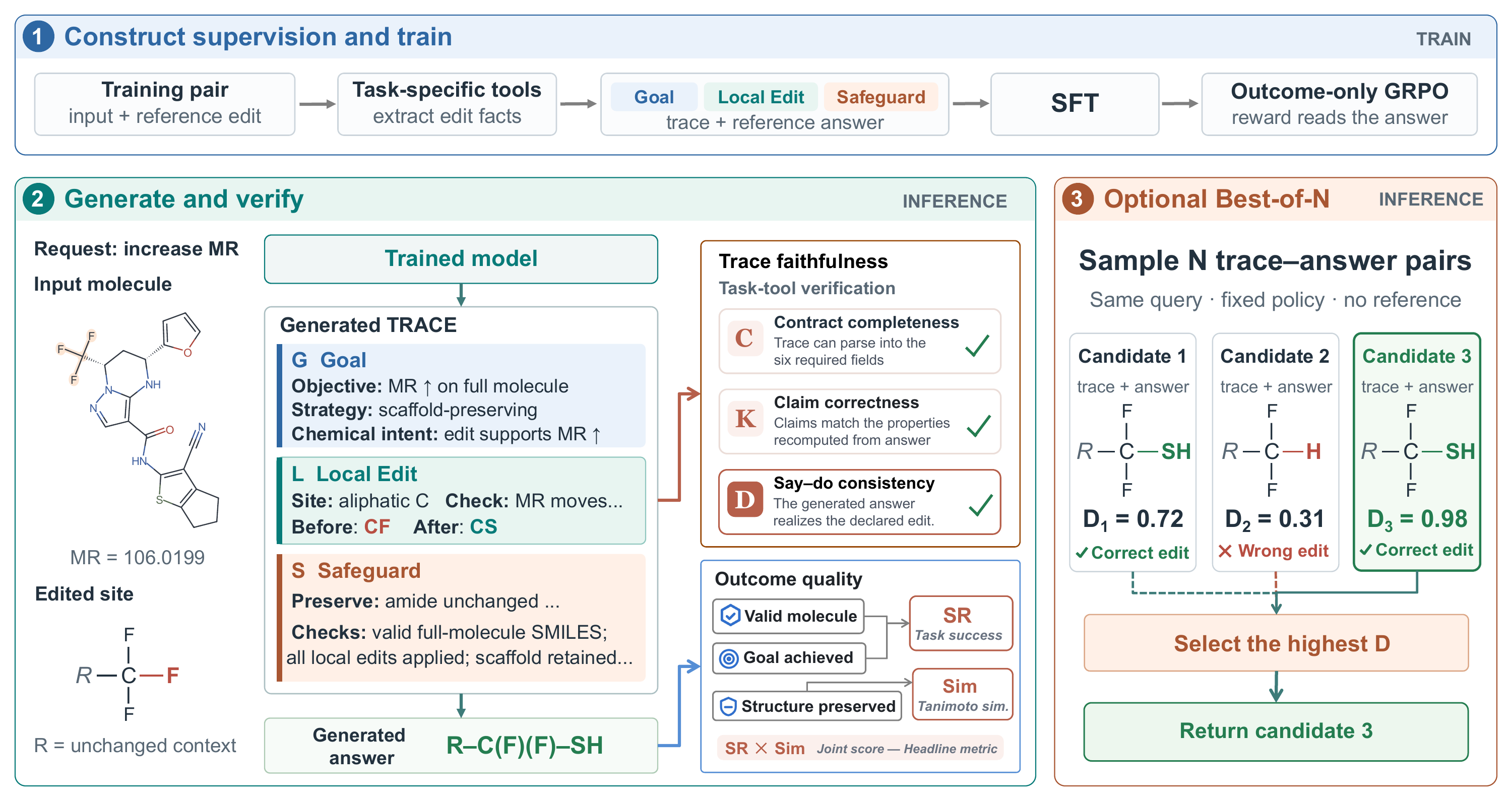}
    \caption{\textbf{Overview of TRACE.}
    (1) Task-specific tools construct traces from input--reference edits for SFT, followed by outcome-only GRPO.
    (2) The generated trace and answer are evaluated separately: whether the trace
matches the realized edit, and whether the answer satisfies the task objective.
    (3) Optional Best-of-$N$ selects the answer that best follows its trace's
stated edits (highest $D$ score).}
    \label{fig:pipeline}
    \vspace{-8pt}
\end{figure}

Constrained-editing criteria such as \Cref{eq:editing_problem} evaluate the
generated answer, but do not reveal whether its accompanying trace describes
the edit actually performed. TRACE addresses this gap by representing the
declared edit as task-grounded claims with corresponding verification rules,
allowing stated and realized edits to be compared directly. The overall framework is summarized in \Cref{fig:pipeline}, with detailed trace
construction workflow provided in \Cref{app:trace_algorithm}.

\textbf{Task-family interface.}
\label{sec:method:trace:contract}%
For each task family, we define a fixed interface:
\begin{equation}
\label{eq:task_interface}
\mathcal{I}_{\tau}
=
\left(
\Phi_{\tau},\Sigma_{\tau},\Lambda_{\tau},
\mathcal{R}_{\tau},\mathcal{X}_{\tau}
\right),
\end{equation}
where $\Phi_{\tau}$ extracts task facts from a query $q_i$ and an edited
object; $\Sigma_{\tau}$ assigns each required field to the Goal ($G$), Local
Edit ($L$), or Safeguard ($S$) role; $\Lambda_{\tau}$ defines the allowed
claim types and their semantics; $\mathcal{R}_{\tau}$ renders claims from
$q_i$ and the extracted facts; and $\mathcal{X}_{\tau}$ checks generated
claims against recomputed facts. The schema and claim together define
the trace contract. Every rendered claim must be licensed by
$\Lambda_{\tau}$ and grounded in $q_i$ or the extracted facts, with a
corresponding test in $\mathcal{X}_{\tau}$.

\textbf{Fact extraction.}
\label{sec:method:trace:pipeline}%
We first describe the construction for a training example $i$. The extractor
is applied to the reference edit $\mathbf{s}^{\star}_i$, so the resulting facts
describe the transformation
$\mathbf{s}_i\!\rightarrow\!\mathbf{s}^{\star}_i$:
\begin{equation}
\label{eq:fact_extraction}
\mathcal{F}_i
=
\Phi_{\tau}(q_i,\mathbf{s}^{\star}_i)
=
\bigl(
\mathcal{F}^{\mathrm{edit}}_i,
\mathcal{F}^{\mathrm{pres}}_i,
\mathcal{F}^{\mathrm{check}}_i
\bigr).
\end{equation}
The three components answer different questions. Edit facts
$\mathcal{F}^{\mathrm{edit}}_i$ specify \emph{what changed} from
$\mathbf{s}_i$ to $\mathbf{s}^{\star}_i$; preservation facts
$\mathcal{F}^{\mathrm{pres}}_i$ specify \emph{what was kept}; and check facts
$\mathcal{F}^{\mathrm{check}}_i$ specify \emph{what can be recomputed}, such as
validity, property direction, or functional-group counts.
Edit facts are site--before--after graph differences for molecular editing,
indexed synonymous substitutions for codon optimization, and slot-indexed
coefficient, drop, or move-side edits for reaction repair.

\textbf{Trace construction.}
The renderer then groups the extracted facts into three roles. For
training sample $i$, let $G_i$, $L_i$, and $S_i$ denote the sample-specific
Goal, Local Edit, and Safeguard contents. $G_i$ captures the requested objective
and editing strategy, $L_i$ specifies the input-specific transformation, and
$S_i$ records the content to preserve and the conditions to check. These roles form the structured trace:
\begin{equation}
\label{eq:render}
\mathbf{r}_i=(G_i,L_i,S_i)
=
\mathcal{R}_{\tau}\!\left(
q_i,\mathcal{F}_i;\Sigma_{\tau},\Lambda_{\tau}
\right).
\end{equation}
For molecular editing, the three roles are expressed through six literal
fields: Goal comprises \textsc{Objective}, derived from the
request, and \textsc{Strategy} and \textsc{Chemical intent}, grounded in the
request and extracted facts. Local Edit contains \textsc{Local edits} from
$\mathcal{F}^{\mathrm{edit}}_i$; Safeguard contains \textsc{Preserve} and
\textsc{Checks} from $\mathcal{F}^{\mathrm{pres}}_i$ and
$\mathcal{F}^{\mathrm{check}}_i$, respectively.

\textbf{Task-specific instantiations.}
\label{sec:method:trace:recipe}%
The same construction pattern applies across task families, while the
underlying facts and claim types are task-specific.
\Cref{tab:framework_instantiation_matrix} summarizes the facts, claims, and
checkers for each benchmark, with construction details in
\Cref{app:data_construction}.

\textbf{Training target.}
The instantiated task-specific fields are then serialized into a structured
trace and paired with the reference answer:
\begin{equation}
\label{eq:contract_render}
\mathbf{t}_i=\operatorname{serialize}_{\tau}(\mathbf{r}_i),
\quad
d_i=
\texttt{<think>}\,\mathbf{t}_i\,\texttt{</think>}
\texttt{<answer>}\,\mathbf{s}^{\star}_i\,\texttt{</answer>}.
\end{equation}
Compared with answer-only supervision, TRACE adds only the structured trace
prefix, yielding the SFT target $d_i$.
\Cref{fig:trace_data_construction} illustrates the detailed construction,
and \Cref{alg:trace_construction} summarizes the sample-level procedure.
After SFT, we further optimize the policy with outcome-only GRPO
~\citep{shao2024deepseekmathpushinglimitsmathematical}. For a query
$q=(x,\mathbf{s},\mathbf{c})$ and generated answer $\hat{\mathbf{s}}$, the
outcome reward is
\begin{equation}
\label{eq:outcome_reward_generic}
r_{\mathrm{out}}(q,\hat{\mathbf{s}})
=
\mathbf{1}\!\left[
F_{\tau}(\hat{\mathbf{s}},\mathbf{s},\mathbf{c})
\right]
h_{\tau}(\hat{\mathbf{s}},\mathbf{s},\mathbf{c}),
\end{equation}
where the indicator $\mathbf{1}[A]$ equals $1$ if $A$ holds and $0$ otherwise.
$F_{\tau}$ checks validity and task-specific constraints, and $h_{\tau}$ ranks
feasible candidates. GRPO updates the full trace--answer sequence using
an advantage computed from the answer alone (\Cref{app:reward_details}).

\subsection{Trace Verification and Task Outcome}
\label{sec:method:evaluation}

The construction above makes the generated trace directly checkable against the
edit it accompanies.  We therefore assess each output along
two independent axes: whether the generated trace matches the realized change,
and whether the final answer satisfies the task objective.

\textbf{Trace faithfulness.}
Verification reuses the construction-time fact extractor. It is applied to the
reference edit $\mathbf{s}^{\star}_i$ during construction and to the generated
answer $\hat{\mathbf{s}}_i$ at evaluation:
\begin{equation}
\label{eq:trace_verification}
\widehat{\mathcal{F}}_i
=
\Phi_{\tau}(q_i,\hat{\mathbf{s}}_i),
\quad
(C_i,K_i,D_i)
=
\mathcal{X}_{\tau}\!\left(
q_i,\hat{\mathbf{t}}_i,\widehat{\mathcal{F}}_i
\right).
\end{equation}
The recomputed facts describe
$\mathbf{s}_i\!\rightarrow\!\hat{\mathbf{s}}_i$ without consulting the
reference. The checker returns three faithfulness scores:
contract completeness $C_i$, claim correctness $K_i$, and say--do consistency
$D_i$.

\textbf{Faithfulness scores.}
Let $A_i$ denote the testable claims parsed from
$\hat{\mathbf{t}}_i$ (with $K_i=0$ when $A_i=\varnothing$),
$\operatorname{supp}_{\tau}(a;\widehat{\mathcal{F}}_i)$ the support score for
claim $a$, and $E_{\tau}(A_i;\widehat{\mathcal{F}}_i)$ the agreement between
declared and executed edits. Let
$g_{1,i},\ldots,g_{m,i}\in[0,1]$ denote safeguard checks, and let
$\operatorname{complete}_{\Sigma_\tau}(\hat{\mathbf{t}}_i)$ indicate whether
the required schema and testable claims are present. We define
\begin{equation}
\label{eq:ckd_generic}
C_i=
\mathbf{1}\!\left[
\operatorname{complete}_{\Sigma_\tau}(\hat{\mathbf{t}}_i)
\right],
\quad
K_i=
\frac{1}{|A_i|}
\sum_{a\in A_i}
\operatorname{supp}_{\tau}(a;\widehat{\mathcal{F}}_i),
\quad
D_i=
E_{\tau}(A_i;\widehat{\mathcal{F}}_i)
\prod_{j=1}^{m}g_{j,i}.
\end{equation}
Thus $C_i$ checks contract completeness,
$K_i$ measures how well its claims are supported by the generated answer, and
$D_i$ additionally requires the declared edits and safeguards to be realized.
Together, these scores provide a direct audit of say-do consistency without a reference
answer. Task-specific score definitions
are given in \Cref{app:ckd_instantiations}.

\textbf{Outcome quality.}
The $C/K/D$ metrics measure whether the trace faithfully describes the realized
edit, whereas the answer-level criteria in \Cref{eq:editing_problem} measure
whether that edit solves the task. We report task success as $\mathrm{SR}$ and
preservation as $\mathrm{Sim}$ when applicable, with
$\mathrm{SR}\times\mathrm{Sim}$ as the headline composite for constrained
molecular editing. Benchmark-specific definitions are given in
\Cref{sec:result:setup}.

\textbf{Optional extension.}
Beyond auditing, we use the say--do score as a reference-answer-free criterion for
Best-of-$N$ selection, returning the highest-scoring trace--answer pair among
$N$ samples from a fixed policy. Experiments show that this improves both
editing performance and trace faithfulness,
indicating that stronger say--do consistency generally aligns with better
outcomes. Note that this extension is evaluated separately in \Cref{sec:best-n} and is
not used in our main results.

\section{Experiments}
\label{sec:result}

\subsection{Setup}
\label{sec:result:setup}

\textbf{Datasets.}
We evaluate TRACE primarily on molecular editing.
TOMG~\citep{li2026speaktostructureevaluatingllmsopendomain} is used as the main benchmark, covering property optimization and explicit structural edits. We further evaluate MUMO~\citep{dey2025gellmogeneralizinglargelanguage} and TDC-PairMolGen~\citep{jin2019hierarchicalgraphtographtranslationmolecules} for broader instruction and redesign generalization, and evaluate whether the same construction generalizes beyond molecular editing to codon optimization~\citep{Li2023.09.09.556981} and Rhea reaction repair~\citep{rhea123}.

\textbf{Models.}
We fully fine-tune Qwen3 at 1.7B, 4B, and 8B parameters to study scaling within
one model family~\citep{yang2025qwen3technicalreport}. We also fully fine-tune
Llama-3.1-8B and adapt Gemma-3-12B with LoRA~\citep{dubey2024llama3herdmodels,gemmateam2025gemma3technicalreport}.

\textbf{Baselines.}
We compare SFT-TRACE$+$GRPO against the matched answer-only baseline
SFT-SMILES$+$GRPO. The two pipelines share the same reference
answers, outcome reward, and training protocol, differing only in the SFT
target: TRACE adds a structured trace prefix before the answer. We also
reproduce RePO~\citep{li2026referenceguidedpolicyoptimizationmolecular} as a
free-form reasoning baseline. Training hyperparameters and task-specific
rewards are given in \Cref{app:hparams,app:reward_details}.

\textbf{Evaluation.}
Following RePO~\citep{li2026referenceguidedpolicyoptimizationmolecular}, we
evaluate molecular editing with success rate (SR), Tanimoto similarity (Sim), and their joint score
\(
\mathrm{SR}\!\times\!\mathrm{Sim}
=
N^{-1}\sum_{i:\,\mathrm{success}_i=1}\mathrm{Sim}_i .
\)
This composite assigns zero to failed edits while rewarding successful edits
that better preserve the input structure. For other task families, we use the
task-specific success criteria and, when applicable, preservation measures
defined by their executors. Unless otherwise specified, results are reported as mean$\pm$std over
generation seeds 42/43/44 for a fixed checkpoint. Further evaluation details
are given in \Cref{app:eval_protocol}.

\begin{table}[t]
    \centering
    \scriptsize
    \setlength{\tabcolsep}{3.2pt}
    \renewcommand{\arraystretch}{1.08}
    \caption{\textbf{Main TOMG-Bench results with Qwen3-1.7B.}
Rows report SR, Sim, and joint
$\mathrm{SR}\!\times\!\mathrm{Sim}$ for six tasks; cells are mean$\pm$std over generation seeds
42/43/44. \textbf{Bold} and \underline{underline}
denote the best and second-best results. SFT-TRACE$+$GRPO achieves the highest
SR and joint score on all tasks.}
    \label{tab:main_tomg_1p7b}
    \resizebox{\textwidth}{!}{
    \begin{tabular}{ccc*{5}{c}}
    \toprule
    \makecell[c]{Task\\Type}
    & Task
    & Metric
    & \makecell[c]{SFT-SMILES}
    & \makecell[c]{SFT-Trace}
    & \makecell[c]{RePO}
    & \makecell[c]{SFT-SMILES\\+GRPO}
    & \makecell[c]{SFT-Trace\\+GRPO} \\
    \midrule

    \multirow{9}{*}{\makecell[c]{Property\\Optimization}}
    & \multirow{3}{*}{LogP}
    & SR
    & $0.5677_{\pm 0.0057}$ & $0.7434_{\pm 0.0053}$ & $0.4494_{\pm 0.0027}$ & $\underline{0.8283}_{\pm 0.0007}$ & $\mathbf{0.9425}_{\pm 0.0019}$ \\
    & & Sim
    & $0.7070_{\pm 0.0046}$ & $0.6392_{\pm 0.0048}$ & $0.6856_{\pm 0.0005}$ & $\mathbf{0.7872}_{\pm 0.0001}$ & $\underline{0.7737}_{\pm 0.0019}$ \\
    & & SR$\times$Sim
    & $0.3966_{\pm 0.0059}$ & $0.4803_{\pm 0.0031}$ & $0.2948_{\pm 0.0020}$ & $\underline{0.6504}_{\pm 0.0006}$ & $\mathbf{0.7374}_{\pm 0.0007}$ \\

    \cmidrule(lr){2-8}

    & \multirow{3}{*}{MR}
    & SR
    & $0.6117_{\pm 0.0565}$ & $\underline{0.7321}_{\pm 0.0027}$ & $0.5397_{\pm 0.0031}$ & $0.6695_{\pm 0.0006}$ & $\mathbf{0.7992}_{\pm 0.0020}$ \\
    & & Sim
    & $0.7036_{\pm 0.0072}$ & $0.6342_{\pm 0.0034}$ & $0.6848_{\pm 0.0037}$ & $\mathbf{0.8009}_{\pm 0.0000}$ & $\underline{0.7638}_{\pm 0.0029}$ \\
    & & SR$\times$Sim
    & $0.4249_{\pm 0.0362}$ & $0.4669_{\pm 0.0040}$ & $0.3560_{\pm 0.0011}$ & $\underline{0.5347}_{\pm 0.0005}$ & $\mathbf{0.6183}_{\pm 0.0002}$ \\

    \cmidrule(lr){2-8}

    & \multirow{3}{*}{QED}
    & SR
    & $0.4431_{\pm 0.0100}$ & $\underline{0.5387}_{\pm 0.0033}$ & $0.4651_{\pm 0.0059}$ & $0.4841_{\pm 0.0009}$ & $\mathbf{0.6003}_{\pm 0.0020}$ \\
    & & Sim
    & $0.7045_{\pm 0.0061}$ & $0.6453_{\pm 0.0032}$ & $0.6785_{\pm 0.0029}$ & $\mathbf{0.7899}_{\pm 0.0001}$ & $\underline{0.7713}_{\pm 0.0005}$ \\
    & & SR$\times$Sim
    & $0.3098_{\pm 0.0059}$ & $0.3528_{\pm 0.0024}$ & $0.3034_{\pm 0.0029}$ & $\underline{0.3782}_{\pm 0.0008}$ & $\mathbf{0.4681}_{\pm 0.0019}$ \\

    \midrule

    \multirow{9}{*}{\makecell[c]{Structure\\Optimization}}
    & \multirow{3}{*}{Add}
    & SR
    & $0.5704_{\pm 0.0028}$ & $0.6348_{\pm 0.0018}$ & $0.5033_{\pm 0.0026}$ & $\underline{0.6942}_{\pm 0.0007}$ & $\mathbf{0.7085}_{\pm 0.0011}$ \\
    & & Sim
    & $0.6888_{\pm 0.0012}$ & $0.6462_{\pm 0.0016}$ & $0.6460_{\pm 0.0006}$ & $\mathbf{0.7770}_{\pm 0.0002}$ & $\underline{0.7603}_{\pm 0.0021}$ \\
    & & SR$\times$Sim
    & $0.3979_{\pm 0.0022}$ & $0.4449_{\pm 0.0012}$ & $0.3494_{\pm 0.0018}$ & $\underline{0.5391}_{\pm 0.0005}$ & $\mathbf{0.5427}_{\pm 0.0008}$ \\

    \cmidrule(lr){2-8}

    & \multirow{3}{*}{Del}
    & SR
    & $0.5740_{\pm 0.0187}$ & $0.5657_{\pm 0.0008}$ & $0.3989_{\pm 0.0033}$ & $\underline{0.6642}_{\pm 0.0004}$ & $\mathbf{0.7558}_{\pm 0.0007}$ \\
    & & Sim
    & $0.6574_{\pm 0.0048}$ & $0.5788_{\pm 0.0023}$ & $0.6598_{\pm 0.0026}$ & $\mathbf{0.7212}_{\pm 0.0002}$ & $\underline{0.6947}_{\pm 0.0003}$ \\
    & & SR$\times$Sim
    & $0.3802_{\pm 0.0111}$ & $0.3674_{\pm 0.0005}$ & $0.2668_{\pm 0.0023}$ & $\underline{0.4736}_{\pm 0.0004}$ & $\mathbf{0.5368}_{\pm 0.0005}$ \\

    \cmidrule(lr){2-8}

    & \multirow{3}{*}{Sub}
    & SR
    & $0.6210_{\pm 0.0041}$ & $0.5775_{\pm 0.0018}$ & $0.4473_{\pm 0.0021}$ & $\underline{0.6853}_{\pm 0.0003}$ & $\mathbf{0.7319}_{\pm 0.0004}$ \\
    & & Sim
    & $0.7354_{\pm 0.0004}$ & $0.6958_{\pm 0.0003}$ & $0.6238_{\pm 0.0014}$ & $\mathbf{0.7600}_{\pm 0.0001}$ & $\underline{0.7528}_{\pm 0.0004}$ \\
    & & SR$\times$Sim
    & $0.4714_{\pm 0.0030}$ & $0.4386_{\pm 0.0012}$ & $0.3398_{\pm 0.0013}$ & $\underline{0.5232}_{\pm 0.0003}$ & $\mathbf{0.5540}_{\pm 0.0003}$ \\

    \midrule

    \multirow{3}{*}{\makecell[c]{All\\Tasks}}
    & \multirow{3}{*}{Avg}
    & SR
    & $0.5646_{\pm 0.0130}$ & $0.6320_{\pm 0.0011}$ & $0.4673_{\pm 0.0014}$ & $\underline{0.6709}_{\pm 0.0002}$ & $\mathbf{0.7564}_{\pm 0.0007}$ \\
    & & Sim
    & $0.6994_{\pm 0.0035}$ & $0.6399_{\pm 0.0021}$ & $0.6631_{\pm 0.0009}$ & $\mathbf{0.7727}_{\pm 0.0000}$ & $\underline{0.7528}_{\pm 0.0009}$ \\
    & & SR$\times$Sim
    & $0.3968_{\pm 0.0077}$ & $0.4251_{\pm 0.0005}$ & $0.3184_{\pm 0.0007}$ & $\underline{0.5165}_{\pm 0.0001}$ & $\mathbf{0.5762}_{\pm 0.0004}$ \\

    \bottomrule
    \end{tabular}
    }
     \vspace{-6pt}
\end{table}

\begin{figure}[t]
  \centering
  \includegraphics[width=\linewidth]{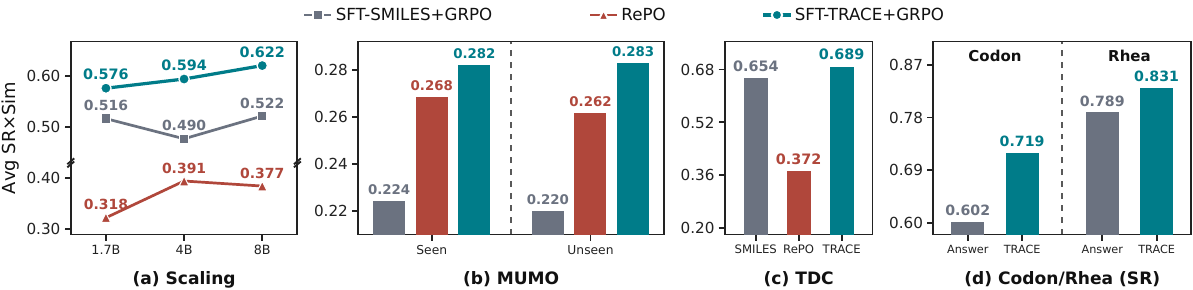}
  \caption{\textbf{TRACE's advantage extends across model scales, benchmarks, and editing domains.}
(a)~Average $\mathrm{SR}\!\times\!\mathrm{Sim}$ on TOMG across Qwen3 scales.
(b,c)~Average joint scores on two MUMO splits and TDC redesign tasks.
(d)~Success rate on codon optimization and Rhea reaction repair.}
  \label{fig:performance}
  \vspace{-12pt}
\end{figure}

\subsection{Quantitative Results}

\subsubsection{Performance and robustness on TOMG}
\label{sec:result:tomg_main}

\noindent\textbf{TRACE improves constrained editing.}
Under the same setting, SFT-TRACE$+$GRPO achieves the best SR and
$\mathrm{SR}\!\times\!\mathrm{Sim}$ across all six TOMG subtasks
(\Cref{tab:main_tomg_1p7b}). It improves the average joint score by
$11.6\%$ over the matched SFT-SMILES$+$GRPO baseline
($0.5762$ vs.\ $0.5165$), and substantially outperforms the reproduced RePO
baseline ($0.3184$). Interestingly, the answer-only baseline also improves under our task-specific
outcome reward compared with the published RePO setting
(\Cref{app:uniform_grpo_collapse}), while TRACE further improves over this
stronger baseline.

\noindent\textbf{Scaling increases the benefit of trace supervision.}
Across Qwen3-1.7B, 4B, and 8B, TRACE improves the average composite over
SFT-SMILES$+$GRPO by $11.6\%$, $21.3\%$, and $19.2\%$, respectively
(\Cref{fig:performance,tab:main_tomg_1p7b,tab:main_tomg_4b,tab:main_tomg_8b}).
The improvement is primarily driven by higher SR: although the answer-only
baseline retains slightly higher Sim at 1.7B and 8B, TRACE achieves stronger
overall editing success without a comparable loss of preservation.

\noindent\textbf{The gain generalizes across model families and tuning strategies.}
Beyond Qwen3, TRACE improves the average composite over matched answer-only
training by $22.5\%$ on full-fine-tuned Llama-3.1-8B and by $6.0\%$ on
LoRA-tuned Gemma-3-12B. These results show that the benefit is not restricted
to a specific backbone or adaptation method
(\Cref{tab:main_tomg_llama8b,tab:main_tomg_gemma12b}).

\noindent\textbf{The improvement is independent of the RL optimizer.}
To test whether TRACE relies on a specific RL optimizer, we replace GRPO with
GSPO~\citep{zheng2025groupsequencepolicyoptimization},
RLOO~\citep{ahmadian2024basicsrevisitingreinforcestyle}, and
CISPO~\citep{minimax2025minimaxm1scalingtesttimecompute} at the Qwen3-1.7B
scale while keeping the remaining training conditions fixed. TRACE consistently improves the average joint score by $8.5\%$--$11.6\%$
over the corresponding answer-only baselines across all optimizer settings
(\Cref{tab:optimizer_robustness_avg,app:optimizer_robustness}).

\subsubsection{Generalization across tasks and modalities}
\label{sec:result:mumo}
\label{sec:result:tdc}
\label{sec:result:codon}

Beyond TOMG, we evaluate whether TRACE generalizes to more complex
editing scenarios, including multi-property objectives, diffuse redesigns, and
other scientific editing domains. These settings test the construction under
more diverse task structures.

\noindent\textbf{Strong generalization to unseen multi-property instructions.}
As shown in \Cref{fig:performance}(b) and
\Cref{tab:main_mumo_1p7b}, TRACE improves the average joint score over the
answer-only baseline by $25.8\%$ on seen instructions and $28.7\%$ on unseen
instructions, indicating robust generalization to unseen instructions.
RePO leads on BDP in both splits. TRACE leads on BDQ and BPQ in both
splits and achieves the highest average joint score across all six settings,
exceeding RePO by $6.5\%$ ($0.2824$ vs.\ $0.2651$).

\noindent\textbf{Consistent gains on diffuse redesigns.}
TDC-PairMolGen tests more diffuse property redesigns for which an exact local
edit may not be available. As shown in \Cref{fig:performance}(c) and
\Cref{tab:main_tdc_1p7b}, TRACE leads all three tasks and improves the average
joint score by $5.3\%$ over matched answer-only training. The gain comes from
higher SR ($0.9027$ vs.\ $0.8373$) with only a modest similarity cost
($0.7600$ vs.\ $0.7793$). RePO also reaches high SR ($0.8884$), but its much
lower similarity ($0.4450$) leaves its joint score near SFT-only and far below
both $+$GRPO arms.

\noindent\textbf{The construction extends to other scientific editing tasks.}
\Cref{fig:performance}(d) shows that the same fact--claim--executor
construction can be applied to other scientific editing tasks. For codon
optimization, TRACE represents edits as indexed synonymous substitutions and
uses an executor to verify preservation of the translated protein sequence. It
improves SR by $19.4\%$ and $\mathrm{SR}\!\times\!\mathrm{Sim}$ by $18.3\%$
over the answer-only baseline, with more successful synonymous edits and fewer
below-target CAI failures (\Cref{tab:codon_main,app:codon}). For Rhea reaction
repair, TRACE increases SR by $5.3\%$, with the largest improvements on
hard multi-edit reactions (\Cref{tab:rhea_repair,app:rhea}). These results
demonstrate that the construction principle extends beyond molecular editing to
other scientific editing settings.
\subsection{Native Checkability and Say--Do Consistency}
\label{sec:result:faithfulness}

Strong editing outcomes do not guarantee that the answer follows the stated
process. We therefore evaluate native checkability through contract
completeness $C$, claim correctness $K$, and say--do consistency $D$. On
TOMG with Qwen3-1.7B, TRACE outputs expose executable contracts with
$C=1.000$, $K=0.668$, and $D=0.490$. In contrast, free-form RePO has no native contract or defined $K/D$; a
permissive post-hoc parser recovers only limited claims, with a recovery score
of $0.139$ (\Cref{tab:retrofit}). We next examine how this process signal relates to editing outcomes.

\begin{figure}[t]
  \centering
  \includegraphics[width=\linewidth]{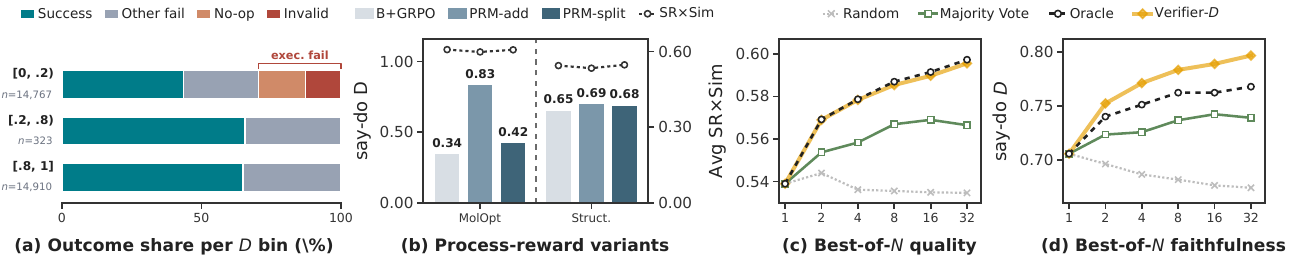}
  \caption{\textbf{Uses of executable say--do consistency.}
  (a)~Low $D$ concentrates execution failures.
  (b)~Process rewards improve $D$ without improving joint outcome.
  (c,d)~$D$-based Best-of-$N$ improves outcome and say--do consistency
  using $D$ alone.}
  \label{fig:verifier_utility}
  \vspace{-12pt}
\end{figure}

\textbf{Low $D$ localizes execution failures.}
In the same Qwen3-1.7B setting, the lowest-$D$ group contains all invalid and
no-op outputs and exhibits a $56.4\%$ outcome-failure rate, compared with
approximately $35\%$ in the two higher groups
(\Cref{fig:verifier_utility}a and~\Cref{app:d_validation}).
On this MolOpt panel, conditioning on valid, changed outputs shows that this association is largely
driven by shared feasibility failures: beyond them, $D$ distinguishes faithful
execution rather than whether the edit improves the requested objective
(\Cref{tab:d_conditional_alignment}). On more complex multi-property (MUMO) and
diffuse-redesign (TDC) tasks, higher $D$ also aligns with stronger outcomes
among valid, changed outputs, with the high-$D$ group achieving the best joint
score across all six task settings (\Cref{tab:d_difficult_tasks}). We therefore
examine two operational uses of the verifier: training-time process supervision
and test-time candidate selection.

\textbf{Process rewards mainly improve faithfulness.}
\label{sec:utility:process}
We augment outcome-only GRPO with deterministic process objectives to test
whether verifier feedback can improve faithfulness during training. The
additive variant combines a weighted verifier score with the outcome
reward, while the token-split variant adds a group-centered process
advantage only to \texttt{<think>} tokens.
As shown in \Cref{fig:verifier_utility}b and
\Cref{tab:prm_kd_ablation}, both variants improve faithfulness, but neither
consistently improves the joint outcome.

Training dynamics further explain why this diagnostic signal does not translate
directly into better optimization (\Cref{fig:prm_curves}). Process rewards
encourage consistency with the declared edit, whereas the outcome reward
encourages edits that achieve the requested objective. Improving faithfulness
can therefore proceed without further improving editing performance, making the
verifier better suited for candidate selection than direct policy optimization.

\textbf{$D$ supports verifier-guided test-time selection.}
\label{sec:best-n}
We therefore evaluate $D$ as a test-time selector over candidates from a fixed
policy. We focus on the TOMG Structure subtasks, where $D$ directly
checks whether the requested graph operation is realized while satisfying the
declared preservation constraints. For each prompt, we select the highest-$D$ candidate among $N$ samples and
compare with random selection, majority voting over canonical answers, and
a task-check oracle that maximizes $\mathrm{SR}\!\times\!\mathrm{Sim}$
from the input, request, and candidate output, without a reference answer.

As $N$ increases from $1$ to $32$,
$D$-based selection raises the selected candidate's $D$ from $0.706$ to
$0.797$ and $\mathrm{SR}\!\times\!\mathrm{Sim}$ from $0.539$ to $0.596$,
recovering $97\%$ of the oracle selector's gain
(\Cref{fig:verifier_utility}c and d, \Cref{app:tt_selector}). Thus, $D$
provides a strong reference-answer-free ranking signal that approaches
oracle-level editing performance while improving say--do consistency. Moreover,
$D$ complements direct task checks when they are available: breaking task-score
ties by $D$ preserves oracle task performance while selecting contracts that
more accurately describe the realized edit (\Cref{tab:same_pool_selection}). On
multi-property MUMO, where high-$D$ outputs occasionally contain non-edit claim
errors flagged by $K$, ranking candidates jointly by $K$ and $D$ further
improves both claim accuracy and editing performance
(\Cref{tab:high_d_k_checks,tab:mumo_kd_selection}).

\vspace{-2.5pt}
\subsection{How Does TRACE Improve Editing?}
\vspace{-2.5pt}
\label{sec:result:mechanism}
\label{sec:result:scaffold}

We next ask why TRACE improves constrained editing. Unlike
answer-only supervision, TRACE places a structured trace before the final
answer. Among its $G/L/S$ components, Local Edit ($L$) is the only
input-specific transformation field: Goal states the target objective,
Safeguard states preservation constraints, and $L$ specifies the
site--before--after change (\Cref{fig:worked_example}).

Although the outcome reward never reads the trace, its trajectory-level
advantage updates the full sequence, reinforcing trace tokens on successful
rollouts. To test whether the model actually relies on $L$, we run three
interventions.

\begin{figure}[t]
  \centering
  \includegraphics[width=\linewidth]{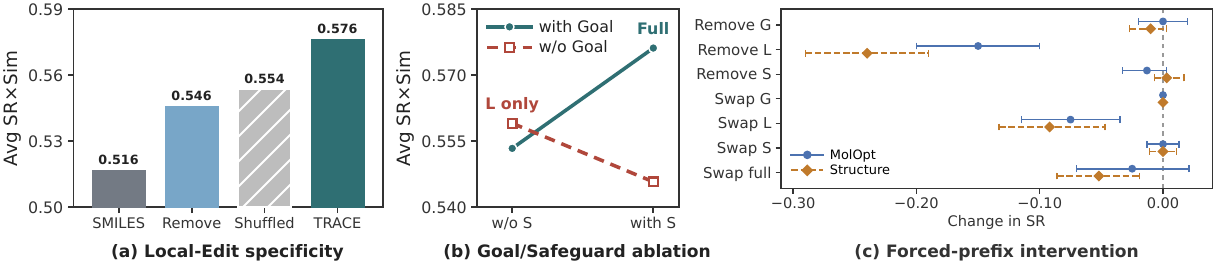}
  \caption{\textbf{Local Edit carries the direct action signal within the
  complete TRACE contract.}
  (a)~Removing or shuffling $L$ lowers the six-task composite.
  (b)~The complete $G/L/S$ contract performs best; component effects are
  non-additive.
  (c)~Removing or swapping $L$ lowers forced-prefix SR; points show changes
  from the clean prefix with paired-bootstrap 95\% confidence intervals.}
  \label{fig:mechanism_main}
  \vspace{-12pt}
\end{figure}

\textbf{Training requires an input-matched Local Edit.}
The first question is whether TRACE helps because it names a molecule-specific
edit, or merely because it gives the model a structured prefix. We compare two
within-task variants: \emph{Remove} replaces $L$ with a fixed placeholder,
while \emph{Shuffled} substitutes an edit from another molecule under the same
request.
As shown in \Cref{fig:mechanism_main}a,
\emph{Remove} reduces the six-task composite from $0.5762$ to
$0.5459$, but remains above the answer-only SMILES baseline ($0.5165$),
showing that the remaining contract structure still provides useful
supervision.
\emph{Shuffled} reaches $0.5537$ despite retaining an edit-shaped field,
falling below the \emph{Full} contract and showing that $L$ helps by matching
the edit to the input rather than adding an edit field alone
(\Cref{app:mechanism_training}).

\textbf{Contract components are complementary.}
The first ablation identifies $L$ as the main candidate for the mechanism, but it does not imply that the rest of the contract is dispensable. We therefore
test how $L$ interacts with the other contract components by holding the
matched Local Edit fixed and varying the inclusion of $G$ and $S$.
As shown in \Cref{fig:mechanism_main}b, $L$ alone already recovers most of the
full-contract performance ($0.5591$ vs.\ $0.5762$), while adding either $G$ or
$S$ alone provides no further gain ($0.5534$ and $0.5458$). The complete
$G/L/S$ contract nevertheless performs best, indicating a non-additive
interaction among the components: $L$ specifies the transformation, while $G$
and $S$ jointly provide the objective and preservation constraints needed to
realize its full benefit
(\Cref{tab:trace_component_ablation,app:mechanism_contract}).

\textbf{Decoding relies most on Local Edit.}
The training ablations establish which supervision is useful; we next test
which contract component the trained decoder actually relies on. Starting from
each model-generated TRACE, we remove or swap one $G/L/S$ component and
re-decode only the answer against an unchanged forced-prefix control. As shown
in \Cref{fig:mechanism_main}c, removing or swapping $L$ lowers SR
in both task families. Both interventions also lower joint score,
with paired 95\% confidence intervals below zero for both metrics
(\Cref{tab:mechanism_intervention,app:mechanism_intervention_sec}). An
attention probe concurs, showing answer-token readout concentrated on Local
Edit (\Cref{app:attention_routing}).

Together, these interventions suggest that TRACE improves editing primarily by
making the model state an input-matched transformation before producing the
answer, with the full contract providing the complementary context needed to
use that transformation effectively. Error-mode decomposition confirms that
these gains come from reducing wrong-direction, wrong-operation, and no-op
outputs while preserving moderate-to-high input similarity
(\Cref{tab:failure_taxonomy,app:failure_taxonomy}).

\section{Discussion}
\label{sec:discussion}

\noindent\textbf{Edit supervision and contract structure.}
The decoder uses Local Edit when generating an answer. Could a prose
description provide the same information? On TOMG, adding free-form rationales with
explicit operation cues (\emph{Narrative$+$ops}) to answer-only training
raises the joint score from $0.5165$ to $0.5686$, close to $0.5762$ for
TRACE (\Cref{tab:supervision_controls}). TRACE and Narrative$+$ops also achieve
similar mean joint scores across three training seeds
(\Cref{tab:training_seed_stability}). By comparison, showing the base
model two worked contracts at inference time raises SR from $0.2494$ to
$0.2642$ and yields no valid contracts (\Cref{app:promptonly}).

The difference between prose and a typed contract becomes clear when
checking where an edit occurred. A parser recovers a correct coarse claim
from $44.3\%$ of Narrative$+$ops outputs. A correct group count, for
example, leaves open whether the model edited the site it named. TRACE
binds each local operation to a site and specifies what must remain
unchanged. The verifier can check both claims against the generated
molecule (\Cref{app:retrofit,app:length_quality}).

\noindent\textbf{Claim granularity.}
A site can be difficult to identify when the molecular scaffold changes.
In TDC, $95$--$99\%$ of training pairs involve a scaffold change. For these
redesigns, TRACE records structural changes and property evidence that
can be recomputed from the input and output. On MUMO, a contract can
combine a localized edit with net changes in functional-group counts
elsewhere in the molecule (\Cref{app:mumo_instantiation,app:tdc_instantiation}).
Among valid outputs that change the input, the high-$D$ group achieves
the highest joint score in all six MUMO and TDC settings
(\Cref{tab:d_difficult_tasks}).

\noindent\textbf{Constructing contracts without a domain extractor.}
A language model can write a contract from the instruction and the
input--target pair. On TOMG, contracts written by Opus~4.8 yield a joint
score of $0.532$ after SFT and GRPO, above answer-only training ($0.5165$)
and below tool-built TRACE ($0.5762$). Both student models produce
complete contracts ($C=1$). Mean claim accuracy $K$ is $0.074$ with
LLM supervision and $0.668$ with tool-built supervision
(\Cref{tab:notool_trace_outcome,tab:notool_trace_ckd}).

Some discrepancies arise from the choice of representation. The teacher
may describe a larger fragment than the minimal one expected by the
verifier. In other cases, the teacher misidentifies the edit itself.
In a pilot, GPT-6 Astra corrected $43$ of $50$ known annotation errors
against tool-derived facts (\Cref{app:notool_trace}). This suggests that
a stronger teacher could supply more accurate contracts in domains
without specialized extractors.

\noindent\textbf{Construction and runtime costs.}
Once a domain extractor is available, TRACE can construct supervision
without sending examples to an external service. Preparing $15{,}000$
contracts from existing input--target pairs takes about three minutes on
$16$ CPU cores. For the same number of Narrative$+$ops examples, we
project API charges of \$1{,}032--\$2{,}671 from a pilot study
(\Cref{tab:construction_cost}).

On TOMG with Qwen3-1.7B, TRACE improves the joint score by $11.6\%$ over
answer-only training. Training the model to produce the contract adds
$0.105$ H200 GPU-hours across SFT and both GRPO runs. Generating the
contract before the answer adds $10.477$ seconds across $300$ prompts on
one H200. Compared with RePO, TRACE uses $17.9\%$ of the training GPU-hours
and $22.7\%$ of the generation time
(\Cref{tab:h200_training_cost,tab:h200_inference_cost}).

\section{Related Work}
\label{sec:related_work}

\noindent\textbf{Scientific editing and reasoning supervision.}
Instruction-guided models edit molecules and biological sequences by predicting
the target object directly
~\citep{li2026speaktostructureevaluatingllmsopendomain,
dey2025gellmogeneralizinglargelanguage,Li2023.09.09.556981} or emitting
free-form reasoning before answering
~\citep{li2026referenceguidedpolicyoptimizationmolecular}. Reasoning
supervision is typically distilled from frontier LLMs~\citep{mukherjee2023orca}
or scored with process rewards and rubrics
~\citep{lightman2023letsverifystepstep,gunjal2026rubricsrewards}, requiring
per-example teacher calls or prose grading. TRACE instead extracts typed
Goal--Local Edit--Safeguard contracts on CPUs from input--reference pairs,
sharing one edit representation across construction, SFT$+$RL, and verification.

\noindent\textbf{Faithfulness and executable verification.}
Free-form chain-of-thought can diverge from the answer-generating process, even
after outcome-based RL~\citep{turpin2023languagemodelsdontsay,
lanham2023measuringfaithfulnesschain,yu2026outcomerewardsguaranteeverifiable}.
Prior executable methods check different objects: Faithful CoT runs symbolic
programs with a solver to produce the answer
~\citep{lyu2023faithfulchainofthoughtreasoning}, VeryTrace compiles reasoning
into a DSL for verification and repair~\citep{zhong2026verytrace}, and
HarnessLLM generates test harnesses to validate code~\citep{liu2025harnessllm}.
TRACE checks whether a separately generated scientific object realizes its
preceding edit contract, distinguishing task success, claim correctness ($K$),
and execution consistency ($D$) without reference answers (\Cref{app:related_full}).

\section{Conclusion}
\label{sec:conclusion}

TRACE addresses the say--do gap in scientific editing by turning stated edits
into typed contracts that can be checked directly against the generated output.
Across molecular editing, codon optimization, and reaction repair, TRACE
consistently improves over matched answer-only and free-form reasoning
baselines across model scales, backbones, and RL optimizers. Controlled
interventions show that the input-matched Local Edit carries the primary action
signal within the full contract, while the $C/K/D$ verifier supports direct
auditing, process supervision, and reference-answer-free candidate selection.
\textbf{Limitations and future work.}
Although coarser structural claims and LLM-constructed contracts extend TRACE
beyond localized tool-extracted edits, verification at test time still requires
computable domain checks; extending verifiable edit contracts to open-ended
scientific tasks without formal evaluators remains future work.

\clearpage
\subsection*{AI Use Statement}
Our main data-construction pipeline does not rely on generative AI. We use
frontier LLMs only in controlled comparisons and pilots: to instantiate the
TRACE schema without construction-time domain tools, to construct free-form
narrative training data, to estimate LLM annotation costs, and to reannotate
50 known-error examples in an annotation-quality pilot. Generative AI was not
used to formulate hypotheses or mathematical claims, design the methodology or
experiments, implement the training and verification methods, or interpret the
experimental results. We used generative AI for grammar checking, language
editing, text--table consistency checks, and updates to figure-generation
scripts. All AI-assisted content and experimental artifacts were reviewed by
the authors, who take responsibility for the final content of this work.

\subsection*{Ethics Statement}
Our experiments use public scientific datasets and involve no human subjects,
personal data, or personally identifiable information. Molecular and biological
editing can have dual-use applications; however, our experiments are limited to
standard benchmark objectives and computational evaluation, without synthesis,
experimental validation, or deployment. The generated outputs should therefore
not be treated as experimentally validated chemical or biological designs.

\subsection*{Reproducibility Statement}
We provide the method and experimental protocol in
\Cref{sec:method,sec:result:setup}, with data construction, contract
definitions, checkers, reward functions, training and decoding seeds,
prefix-intervention protocols, selection rules, and cost measurements
documented in the appendix.
We have released the \TraceLink{\TraceGitHubURL}{code and configurations}
on GitHub and the \TraceLink{\TraceDataURL}{datasets} and
\TraceLink{\TraceHFURL}{model checkpoints} on Hugging Face.

\subsection*{Acknowledgments}
This research is supported by the Ministry of Education, Singapore, under its
Academic Research Fund Tier 2 (MOE-T2EP20125-0002) and Tier 1 (RG22/24),
National Research Foundation, Singapore under its National Large Language
Models Funding Initiative (AISG Award No: AISG-NMLP-2024-001), A*STAR under
its Artificial Intelligence (AI) in Drug Discovery programme (H25A1N0004 \&
H26-MHP1587) and NTU Start Up Grant. Any opinions, findings and conclusions
or recommendations expressed in this material are those of the author(s) and
do not reflect the views of National Research Foundation, Singapore. The
computational work for this article was partially performed on resources of
the National Supercomputing Centre (NSCC), Singapore (\url{https://www.nscc.sg}).

\bibliography{iclr2027_conference}
\bibliographystyle{iclr2027_conference}
\appendix
\clearpage
\section*{Appendix Contents}
\noindent\textbf{A.~\hyperref[app:datasets_setup]{Datasets and Experimental Setup}}
\begin{itemize}\setlength{\itemsep}{0pt}\setlength{\parskip}{0pt}
  \item \hyperref[app:dataset_details]{A.1 Benchmark and Dataset Details}
  \item \hyperref[app:eval_protocol]{A.2 Evaluation Protocol}
  \item \hyperref[app:hparams]{A.3 Training and Reproducibility}
  \item \hyperref[app:reward_details]{A.4 Outcome Rewards}
\end{itemize}
\noindent\textbf{B.~\hyperref[app:data_construction]{Data and Contract Construction}}
\begin{itemize}\setlength{\itemsep}{0pt}\setlength{\parskip}{0pt}
  \item \hyperref[app:trace_algorithm]{B.1 TRACE Construction Procedure}
  \item \hyperref[app:tomg_curation]{B.2 TOMG Instantiation}
  \item \hyperref[app:mumo_instantiation]{B.3 MUMO Instantiation}
  \item \hyperref[app:tdc_instantiation]{B.4 TDC-PairMolGen Instantiation}
   \item \hyperref[app:codon_rhea_instantiation]{B.5 Codon and Rhea Instantiations}
  \item \hyperref[app:audit_summary]{B.6 Construction Audit Summary}
\end{itemize}
\noindent\textbf{C.~\hyperref[app:additional_experiments]{Additional Experiments and Analyses}}
\begin{itemize}\setlength{\itemsep}{0pt}\setlength{\parskip}{0pt}

  \item \hyperref[app:optimizer_robustness]{C.1 Optimizer Robustness}

  \item \hyperref[app:crossmodal]{C.2 Cross-Modal Executable Tasks}
  \begin{itemize}\setlength{\itemsep}{0pt}\setlength{\parskip}{0pt}
    \item \hyperref[app:codon]{C.2.1 Codon Optimization}
    \item \hyperref[app:rhea]{C.2.2 Reaction Repair (Rhea)}
  \end{itemize}

  \item \hyperref[app:selfboot_utilities]{C.3 Verifier Diagnostics and Utilities}
  \begin{itemize}\setlength{\itemsep}{0pt}\setlength{\parskip}{0pt}
    \item \hyperref[app:ckd_instantiations]{C.3.1 Per-Task $C/K/D$ Definitions}
    \item \hyperref[app:why_d_focus]{C.3.2 Why the Main Faithfulness Metric Is $D$}
    \item \hyperref[app:faithfulness_scale]{C.3.3 Say--Do Consistency Across Scale}
    \item \hyperref[app:d_validation]{C.3.4 Say--Do $D$ as a Failure/Audit Signal}
    \item \hyperref[app:prm_kd_ablation]{C.3.5 Process-Reward Faithfulness Ablation}
    \item \hyperref[app:tt_selector]{C.3.6 Verifier-Guided Selection}
    \item \hyperref[app:worked_examples]{C.3.7 Successful Outcome with an Auditable Claim Error}
  \end{itemize}

  \item \hyperref[app:trace_controls]{C.4 Trace Surface Controls}
  \begin{itemize}\setlength{\itemsep}{0pt}\setlength{\parskip}{0pt}
    \item \hyperref[app:promptonly]{C.4.1 Prompting the Contract Without Training}
    \item \hyperref[app:trace_formulation]{C.4.2 Closed-Source Narrative Controls}
    \item \hyperref[app:notool_trace]{C.4.3 Constructing TRACE Without Domain Tools}
    \item \hyperref[app:retrofit]{C.4.4 Outcome-Competitive Free-Form Traces Lack Native Verification}
    \item \hyperref[app:length_quality]{C.4.5 Audit Signal Tracks Contract Structure, Not Trace Length}
    \item \hyperref[app:uniform_grpo_collapse]{C.4.6 Reproduction Fidelity Against RePO}
    \item \hyperref[app:revision_costs]{C.4.7 Construction, Training, and Inference Costs}
  \end{itemize}

  \item \hyperref[app:mechanism_appendix]{C.5 Where the Gains Come From: Local Edit in the TRACE Contract}
  \begin{itemize}\setlength{\itemsep}{0pt}\setlength{\parskip}{0pt}
    \item \hyperref[app:mechanism_training]{C.5.1 The Supervised Edit Must Match the Input}
    \item \hyperref[app:mechanism_contract]{C.5.2 The Contract Is Not Reducible to Local Edit}
    \item \hyperref[app:mechanism_intervention_sec]{C.5.3 The Decoder Reads Local Edit at Inference Time}
    \item \hyperref[app:attention_routing]{C.5.4 Attention Provides a Descriptive Readout}
    \item \hyperref[app:failure_taxonomy]{C.5.5 Where the Gains Land}
  \end{itemize}

\end{itemize}
\noindent\textbf{D.~\hyperref[app:related_full]{Expanded Related Work}}

\noindent\textbf{E.~\hyperref[sec:appendix]{Detailed Result Tables}}

\clearpage

\section{Datasets and Experimental Setup}
\label{app:datasets_setup}

This section provides the experimental details underlying the main results.
We first describe the benchmarks, data splits, and task-specific success
criteria (\Cref{app:dataset_details}), followed by the shared evaluation
protocol (\Cref{app:eval_protocol}). We then specify the training and
checkpoint-selection settings used in the controlled comparisons
(\Cref{app:hparams}) and the outcome rewards used by the different training
arms (\Cref{app:reward_details}).

\subsection{Benchmark and Dataset Details}
\label{app:dataset_details}

All molecular benchmarks use SMILES inputs and RDKit-compatible molecular
parsing.

\textbf{TOMG.}
TOMG~\citep{li2026speaktostructureevaluatingllmsopendomain} is our
primary constrained molecule-editing benchmark. We use all six instruction
subtasks: three single-property optimization tasks
(\textsc{LogP}, \textsc{MR}, and \textsc{QED}) and three explicit structural
operations (\textsc{AddComponent}, \textsc{DelComponent}, and
\textsc{SubComponent}).

The original supervised pool contains $3000$ rows ($500$ per subtask). We
exclude eight rows before training: two have no executable trace, four contain
anomalous targets, one violates the operation ontology, and one is unstable
under RDKit canonicalization. The resulting $2992$ rows are shared by all TOMG
training arms, with $499/500/498/500/496/499$ examples for
\textsc{LogP}/\textsc{MR}/\textsc{QED}/\textsc{AddComponent}/
\textsc{DelComponent}/\textsc{SubComponent}, respectively. Evaluation uses
$5000$ prompts per subtask.

For MolOpt, success requires a valid, non-noop molecule whose requested property
moves in the instructed direction. For Structure, success requires a valid,
non-noop molecule that executes the requested component operation while
satisfying the benchmark's scaffold and similarity constraints.

\textbf{MUMO.}
MuMOInstruct~\citep{dey2025gellmogeneralizinglargelanguage} evaluates
multi-property molecule optimization. We use the BDP, BDQ, and BPQ tasks on
both seen and unseen instruction splits, where the letters denote combinations
of BBBP, DRD2, penalized logP, and QED objectives defined by the benchmark.
Each property combination contains $1500$ supervised training examples,
yielding $4500$ SFT examples in total.

Evaluation uses $500$ seen and $500$ unseen prompts for each property
combination, for $3000$ prompts in total before generation seeds. A prediction
is successful only when all requested properties improve under the benchmark
evaluator; molecular similarity is measured against the input molecule.

\textbf{TDC-PairMolGen.}
TDC-PairMolGen is derived from the molecule-pair generation setting introduced
by \citet{jin2019hierarchicalgraphtographtranslationmolecules}. We evaluate
three single-property redesign objectives: \textsc{LogP}, \textsc{QED}, and
\textsc{DRD2}. Each task contains $1500$ training pairs and $500$
reference-answer-free evaluation prompts.

The source--target pairs represent substantially more diffuse redesigns than
TOMG: their mean training-pair Tanimoto similarity is approximately $0.43$,
and most involve scaffold changes. Evaluation does not use the curated target.
Instead, the task oracle is recomputed on each generated molecule, and success
requires a valid, non-noop output that improves the requested property.

\textbf{Codon optimization.}
Codon optimization follows the CodonBERT setting~\citep{Li2023.09.09.556981}.
Each input is a valid RNA coding sequence with an AUG start codon, a terminal
stop codon, no internal stop codons, and at most $100$ codons. The target is a
synonymous coding sequence encoding the same protein and reaching human CAI
of at least
$\min(0.99,\mathrm{CAI}_{\mathrm{in}}+0.08)$, with an optional GC-content
constraint.

We use $350$ training, $119$ development, and $300$ evaluation examples.
The splits are protein-hash-disjoint, with no overlap between development and
evaluation prompts. Success requires a valid synonymous edit that preserves the
encoded protein and satisfies the row-specific CAI and, when present, GC
constraint.

\textbf{Reaction repair.}
Reaction repair uses Rhea release 141~\citep{rhea123}. From the release, we
parse $14{,}002$ atom- and charge-balanced reactions and generate corrupted
instances by modifying coefficients, removing participants, or moving
participants across reaction sides. We restrict corruption depth to $3$ or
$4$ edits.

We use $350$ training, $100$ development, and $300$ evaluation reactions with
reaction-disjoint splits. Each prompt contains the corrupted reaction together
with the molecular formula and charge of each participant, and the model outputs
a sparse slot-indexed repair program. Evaluation is reference-answer-free: success
requires the repaired reaction to be parseable, non-degenerate, atom-balanced,
and charge-balanced, rather than to exactly recover the original Rhea reaction.
Further task and verifier details for Codon and Rhea are given in
\Cref{app:crossmodal}.

\subsection{Evaluation Protocol}
\label{app:eval_protocol}

For molecular tasks, preservation is measured using Morgan-radius-2,
2048-bit Tanimoto similarity between the generated and input molecules unless
stated otherwise. Task success is determined by the benchmark-specific criteria
described in \Cref{app:dataset_details}; the reported molecular joint score is
the per-sample $\mathrm{SR}\times\mathrm{Sim}$ metric defined in the main text.

Unless otherwise noted, generation uses temperature $0.10$, top-$p=1.0$, and a
maximum generation length of $1024$ tokens, with one sampled output per prompt.
Each fixed checkpoint is evaluated with generation seeds $42$, $43$, and $44$,
and results are reported as mean$\pm$std across these three decoding runs.

\subsection{Training and Reproducibility}
\label{app:hparams}

Outcome RL starts from the corresponding SFT checkpoint and samples eight
generations per prompt. Within each controlled comparison, all arms use the same
training budget and task-family-specific outcome reward
(\Cref{app:reward_details}). We use training seed $42$ for the main results unless
otherwise specified. We average over training seeds $42$, $43$, and $44$
when comparing training runs (\Cref{tab:training_seed_stability}) and
reporting H200 training costs (\Cref{tab:h200_training_cost}). For each
trained model, we average scores over the three decoding seeds first.

For TOMG, MUMO, and TDC, we evaluate the last-epoch checkpoint. For Codon and
Rhea, both arms use predeclared development-set checkpoint selection
(\Cref{app:crossmodal}); this accounts for the different GRPO steps reported in
\Cref{tab:codon_main}.

\textbf{Answer-token weighting control.}
TRACE introduces additional supervised trace tokens, reducing the relative
weight of the answer span under a uniform token-level loss. We therefore use
answer-token weight $\alpha=2$ for the main TOMG TRACE SFT run. Answer-only SFT
requires no corresponding adjustment because all supervised tokens belong to
the answer.

We additionally retrain TRACE with uniform weighting ($\alpha=1$), keeping the
data, SFT and GRPO recipes, outcome reward, training seed, and evaluation
protocol unchanged. After GRPO, this arm reaches $0.5812$ average
$\mathrm{SR}\times\mathrm{Sim}$, compared with $0.5762$ for the main
$\alpha=2$ configuration and $0.5165$ for the matched answer-only baseline
(\Cref{tab:answer_weight_control}). The TRACE gain therefore does not depend on
answer-token reweighting.

\begin{table}[!ht]
  \centering
  \small
  \setlength{\tabcolsep}{7pt}
  \renewcommand{\arraystretch}{1.12}
  \caption{\textbf{Answer-token reweighting control on TOMG.}
  Qwen3-1.7B average $\mathrm{SR}\!\times\!\mathrm{Sim}$ under the
  main TOMG protocol. Removing the TRACE-only reweighting leaves the
  $+$GRPO advantage over the matched answer-only arm intact.  Cells are
  mean$\pm$std over generation seeds 42/43/44.}
  \label{tab:answer_weight_control}
  \begin{tabular}{lccc}
    \toprule
    Arm & $\alpha$ & SFT & SFT$+$GRPO \\
    \midrule
    SFT-SMILES & n/a
      & $0.3968_{\pm 0.0077}$
      & $0.5165_{\pm 0.0001}$ \\
    SFT-TRACE & $1$
      & $0.4225_{\pm 0.0007}$
      & $\mathbf{0.5812}_{\pm 0.0005}$ \\
    SFT-TRACE (main) & $2$
      & $0.4251_{\pm 0.0005}$
      & $0.5762_{\pm 0.0004}$ \\
    \bottomrule
  \end{tabular}
\end{table}

\subsection{Outcome Rewards}
\label{app:reward_details}

All main TRACE and matched answer-only arms use answer-only outcome rewards:
the generated trace is not inspected by these rewards. We first describe the
RePO objective used for the free-form baseline, followed by the task-specific
rewards used in our matched comparisons.

\textbf{RePO reward and reproduction.}
The RePO paper~\citep{li2026referenceguidedpolicyoptimizationmolecular}
describes a reference-guided GRPO reward consisting of a binary
property-improvement term plus Tanimoto similarity. For candidate molecule $m$
and input molecule $m_0$,
\begin{align}
r_{\mathrm{RePO}}(m,m_0)
&= r_{\mathrm{prop}}(m,m_0)+r_{\mathrm{struct}}(m,m_0), \\
r_{\mathrm{struct}}(m,m_0)
&= \frac{|FP(m)\cap FP(m_0)|}{|FP(m)\cup FP(m_0)|}, \\
r_{\mathrm{prop}}(m,m_0)
&=
\begin{cases}
1, & F(m)\ge F(m_0)
\quad \text{for an increase instruction},\\
1, & F(m)\le F(m_0)
\quad \text{for a decrease instruction},\\
0, & \text{otherwise}.
\end{cases}
\end{align}
Its public implementation instead applies validity, non-noop, and similarity
gates followed by the continuous shaped reward
\begin{equation}
r_{\mathrm{RePO}}^{\mathrm{impl}}
=
0.3T
+
0.7\,\operatorname{clip}
\left(
\frac{\Delta_{\mathbf{c}}F}{\sigma_F},
-1,1
\right),
\end{equation}
where $T$ is Morgan-radius-2, 2048-bit Tanimoto similarity,
$\Delta_{\mathbf{c}}F$ is the property change signed in the requested direction,
and $\sigma_F$ is the corresponding property scale. All RePO results in this
paper optimize this implementation-level objective rather than our
task-specific rewards. For MUMO and TDC properties not defined by RePO, we use
the corresponding benchmark oracle while retaining the RePO reward shape and
gates. Trainer, KL coefficient, epoch budget, and evaluation protocol match the
corresponding $+$GRPO comparisons except for the method-specific objective.
\Cref{app:uniform_grpo_collapse} further discusses the fidelity of our TOMG
reproduction.

\textbf{Matched task-specific rewards.}
Let
$T=\mathrm{Tan}(\mathbf{s}_{\mathrm{out}},\mathbf{s}_{\mathrm{in}})$.
TOMG \textsc{MolOpt} gives positive reward only to valid, non-noop outputs that
improve the requested property while retaining a minimum similarity of $0.1$:
\begin{equation}
R_{\mathrm{MolOpt}}
=
\mathbf{1}\!\left[
\mathrm{valid}
\wedge
\mathrm{non\mbox{-}noop}
\wedge
\mathrm{dir.\mbox{-}correct}
\wedge
T\ge 0.1
\right]
(1+0.3T).
\end{equation}

TOMG \textsc{Structure} instead uses the benchmark's operation-specific
structural score $S_{\mathrm{struct}}\in[0,1]$:
\begin{equation}
R_{\mathrm{Struct}}
=
\mathbf{1}\!\left[
\mathrm{valid}
\wedge
\mathrm{non\mbox{-}noop}
\wedge
\mathrm{scaffold}
\wedge
S_{\mathrm{struct}}>0
\right]
(0.3T+0.7S_{\mathrm{struct}}).
\end{equation}
Here, $\mathrm{scaffold}$ requires $T\ge0.4$,
$H_{\mathrm{out}}/H_{\mathrm{in}}\ge0.65$, and $H_{\mathrm{out}}\ge4$,
where $H_{\mathrm{in}}$ and $H_{\mathrm{out}}$ are the input and output
heavy-atom counts.
For MUMO, let $K$ be the number of requested properties and $k$ the number
satisfied by the output. We use the tiered reward
\begin{equation}
R_{\mathrm{MUMO}}
=
\begin{cases}
0.4+0.6T, & k=K,\\
0.3\,k/K, & 0<k<K,\\
0, & k=0.
\end{cases}
\end{equation}
Every all-property success therefore outranks every partial success, while
similarity ranks candidates within the successful tier.

TDC uses the corresponding benchmark oracle in place of the TOMG
property-direction test:
\begin{equation}
R_{\mathrm{TDC}}
=
\mathbf{1}\!\left[
\mathrm{valid}
\wedge
\mathrm{non\mbox{-}noop}
\wedge
F_{\mathrm{task}}(\mathbf{s}_{\mathrm{out}})
>
F_{\mathrm{task}}(\mathbf{s}_{\mathrm{in}})
\right]
(1+0.3T),
\end{equation}
where $F_{\mathrm{task}}$ is the TDC oracle for \textsc{DRD2}, \textsc{QED},
or \textsc{LogP}.

\textbf{Molecular no-op handling.}
For TOMG, MUMO, and TDC, no-ops are detected by equality of RDKit-canonicalized
input and output SMILES. TOMG \textsc{MolOpt} rejects canonical no-ops directly.
For RePO-style continuous rewards, we additionally suppress numerical property
noise by setting the reward to zero when the canonical molecules are identical
and the normalized property change is below $\epsilon=10^{-3}$. We use a
similarity floor of $0.1$. The TOMG property scales are
$\sigma_{\text{LogP}}=0.81$, $\sigma_{\text{MR}}=9.20$, and
$\sigma_{\text{QED}}=0.089$, computed from the mean curated target delta of the
corresponding training split. The TOMG \textsc{Structure} reward uses
$(w_{\mathrm{sim}},w_{\mathrm{struct}})=(0.3,0.7)$.

\textbf{Codon optimization.}
Let $S_{\mathrm{codon}}$ be the fraction of unchanged codons between the input
and output coding sequence. The outcome reward is
\begin{align}
G_{\mathrm{Codon}}
&=
\mathrm{valid\mbox{-}CDS}
\wedge
\mathrm{length/stop}
\wedge
\mathrm{protein\mbox{-}preserved}
\wedge
\mathrm{non\mbox{-}noop}
\notag\\
&\quad{}\wedge
\mathrm{CAI}\ge\mathrm{target}
\wedge
\mathrm{GC\mbox{-}band},
\\
R_{\mathrm{Codon}}
&=
\mathbf{1}\!\left[G_{\mathrm{Codon}}\right]
(1+0.3S_{\mathrm{codon}}),
\end{align}
where the GC-band gate is active only for rows that specify one.

\textbf{Rhea reaction repair.}
Rhea uses the feasibility reward
\begin{equation}
R_{\mathrm{Rhea}}
=
\mathbf{1}\!\left[
\mathrm{parseable}
\wedge
\mathrm{atom\mbox{-}balanced}
\wedge
\mathrm{charge\mbox{-}balanced}
\wedge
\mathrm{nondegenerate}
\right].
\end{equation}
Similarity to the corrupted input is not part of the task.

\section{Data and Contract Construction}
\label{app:data_construction}

This section specifies how TRACE training targets are constructed from
task-specific facts. We first give the shared sample-level procedure
(\Cref{app:trace_algorithm}), then instantiate its fact layer, contract fields,
and executable checks for TOMG, MUMO, TDC-PairMolGen, Codon optimization, and
Rhea reaction repair. \Cref{tab:framework_instantiation_matrix} summarizes how
these task-specific contracts map onto the common Goal/Local-Edit/Safeguard
($G/L/S$) roles. We conclude with the shared fail-closed construction rule
(\Cref{app:audit_summary}).
All main TRACE corpora are constructed deterministically from task requirements,
reference edits, and tool-computed facts; no LLM authors the per-example trace.
LLM-authored construction controls are introduced separately in
\Cref{app:trace_controls}.

\begin{table}[!t]
\centering
\scriptsize
\setlength{\tabcolsep}{3.5pt}
\renewcommand{\arraystretch}{1.18}

\renewcommand{\tabularxcolumn}[1]{m{#1}}

\caption{
\textbf{TRACE roles across task instantiations and TOMG controls.}
The first five rows show how task-specific TRACE contracts instantiate the
Goal ($G$), Local Edit/evidence ($L$), and Safeguard ($S$) roles. The final
two rows show the TOMG narrative controls used to separate typed contracts
from free-form reasoning and untyped operation cues.
}
\label{tab:framework_instantiation_matrix}

\begin{tabularx}{\linewidth}{
    @{}
    >{\raggedright\arraybackslash}m{0.16\linewidth}
    >{\raggedright\arraybackslash}m{0.20\linewidth}
    >{\raggedright\arraybackslash}m{0.29\linewidth}
    >{\raggedright\arraybackslash}X
    @{}
}
\toprule

Instantiation
    & $G$: goal context
    & $L$: edit / evidence signal
    & $S$: safeguards and checks \\

\midrule

\textbf{TOMG TRACE}
\newline
\textit{Local edit}
    & Requested objective, editing strategy, and property or structural
      intent.
    & Typed
      $(\textsc{site},\textsc{before},\textsc{after})$
      edits that specify the input-specific molecular change.
    & Parent/scaffold preservation, molecular validity, and replay checks for
      the declared edits and group changes. \\

\midrule

\textbf{MUMO TRACE}
\newline
\textit{Local / partially diffuse}
    & Requested property directions and a whole-molecule editing strategy.
    & Local-difference evidence with signed group and heavy-atom changes;
      construction records whether the edit is
      \emph{extractable}, \emph{partial}, or \emph{diffuse}.
    & Preservation of verifier-supported groups, together with validity,
      property-direction, delta, and unchanged-group checks. \\

\midrule

\textbf{TDC TRACE}
\newline
\textit{Diffuse redesign}
    & Target property and its measurement mode for LogP, QED, or DRD2.
    & Structural and property evidence supporting the redesign, without a
      hard local-edit claim.
    & Evidence-consistency and property rechecks; no unsupported preserve
      claim is imposed for diffuse source--target changes. \\

\midrule

\textbf{Codon TRACE}
\newline
\textit{Indexed sequence edit}
    & Increase human CAI while preserving the encoded protein and, when
      specified, the GC range.
    & Sparse indexed codon substitutions
      (\texttt{pos:before>after}) executed against the source sequence.
    & Position/source checks, synonymous substitutions, start/stop
      preservation, protein identity, and CAI/GC constraints. \\

\midrule

\textbf{Rhea TRACE}
\newline
\textit{Indexed reaction repair}
    & Restore feasibility of a corrupted biochemical reaction.
    & Sparse slot-level coefficient, deletion, or side-move edits forming an
      executable repair program.
    & Parseability, nondegeneracy, and atom/charge-balance checks on the
      repaired reaction. \\

\midrule
\midrule

\textbf{narrative}
\newline
\textit{Control}
    & Free-form description of the requested property or structural change.
    & Free-form reasoning without a dedicated executable edit field.
    & No native replayable preserve or check fields; coarse claims are
      recoverable only through the retrofit parser. \\

\midrule

\textbf{narrative + ops}
\newline
\textit{Control}
    & The same free-form goal description.
    & The narrative augmented with deterministic untyped cues such as
      \emph{remove Cl} or \emph{add S}, but without
      site--before--after binding.
    & No native preserve or replay-check fields, isolating explicit operation
      cues from the full TRACE contract. \\

\bottomrule
\end{tabularx}
\end{table}

\subsection{TRACE Construction Procedure}
\label{app:trace_algorithm}

\begin{figure}[t]
    \centering
    \includegraphics[width=\linewidth]{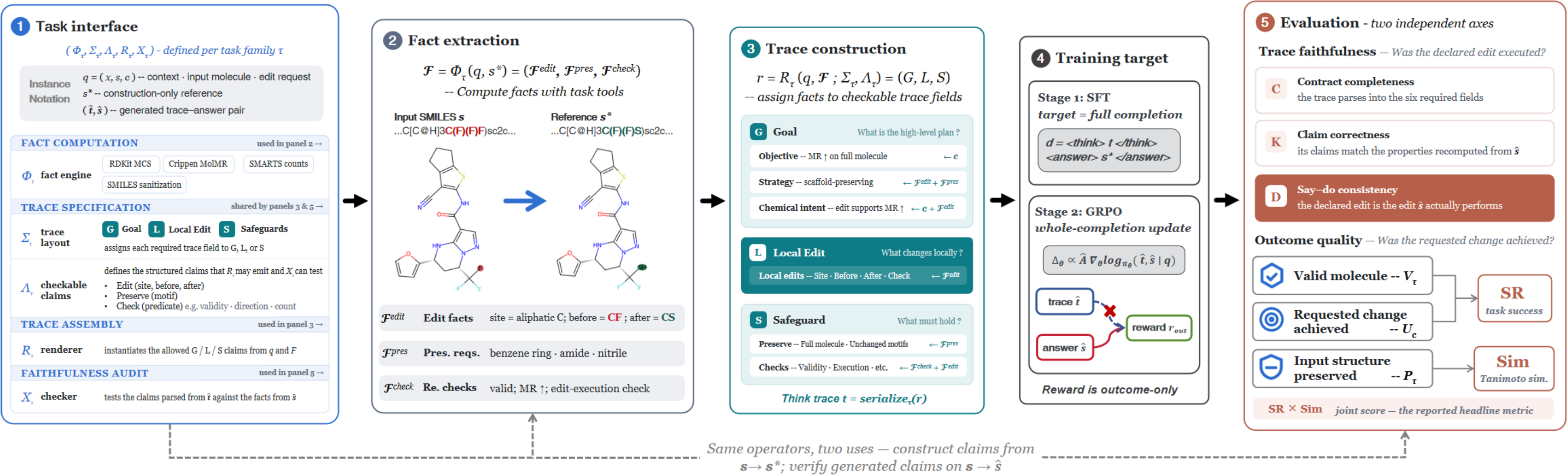}
    \caption{\textbf{TRACE data construction and verification.}
    Task-specific tools extract edit, preservation, and check facts
    from an input--reference pair. The renderer combines these facts
    with the query to construct a Goal--Local Edit--Safeguard trace,
    which is serialized and paired with the reference answer for SFT.
    Subsequent GRPO uses an outcome-only reward.
    Verification reuses the extractor and checker to compare the
    generated trace with facts recomputed from the input--answer pair,
    without a reference answer.
    The molecular pair is illustrative.}
    \label{fig:trace_data_construction}
\end{figure}

For each task family $\tau$, we use the fixed interface
$\mathcal{I}_{\tau}
=
(\Phi_{\tau},\Sigma_{\tau},\Lambda_{\tau},
\mathcal{R}_{\tau},\mathcal{X}_{\tau})$
defined in \Cref{sec:method:trace}.
The interface components, including the checker, are shared across
examples, while the extracted facts and the Goal, Local Edit, and
Safeguard contents are instantiated for each input--reference pair.
\Cref{fig:trace_data_construction} illustrates this construction,
and \Cref{alg:trace_construction} specifies the sample-level procedure.

At evaluation, the extractor $\Phi_{\tau}$ recomputes facts from
the input--answer pair, and the checker $\mathcal{X}_{\tau}$ tests
the generated trace against these facts
(\Cref{sec:method:evaluation}).
The same verification procedure is reused in the process-reward
and test-time-selection experiments.

\begin{algorithm}[!ht]
\caption{TRACE data construction}
\label{alg:trace_construction}
\begin{algorithmic}[1]
\Require Query $q_i=(x_i,\mathbf{s}_i,\mathbf{c}_i)$ and construction-only
reference $\mathbf{s}^{\star}_i$
\Require Construction components
$(\Phi_{\tau},\Sigma_{\tau},\Lambda_{\tau},\mathcal{R}_{\tau})$
of the task-family interface $\mathcal{I}_{\tau}$
\Ensure Trace--answer training target $d_i$

\State $\mathcal{F}_i
\gets
\Phi_{\tau}(q_i,\mathbf{s}^{\star}_i)$
\Comment{extract facts from $\mathbf{s}_i\to\mathbf{s}^{\star}_i$}

\State $\mathbf{r}_i
\gets
\mathcal{R}_{\tau}
(q_i,\mathcal{F}_i;\Sigma_{\tau},\Lambda_{\tau})$
\Comment{render only licensed claims}

\State $\mathbf{t}_i
\gets
\operatorname{serialize}_{\tau}(\mathbf{r}_i)$

\State $d_i
\gets
\texttt{<think>}\mathbf{t}_i\texttt{</think>}
\texttt{<answer>}\mathbf{s}^{\star}_i\texttt{</answer>}$

\State \Return $d_i$
\end{algorithmic}
\end{algorithm}

\subsection{TOMG Instantiation}
\label{app:tomg_curation}

TOMG provides the most direct local-edit instantiation of TRACE because its
source--target pairs are typically localized and can be represented by
replayable molecular graph changes. The fact extractor identifies the edited
site and its before/after components, together with requested property or
structural operation, preserved-scaffold evidence, and relevant functional-group
count changes.

The renderer maps these facts to the six model-facing fields introduced in
\Cref{sec:method:trace}: \textsc{Objective}, \textsc{Strategy},
\textsc{Chemical intent}, \textsc{Local edits}, \textsc{Preserve}, and
\textsc{Checks}. In particular, \textsc{Local edits} records typed
$(\textsc{site},\textsc{before},\textsc{after})$ transformations, while
\textsc{Preserve} and \textsc{Checks} expose scaffold, validity, and
group-count constraints that can be recomputed from the answer.

A row is rendered only when these claims can be grounded in the extracted facts
and replayed by the executor. The construction audit then replays the local
edit, recomputes the preservation and count checks, and verifies that the
\texttt{<answer>} span is the complete canonical reference molecule. The eight
TOMG rows excluded by this fail-closed procedure are listed in
\Cref{app:dataset_details}.

\subsection{MUMO Instantiation}
\label{app:mumo_instantiation}

MUMO extends TRACE to multi-property editing, where the source--target change
is often less localized than in TOMG. The fact extractor therefore does not
assume that every pair admits a single site-level transformation. Instead, it
records the three requested property directions together with MCS-derived
changed regions, functional-group and heavy-atom count changes, and dominant
molecular motifs.

The renderer adapts the trace to the locality supported by these facts. When a
clear local transformation is identified, it records the corresponding
site-level before/after change. When the transformation is only partly
localized, it reports the supported local changes together with the remaining
net molecular changes. For diffuse transformations, it omits a unique local
edit and records only verifiable aggregate changes. Accordingly, each pair is
classified as \emph{extractable}, \emph{partial}, or \emph{diffuse}; depending
on the MUMO task, $18$--$51\%$ of source--target pairs are diffuse. This
fail-closed treatment avoids attributing a specific
$(\textsc{site},\textsc{before},\textsc{after})$ edit when the source--target
difference does not support one.

Preservation claims follow the same principle. A molecular group is included
in \textsc{Preserve} only when its count is unchanged between the input and
reference target. Property fields encode the requested directions rather than
reference-specific oracle values, so the same claims can be evaluated on model
outputs. The construction audit then recomputes every declared local or
aggregate change and verifies all preservation claims.

\subsection{TDC-PairMolGen Instantiation}
\label{app:tdc_instantiation}

TDC-PairMolGen represents the diffuse-redesign regime of TRACE. Its training
pairs have a mean source--target Tanimoto similarity of approximately $0.43$,
and $95$--$99\%$ involve scaffold hops. Unlike TOMG, these pairs therefore
rarely admit either a unique
$(\textsc{site},\textsc{before},\textsc{after})$ transformation or a stable
substructure that can be declared preserved.

TRACE adapts the trace to this weaker structural correspondence rather than
forcing a local-edit interpretation. \textsc{Objective} states the requested
property change, while \textsc{Mode decision} records the type of evidence
available for that property. \textsc{Structural evidence} and
\textsc{Property evidence} then report only recomputable source--target
changes, without asserting a unique local edit. When no stable preservation
claim can be supported, the trace instead constrains its own assertions:
incomplete evidence is marked explicitly, and unsupported local or causal
interpretations are omitted.

The form of property evidence depends on the oracle:

\begin{itemize}
\item \textbf{Additive (\textsc{LogP}).}
Penalized logP admits approximately atom-additive Crippen contributions.
The trace can therefore report supported group-level directional
contributions together with the recomputed property change.
\item \textbf{Component (\textsc{QED}).}
QED is not additive at the functional-group level. The trace reports only
changes in QED components that can be recomputed directly and does not
attribute the overall QED change to a particular molecular group.
\item \textbf{Oracle (\textsc{DRD2}).}
DRD2 activity is scored by a whole-molecule classifier and has no valid
local decomposition into group-level contributions. The trace therefore
reports the classifier-score change and any directly supported
pharmacophore evidence, without assigning causal credit to a local motif.
\end{itemize}

All fields are rendered deterministically from RDKit and task-oracle outputs. At audit time, the same quantities are recomputed from the generated molecule rather than taken from the construction target. For TDC, the renderer further restricts claims to the available evidence: it avoids unsupported causal attributions, surfaces counter-evidence, and explicitly marks partial or missing mechanistic evidence.

\subsection{Codon and Rhea Instantiations}
\label{app:codon_rhea_instantiation}

Codon optimization and Rhea reaction repair extend TRACE beyond molecular
graph editing. In both tasks, the desired transformation can be represented as
a sparse indexed edit program. This gives a direct executable correspondence
between the rendered trace and the final answer: the constructor derives a
legal program, the renderer exposes the supported edits and constraints, and a
task-native executor applies the program and verifies the result.

\textbf{Codon optimization.}
The fact layer records the indexed coding sequence, synonymous alternatives,
human codon adaptiveness, the row-specific CAI target, any GC-content
constraint, and the locked start and terminal-stop positions. During
construction, synonymous substitutions are considered in descending
$\Delta\log$-adaptiveness order until the CAI target is reached or the
$16$-edit budget is exhausted.

The renderer expresses these facts through \textsc{Objective},
\textsc{Strategy}, \textsc{Codon edits}, \textsc{Property intent},
\textsc{Preserve}, and \textsc{Checks}. The answer is a sparse edit program
with entries of the form \texttt{pos:before>after}, for example
\texttt{5:CUG>CUC | 12:GCC>GCU}. The executor copies all unmentioned codons
from the input and applies only the listed substitutions.

A program is rejected if it contains an invalid position, an incorrect
\texttt{before} codon, duplicate or no-op edits, a nonsynonymous substitution,
or a modification to the locked start or terminal stop. The construction audit
then verifies protein preservation and attainment of the CAI target and, when
specified, the GC-content constraint.

\textbf{Rhea reaction repair.}
The fact layer records the corrupted reaction, indexed participant slots,
molecular formulas and charges, and the sparse repair program needed to restore
a balanced reaction. The corruption process perturbs coefficients, removes
participants, or moves participants across reaction sides, as detailed in
\Cref{app:dataset_details}.

The renderer exposes the supported slot-indexed repairs, including coefficient
changes, participant drops, and side moves, and the answer is the corresponding
executable program. The executor applies these edits and verifies parseability,
nondegeneracy, atom balance, and charge balance.

The original Rhea reaction is used only to construct the supervised repair
target. Evaluation does not require exact recovery of that reference reaction;
any feasible output satisfying the balance constraints is accepted. Further
task-level analyses are provided in \Cref{app:crossmodal}.

\subsection{Construction Audit Summary}
\label{app:audit_summary}

TRACE construction follows a shared fail-closed rule: a supervised row is kept
only when every rendered claim is supported by the task-specific fact layer and
can be verified against the construction target by the corresponding executor
or checker. Rows with unsupported or unverifiable claims are discarded rather
than completed with inferred explanatory content.

For molecular tasks, the \texttt{<answer>} span contains the complete canonical
reference molecule. For Codon and Rhea, it contains the sparse executable edit
program applied to the input. In all cases, the reference is used only to
construct the supervised target. At evaluation time, task success is recomputed
from the generated answer and does not require recovery of the construction
reference.

\section{Additional Experiments and Analyses}
\label{app:additional_experiments}

This section extends the main results along five complementary directions. We
first test whether TRACE's gain is robust to the choice of RL optimizer
(\Cref{app:optimizer_robustness}) and whether the same executable-contract
supervision transfers beyond molecular graph editing
(\Cref{app:crossmodal}). We then characterize the TRACE verifier and its uses
for auditing, process feedback, and test-time selection
(\Cref{app:selfboot_utilities}). Trace-surface controls test whether the same
benefit can be recovered through prompting, free-form reasoning supervision, or
LLM-based construction (\Cref{app:trace_controls}). Finally, training and
inference interventions examine why TRACE improves editing and provide evidence
that Local Edit carries most of the action-relevant signal
(\Cref{app:mechanism_appendix}).

\subsection{Optimizer Robustness}
\label{app:optimizer_robustness}

We test whether TRACE's gains depend on GRPO by changing only the RL optimizer
while keeping the training data, initialization, and outcome reward fixed. In
addition to GRPO~\citep{shao2024deepseekmathpushinglimitsmathematical}, we
evaluate GSPO~\citep{zheng2025groupsequencepolicyoptimization},
RLOO~\citep{ahmadian2024basicsrevisitingreinforcestyle}, and
CISPO~\citep{minimax2025minimaxm1scalingtesttimecompute} under the same comparison.

\begin{table}[!htbp]
\centering
\small
\setlength{\tabcolsep}{3.2pt}
\renewcommand{\arraystretch}{1.12}
\caption{\textbf{Optimizer robustness on TOMG-Bench with Qwen3-1.7B.}
Results are averaged over all six tasks; cells are mean$\pm$std over generation
seeds 42/43/44. Bold marks the better method between SFT-SMILES$+$GRPO and
SFT-TRACE$+$GRPO under each optimizer.}
\label{tab:optimizer_robustness_avg}
\resizebox{\linewidth}{!}{
\begin{tabular}{c*{8}{c}}
\toprule
Metric
& \multicolumn{2}{c}{GRPO}
& \multicolumn{2}{c}{GSPO}
& \multicolumn{2}{c}{RLOO}
& \multicolumn{2}{c}{CISPO} \\
\cmidrule(lr){2-3}
\cmidrule(lr){4-5}
\cmidrule(lr){6-7}
\cmidrule(lr){8-9}
& SMILES
& TRACE
& SMILES
& TRACE
& SMILES
& TRACE
& SMILES
& TRACE \\
\midrule
SR
& $0.6709_{\pm 0.0002}$
& $\mathbf{0.7564}_{\pm 0.0007}$
& $0.6711_{\pm 0.0007}$
& $\mathbf{0.7520}_{\pm 0.0023}$
& $0.6923_{\pm 0.0006}$
& $\mathbf{0.7694}_{\pm 0.0006}$
& $0.6706_{\pm 0.0002}$
& $\mathbf{0.7456}_{\pm 0.0008}$ \\
Sim
& $\mathbf{0.7727}_{\pm 0.0000}$
& $0.7528_{\pm 0.0009}$
& $\mathbf{0.7655}_{\pm 0.0002}$
& $0.7463_{\pm 0.0008}$
& $\mathbf{0.7764}_{\pm 0.0001}$
& $0.7485_{\pm 0.0006}$
& $\mathbf{0.7728}_{\pm 0.0002}$
& $0.7260_{\pm 0.0001}$ \\
SR$\times$Sim
& $0.5165_{\pm 0.0001}$
& $\mathbf{0.5762}_{\pm 0.0004}$
& $0.5145_{\pm 0.0005}$
& $\mathbf{0.5734}_{\pm 0.0013}$
& $0.5384_{\pm 0.0004}$
& $\mathbf{0.5842}_{\pm 0.0008}$
& $0.5161_{\pm 0.0001}$
& $\mathbf{0.5603}_{\pm 0.0008}$ \\
\bottomrule
\end{tabular}
}
\end{table}

\begin{figure}[!htbp]
    \centering
    \includegraphics[width=\linewidth]{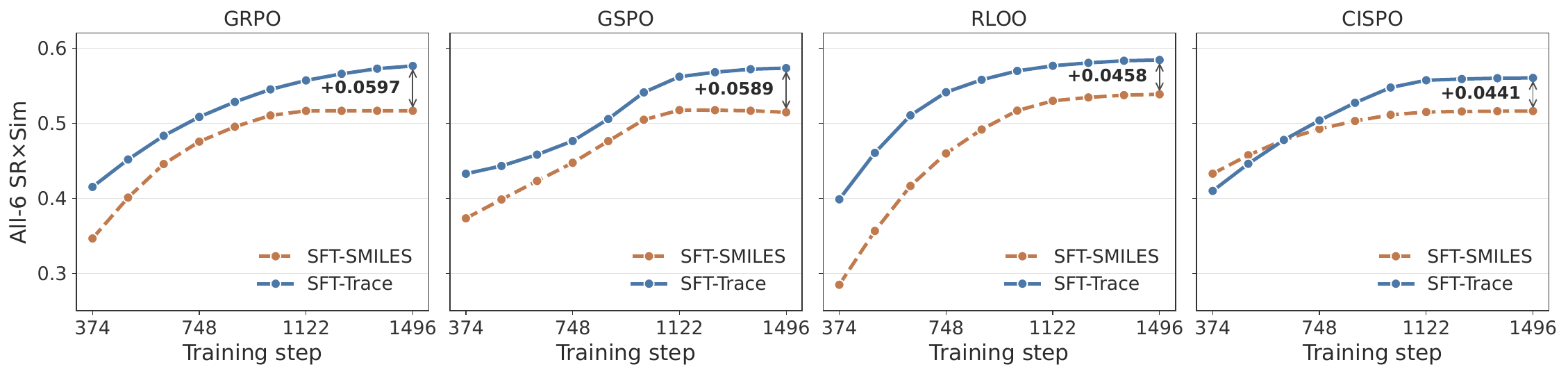}
    \caption{\textbf{Optimizer robustness on TOMG.} All-task
    per-sample $\mathrm{SR}\!\times\!\mathrm{Sim}$ under GRPO, GSPO, RLOO, and
    CISPO (Qwen3-1.7B, generation seeds 42/43/44). TRACE finishes above the
    matched answer-only arm for every optimizer.}
    \label{fig:optimizer_curves}
\end{figure}

TRACE improves the final $\mathrm{SR}\!\times\!\mathrm{Sim}$ under all optimizers, with gains of about $0.044$--$0.060$
(\Cref{tab:optimizer_robustness_avg}). The training curves in
\Cref{fig:optimizer_curves} show that this advantage is not confined to the final checkpoint: TRACE stays ahead through most of training under GRPO, GSPO,
and RLOO, while under CISPO it overtakes the answer-only arm after the early
stage and remains ahead thereafter. The per-task results show the same pattern,
with TRACE leading in 15 of 18 task--optimizer comparisons
(\Cref{tab:optimizer_robustness_tomg_1p7b}). The gain is therefore robust to
the choice of RL optimizer and is not driven by a single subtask.

\begin{table}[!htbp]
    \centering
    \scriptsize
    \setlength{\tabcolsep}{3.2pt}
    \renewcommand{\arraystretch}{1.08}
    \caption{\textbf{Per-task optimizer robustness on TOMG-Bench.}
    Qwen3-1.7B results under GSPO, RLOO, and CISPO; cells are
    mean$\pm$std over generation seeds 42/43/44. Within each optimizer and
    metric, the better mean is \textbf{bold}.}
    \label{tab:optimizer_robustness_tomg_1p7b}
    \resizebox{\textwidth}{!}{
    \begin{tabular}{ccc*{6}{c}}
    \toprule
    \makecell[c]{Task\\Type}
    & Task
    & Metric
    & \multicolumn{2}{c}{GSPO}
    & \multicolumn{2}{c}{RLOO}
    & \multicolumn{2}{c}{CISPO} \\
    \cmidrule(lr){4-5}
    \cmidrule(lr){6-7}
    \cmidrule(lr){8-9}
    & &
    & \makecell[c]{SFT-SMILES}
    & \makecell[c]{SFT-Trace}
    & \makecell[c]{SFT-SMILES}
    & \makecell[c]{SFT-Trace}
    & \makecell[c]{SFT-SMILES}
    & \makecell[c]{SFT-Trace} \\
    \midrule

    \multirow{9}{*}{\makecell[c]{Property\\Optimization}}
    & \multirow{3}{*}{LogP}
    & SR
    & $\underline{0.7204}_{\pm 0.0011}$
    & $\mathbf{0.8767}_{\pm 0.0012}$
    & $\underline{0.8546}_{\pm 0.0009}$
    & $\mathbf{0.9150}_{\pm 0.0036}$
    & $\underline{0.7515}_{\pm 0.0010}$
    & $\mathbf{0.8768}_{\pm 0.0006}$ \\
    & & Sim
    & $\underline{0.7752}_{\pm 0.0000}$
    & $\mathbf{0.7844}_{\pm 0.0002}$
    & $\mathbf{0.8049}_{\pm 0.0002}$
    & $\underline{0.7616}_{\pm 0.0033}$
    & $\mathbf{0.8037}_{\pm 0.0002}$
    & $\underline{0.7283}_{\pm 0.0008}$ \\
    & & SR$\times$Sim
    & $\underline{0.5555}_{\pm 0.0008}$
    & $\mathbf{0.6956}_{\pm 0.0012}$
    & $\underline{0.6890}_{\pm 0.0007}$
    & $\mathbf{0.7100}_{\pm 0.0014}$
    & $\underline{0.5924}_{\pm 0.0009}$
    & $\mathbf{0.6630}_{\pm 0.0008}$ \\

    \cmidrule(lr){2-9}

    & \multirow{3}{*}{MR}
    & SR
    & $\underline{0.6789}_{\pm 0.0004}$
    & $\mathbf{0.7985}_{\pm 0.0057}$
    & $\underline{0.7843}_{\pm 0.0019}$
    & $\mathbf{0.8267}_{\pm 0.0034}$
    & $\underline{0.6795}_{\pm 0.0014}$
    & $\mathbf{0.7897}_{\pm 0.0022}$ \\
    & & Sim
    & $\mathbf{0.7784}_{\pm 0.0002}$
    & $\underline{0.7720}_{\pm 0.0045}$
    & $\mathbf{0.8107}_{\pm 0.0003}$
    & $\underline{0.7672}_{\pm 0.0005}$
    & $\mathbf{0.8035}_{\pm 0.0001}$
    & $\underline{0.7292}_{\pm 0.0007}$ \\
    & & SR$\times$Sim
    & $\underline{0.5303}_{\pm 0.0003}$
    & $\mathbf{0.6193}_{\pm 0.0026}$
    & $\mathbf{0.6394}_{\pm 0.0017}$
    & $\underline{0.6391}_{\pm 0.0027}$
    & $\underline{0.5477}_{\pm 0.0012}$
    & $\mathbf{0.5956}_{\pm 0.0015}$ \\

    \cmidrule(lr){2-9}

    & \multirow{3}{*}{QED}
    & SR
    & $\underline{0.4867}_{\pm 0.0005}$
    & $\mathbf{0.5843}_{\pm 0.0008}$
    & $\underline{0.4643}_{\pm 0.0005}$
    & $\mathbf{0.6305}_{\pm 0.0028}$
    & $\underline{0.4697}_{\pm 0.0004}$
    & $\mathbf{0.6215}_{\pm 0.0008}$ \\
    & & Sim
    & $\mathbf{0.7855}_{\pm 0.0004}$
    & $\underline{0.7657}_{\pm 0.0010}$
    & $\mathbf{0.8087}_{\pm 0.0001}$
    & $\underline{0.7609}_{\pm 0.0044}$
    & $\mathbf{0.7921}_{\pm 0.0004}$
    & $\underline{0.7152}_{\pm 0.0021}$ \\
    & & SR$\times$Sim
    & $\underline{0.3830}_{\pm 0.0005}$
    & $\mathbf{0.4556}_{\pm 0.0014}$
    & $\underline{0.3741}_{\pm 0.0004}$
    & $\mathbf{0.4833}_{\pm 0.0014}$
    & $\underline{0.3709}_{\pm 0.0004}$
    & $\mathbf{0.4649}_{\pm 0.0010}$ \\

    \midrule

    \multirow{9}{*}{\makecell[c]{Structure\\Optimization}}
    & \multirow{3}{*}{Add}
    & SR
    & $\underline{0.7015}_{\pm 0.0012}$
    & $\mathbf{0.7764}_{\pm 0.0060}$
    & $\underline{0.7008}_{\pm 0.0009}$
    & $\mathbf{0.7029}_{\pm 0.0008}$
    & $\mathbf{0.7183}_{\pm 0.0012}$
    & $\underline{0.7005}_{\pm 0.0009}$ \\
    & & Sim
    & $\mathbf{0.7607}_{\pm 0.0003}$
    & $\underline{0.7276}_{\pm 0.0008}$
    & $\mathbf{0.7639}_{\pm 0.0000}$
    & $\underline{0.7562}_{\pm 0.0005}$
    & $\mathbf{0.7715}_{\pm 0.0004}$
    & $\underline{0.7434}_{\pm 0.0015}$ \\
    & & SR$\times$Sim
    & $\underline{0.5350}_{\pm 0.0010}$
    & $\mathbf{0.5882}_{\pm 0.0042}$
    & $\underline{0.5355}_{\pm 0.0007}$
    & $\mathbf{0.5407}_{\pm 0.0006}$
    & $\mathbf{0.5528}_{\pm 0.0010}$
    & $\underline{0.5441}_{\pm 0.0008}$ \\

    \cmidrule(lr){2-9}

    & \multirow{3}{*}{Del}
    & SR
    & $\underline{0.7269}_{\pm 0.0009}$
    & $\mathbf{0.7552}_{\pm 0.0031}$
    & $\underline{0.6602}_{\pm 0.0012}$
    & $\mathbf{0.8061}_{\pm 0.0012}$
    & $\underline{0.7301}_{\pm 0.0003}$
    & $\mathbf{0.7677}_{\pm 0.0025}$ \\
    & & Sim
    & $\mathbf{0.7351}_{\pm 0.0004}$
    & $\underline{0.6743}_{\pm 0.0016}$
    & $\mathbf{0.7133}_{\pm 0.0002}$
    & $\underline{0.6910}_{\pm 0.0006}$
    & $\mathbf{0.6991}_{\pm 0.0006}$
    & $\underline{0.6886}_{\pm 0.0003}$ \\
    & & SR$\times$Sim
    & $\mathbf{0.5405}_{\pm 0.0008}$
    & $\underline{0.5340}_{\pm 0.0022}$
    & $\underline{0.4680}_{\pm 0.0007}$
    & $\mathbf{0.5716}_{\pm 0.0009}$
    & $\underline{0.5162}_{\pm 0.0002}$
    & $\mathbf{0.5463}_{\pm 0.0016}$ \\

    \cmidrule(lr){2-9}

    & \multirow{3}{*}{Sub}
    & SR
    & $\underline{0.7124}_{\pm 0.0009}$
    & $\mathbf{0.7207}_{\pm 0.0002}$
    & $\underline{0.6898}_{\pm 0.0005}$
    & $\mathbf{0.7353}_{\pm 0.0006}$
    & $\underline{0.6747}_{\pm 0.0003}$
    & $\mathbf{0.7172}_{\pm 0.0016}$ \\
    & & Sim
    & $\mathbf{0.7583}_{\pm 0.0003}$
    & $\underline{0.7538}_{\pm 0.0009}$
    & $\mathbf{0.7567}_{\pm 0.0000}$
    & $\underline{0.7544}_{\pm 0.0014}$
    & $\mathbf{0.7670}_{\pm 0.0001}$
    & $\underline{0.7516}_{\pm 0.0011}$ \\
    & & SR$\times$Sim
    & $\underline{0.5424}_{\pm 0.0007}$
    & $\mathbf{0.5474}_{\pm 0.0002}$
    & $\underline{0.5247}_{\pm 0.0004}$
    & $\mathbf{0.5603}_{\pm 0.0004}$
    & $\underline{0.5166}_{\pm 0.0002}$
    & $\mathbf{0.5477}_{\pm 0.0012}$ \\

    \midrule

    \multirow{3}{*}{\makecell[c]{All\\Tasks}}
    & \multirow{3}{*}{Avg}
    & SR
    & $\underline{0.6711}_{\pm 0.0007}$
    & $\mathbf{0.7520}_{\pm 0.0023}$
    & $\underline{0.6923}_{\pm 0.0006}$
    & $\mathbf{0.7694}_{\pm 0.0006}$
    & $\underline{0.6706}_{\pm 0.0002}$
    & $\mathbf{0.7456}_{\pm 0.0008}$ \\
    & & Sim
    & $\mathbf{0.7655}_{\pm 0.0002}$
    & $\underline{0.7463}_{\pm 0.0008}$
    & $\mathbf{0.7764}_{\pm 0.0001}$
    & $\underline{0.7485}_{\pm 0.0006}$
    & $\mathbf{0.7728}_{\pm 0.0002}$
    & $\underline{0.7260}_{\pm 0.0001}$ \\
    & & SR$\times$Sim
    & $\underline{0.5145}_{\pm 0.0005}$
    & $\mathbf{0.5734}_{\pm 0.0013}$
    & $\underline{0.5384}_{\pm 0.0004}$
    & $\mathbf{0.5842}_{\pm 0.0008}$
    & $\underline{0.5161}_{\pm 0.0001}$
    & $\mathbf{0.5603}_{\pm 0.0008}$ \\

    \bottomrule
    \end{tabular}
    }
\end{table}

\subsection{Cross-Modal Executable Tasks}
\label{app:crossmodal}

The optimizer results above show that TRACE's gains are not tied to a particular
RL objective. We next ask whether the same executable-contract supervision
extends beyond molecular graph editing. Codon optimization and Rhea reaction
repair provide two such settings: their answers are sparse executable programs
rather than molecules, as illustrated in
\Cref{fig:crossmodal_trace_surface_examples}.

In both tasks, we compare matched answer-only and TRACE training under the same
Qwen3-1.7B backbone, SFT/GRPO recipe, outcome reward, and executable answer
format; TRACE differs only by placing the task-specific contract before the
answer. Construction and dataset details are given in
\Cref{app:codon_rhea_instantiation,app:dataset_details}. Both experiments use
outcome-only GRPO and $300$ held-out prompts evaluated over generation seeds
42/43/44.

\begin{figure}[!ht]
    \centering
    \scriptsize
    \newcommand{\xmodaltracecard}[3]{%
        {\setlength{\fboxsep}{0pt}\setlength{\fboxrule}{0.35pt}%
        \fbox{\begin{minipage}[t]{\dimexpr#1-2\fboxrule\relax}
            \colorbox{black}{\makebox[\linewidth][l]{\rule[-2.2pt]{0pt}{10pt}\hspace{3pt}\color{white}\sffamily\bfseries #2}}
            \vspace{2pt}
            \hspace{3pt}\begin{minipage}{\dimexpr\linewidth-6pt\relax}
            #3
            \end{minipage}
            \vspace{3pt}
        \end{minipage}}}%
    }

    \xmodaltracecard{0.99\linewidth}{Codon optimization / TRACE}{%
        \ttfamily\fontsize{5.8}{6.55}\selectfont
        \textless think\textgreater\\
        OBJECTIVE: Raise human CAI to \textgreater= 0.8864 while preserving the encoded protein.\\
        STRATEGY: Replace low-weight codons with synonymous codons that satisfy all stated hard constraints;\\
        \hspace*{1em}keep length, start codon, terminal stop, and every amino acid fixed.\\
        CODON EDITS:\\
        \hspace*{1em}- index 2: GCG -\textgreater{} GCC; aa=A; synonymous=yes; dlogCAI=+0.037970\\
        \hspace*{1em}- index 3: CAA -\textgreater{} CAG; aa=Q; synonymous=yes; dlogCAI=+0.032312\\
        \hspace*{1em}- index 7: UCG -\textgreater{} AGC; aa=S; synonymous=yes; dlogCAI=+0.040773\\
        PROPERTY INTENT: CAI 0.8064 -\textgreater{} 0.9011; GC 0.6762 -\textgreater{} 0.6857.\\
        PRESERVE: protein\_hash=0ebb4897f35e1f2c; protein\_length=34; translate(output)==translate(input).\\
        CHECKS: replay\_edits=target\_cds; answer\_sparse\_execute=target\_cds; all\_edits\_synonymous=yes;\\
        \hspace*{1em}alphabet=ACGU; len\%3=0; start=AUG; terminal\_stop\_unchanged=yes; no\_internal\_stop=yes;\\
        \hspace*{1em}protein\_equal=yes; non\_noop=yes; CAI\textgreater=target=yes.\\
        \textless/think\textgreater\textless answer\textgreater2:GCG\textgreater{}GCC | 3:CAA\textgreater{}CAG | 7:UCG\textgreater{}AGC\textless/answer\textgreater
    }

    \vspace{4pt}
    \xmodaltracecard{0.99\linewidth}{Reaction repair / TRACE}{%
        \ttfamily\fontsize{5.8}{6.55}\selectfont
        \textless think\textgreater\\
        ELEMENT DELTA (left - right, from formulas): Fe:-8; H:+8; N:-8; O:-20\\
        CHARGE DELTA (left - right): -4\\
        EDIT PLAN (slot coefficient changes that zero every delta):\\
        \hspace*{1em}- slot 0 ([Fe+3]): coeff +6 -\textgreater{} -6\\
        \hspace*{1em}- slot 2 (O): coeff +2 -\textgreater{} -2\\
        \hspace*{1em}- slot 3 ([Fe+2]): coeff +2 -\textgreater{} +6\\
        \hspace*{1em}- slot 4 (O=N[O-]): coeff +9 -\textgreater{} +1\\
        \hspace*{1em}- slot 5 ([H+]): coeff -8 -\textgreater{} +8\\
        PRESERVE (slots left unchanged): slot 1\\
        CHECKS: after edits every element delta = 0; charge delta = 0; \textgreater=1 reactant and \textgreater=1 product.\\
        \textless/think\textgreater\textless answer\textgreater0:-6 | 2:-2 | 3:6 | 4:1 | 5:8\textless/answer\textgreater
    }

    \caption{\textbf{Cross-modal executable trace surfaces.}
    Codon answers are sparse synonymous edit programs, while Rhea answers are
    slot-coefficient repair programs. In both settings, TRACE exposes fields
    that a deterministic executor can replay against the answer.}
    \label{fig:crossmodal_trace_surface_examples}
\end{figure}

\subsubsection{Codon Optimization}
\label{app:codon}

\textbf{Setup.}
Both arms emit the same sparse \texttt{pos:before>after} edit program, with
TRACE differing only by placing the executable contract before the answer. The
task-native executor applies the substitutions and evaluates the resulting
coding sequence. SR measures the
fraction of outputs that satisfy the codon-optimization target, Sim measures
similarity to the input sequence, and
$\mathrm{SR}\!\times\!\mathrm{Sim}$ is the per-sample joint metric. We also report the average number of successful synonymous substitutions
and the fraction of outputs that remain below the target CAI.

\begin{table}[htbp]
    \centering
    \small
    \setlength{\tabcolsep}{4.5pt}
    \renewcommand{\arraystretch}{1.15}
    \caption{\textbf{Executable codon edits.}
    Held-out $300$ results for fixed checkpoints; cells are mean$\pm$std over
    generation seeds 42/43/44. Mechanism columns report successful-edit count
    ($\uparrow$) and CAI-below-target failure rate ($\downarrow$).}
    \label{tab:codon_main}
    \resizebox{\textwidth}{!}{%
    \begin{tabular}{ll ccc cc}
    \toprule
    Arm & Stage & SR & Sim & SR$\times$Sim
      & Edit Count $\uparrow$ & CAI-Below $\downarrow$ \\
    \midrule
    answer & SFT & $0.6911_{\pm 0.0042}$ & $\mathbf{0.8767}_{\pm 0.0017}$ & $0.6254_{\pm 0.0036}$ & $7.36_{\pm 0.01}$ & $0.2711_{\pm 0.0057}$ \\
    trace  & SFT & $0.6611_{\pm 0.0063}$ & $0.8352_{\pm 0.0074}$ & $0.5970_{\pm 0.0057}$ & $7.45_{\pm 0.03}$ & $0.2567_{\pm 0.0094}$ \\
    \midrule
    answer & GRPO-348 & $0.6022_{\pm 0.0087}$ & $0.8683_{\pm 0.0043}$ & $0.5474_{\pm 0.0081}$ & $6.84_{\pm 0.02}$ & $0.3478_{\pm 0.0068}$ \\
    trace  & GRPO-261 & $\mathbf{0.7189}_{\pm 0.0031}$ & $0.7891_{\pm 0.0016}$ & $\mathbf{0.6476}_{\pm 0.0028}$ & $\mathbf{7.60}_{\pm 0.02}$ & $\mathbf{0.1533}_{\pm 0.0047}$ \\
    \bottomrule
    \end{tabular}}
\end{table}

\textbf{TRACE improves codon optimization by sustaining enough legal edits to
reach the target.}
After GRPO, TRACE reaches $0.7189$ SR and $0.6476$
$\mathrm{SR}\!\times\!\mathrm{Sim}$, compared with $0.6022$ and $0.5474$
for the answer-only arm (\Cref{tab:codon_main}). This gain comes despite lower
sequence similarity, indicating that TRACE improves task completion rather than
simply preserving the input more conservatively.

The edit statistics help explain the difference. Answer-only GRPO makes fewer
successful substitutions and increases the CAI-below-target failure rate,
whereas TRACE maintains roughly the same edit count while reducing below-target
failures from $0.2567$ to $0.1533$. This suggests that TRACE helps preserve
enough legal synonymous edits to satisfy the CAI objective more reliably.

\subsubsection{Reaction Repair (Rhea)}
\label{app:rhea}

\textbf{Setup.}
Both arms emit the same sparse slot-repair program, which the task-native
executor applies and checks for a parseable, non-degenerate, atom- and
charge-balanced reaction. \emph{Arm} distinguishes answer-only from TRACE
training, while \emph{Stage} reports the SFT and GRPO checkpoints.
SR is the overall repair success rate; SR@depth-3 and SR@depth-4 report success
on reactions whose minimal valid repair requires three or four slot edits,
respectively. Similarity is not used because closeness to the corrupted input
is not a preservation objective.

\begin{table}[H]
    \centering\small
    \setlength{\tabcolsep}{6pt}
    \renewcommand{\arraystretch}{1.12}
    \caption{\textbf{Reaction repair on Rhea.}
Qwen3-1.7B results on $300$ held-out examples, reported as
mean$\pm$std over generation seeds 42/43/44.}
    \label{tab:rhea_repair}
    \begin{tabular}{ll ccc}
    \toprule
    Arm & Stage & SR & SR@depth-3 & SR@depth-4 \\
    \midrule
    answer & SFT  & $0.8167_{\pm0.0000}$ & $\mathbf{0.9118}_{\pm0.0000}$ & $0.6923_{\pm0.0000}$ \\
    trace  & SFT  & $\mathbf{0.8244}_{\pm0.0016}$ & $0.8882_{\pm0.0000}$ & $\mathbf{0.7410}_{\pm0.0036}$ \\
    \midrule
    answer & GRPO & $0.7889_{\pm0.0031}$ & $\mathbf{0.8824}_{\pm0.0000}$ & $0.6667_{\pm0.0073}$ \\
    trace  & GRPO & $\mathbf{0.8311}_{\pm0.0031}$ & $0.8706_{\pm0.0048}$ & $\mathbf{0.7795}_{\pm0.0096}$ \\
    \bottomrule
    \end{tabular}
\end{table}

\textbf{TRACE improves reaction repair, with the largest gain on harder edits.}
After GRPO, TRACE reaches an overall SR of $0.8311$, compared with $0.7889$
for the answer-only arm (\Cref{tab:rhea_repair}). The difference is larger on
depth-4 repairs, where TRACE achieves $0.7795$ SR versus $0.6667$ for
answer-only, while the two methods are much closer on depth-3 cases.

The training trajectories also differ: answer-only GRPO falls below its SFT
initialization, whereas TRACE improves slightly after GRPO. On the matched
$300$ prompts, this yields a paired SR gain of $+0.042$ for TRACE
(McNemar $p=3.7\times10^{-4}$). The advantage therefore appears most clearly
when successful repair requires a longer sequence of coordinated slot edits.

\textbf{Conclusion.}
Together, the Codon and Rhea experiments show that TRACE extends beyond
molecular graph editing and is particularly useful when success requires
coordinating multiple constrained edits. In both tasks, answer-only GRPO
struggles with these harder cases and can even degrade from its SFT
initialization, whereas TRACE retains or improves the required multi-edit
behavior. These results indicate that the executable trace is most useful when the model
must coordinate several constrained edits that answer-only training does not
reliably preserve.

\subsection{Verifier Diagnostics and Utilities}
\label{app:selfboot_utilities}

The TRACE verifier asks whether the generated answer carries out the claims
stated in the trace. This is related to, but different from, task success: a
model may faithfully execute an ineffective edit, or succeed despite an
imperfect trace. We therefore first characterize what the verifier measures and
then test how its reference-answer-free signal can be used during training and
test-time selection.

\subsubsection{Per-Task \texorpdfstring{$C/K/D$}{C/K/D} Definitions}
\label{app:ckd_instantiations}

\Cref{eq:ckd_generic} defines a common verifier interface through the parsed
claim set $A_i$, per-claim support $\mathrm{supp}_{\tau}$, edit agreement
$E_{\tau}$, and safeguard gates $g_{j,i}$. Each task instantiates these
quantities with its own claim types and executable checks, while contract
completeness $C_i$ follows the corresponding task-specific schema.
\Cref{tab:ckd_instantiations} summarizes the six instantiations.

\begin{table}[!ht]
\centering
\scriptsize
\setlength{\tabcolsep}{3.4pt}
\renewcommand{\arraystretch}{1.18}

\caption{
\textbf{Task-specific instantiations of the TRACE verifier.}
Following \Cref{eq:ckd_generic}, each task defines its claims $A_i$,
support score $\mathrm{supp}_{\tau}$, agreement term $E_{\tau}$, and
safeguard gates $g_{j,i}$. Contract completeness $C_i$ follows the
task-specific required schema.
}
\label{tab:ckd_instantiations}

\begin{tabularx}{\linewidth}{
    @{}
    >{\raggedright\arraybackslash}m{0.08\linewidth}
    >{\raggedright\arraybackslash}m{0.19\linewidth}
    >{\raggedright\arraybackslash}m{0.25\linewidth}
    >{\raggedright\arraybackslash}m{0.21\linewidth}
    >{\raggedright\arraybackslash}m{0.19\linewidth}
    @{}
}
\toprule

Contract
    & Claims $A_i$
    & Support $\mathrm{supp}_{\tau}$
    & Agreement $E_{\tau}$
    & Safeguards $g_{j,i}$ \\

\midrule

\textbf{TOMG}
\newline
\textbf{MolOpt}
    & Declared
      $(\textsc{site},\textsc{before},\textsc{after})$
      edit triples.
    & Binary support for each claim based on whether its canonical
      before--after fragment change appears in the edit set recomputed from
      the input--answer pair.
    & Agreement between the declared and recomputed edit sets, accounting for
      both unsupported claims and omitted executed edits.
    & Replay of the declared \textsc{Preserve} and \textsc{Checks}
      conditions. \\

\midrule

\textbf{TOMG}
\newline
\textbf{Structure}
    & Declared structural operation and target groups.
    & Binary support requires the operation to match the request and all
      claimed target groups to be correctly identified.
    & The recomputed group-count changes must realize the declared structural
      operation.
    & Scaffold retention, target-group preservation, size,
      heavy-atom-delta, and other declared preservation checks. \\

\midrule

\textbf{MUMO}
    & Requested property directions and net group- and heavy-atom-delta claims.
    & Agreement between the stated and recomputed property directions and
      group- and heavy-atom-count deltas.
    & Fraction of declared group-count changes realized by the
      input--answer pair.
    & Declared preserved groups must remain unchanged; invalid or degenerate
      outputs fail the safeguard checks. \\

\midrule

\textbf{TDC}
    & Property measurements, deltas, and cited structural evidence.
    & Weighted agreement between stated and recomputed property values,
      deltas, charge, size, and cited evidence.
    & The property change recomputed from the answer must agree with the
      declared target direction.
    & Complete task schema, a valid single-molecule answer, and the
      task-specific evidence constraints. \\

\midrule

\textbf{Codon}
    & Indexed
      $(\textsc{pos},\textsc{before},\textsc{after})$
      codon substitutions.
    & Agreement on the source codon, synonymous replacement, and encoded
      amino-acid identity for each declared edit.
    & Agreement between the declared substitutions and those realized by
      executing the sparse answer program, including undeclared changes.
    & CDS validity, protein identity, locked start/stop codons, non-noop
      output, and required CAI/GC constraints. \\

\midrule

\textbf{Rhea}
    & Declared slot edits together with element- and charge-delta claims.
    & Agreement between declared and recomputed coefficient changes,
      element imbalances, and charge imbalance.
    & Executing the answer slot program must realize the declared repair and
      produce the corresponding balanced reaction.
    & The repaired reaction must be non-degenerate, and the declared
      \textsc{Checks} must replay successfully. \\

\bottomrule
\end{tabularx}
\end{table}

\subsubsection{Why the Main Faithfulness Metric Is \texorpdfstring{$D$}{D}}
\label{app:why_d_focus}

The verifier exposes $C/K/D$, which capture complementary aspects of
the trace--answer relationship. We use $D$ as the primary say--do metric
because it most directly measures whether the edit described in the trace is
carried out in the generated answer.

\textbf{$C$ establishes checkability.}
It verifies that the required trace structure and checkable claims are present.
This is necessary for subsequent verification, but once trained models reliably
emit the schema, $C$ provides little distinction among valid generations.

\textbf{$K$ checks the stated claims.}
It measures whether the claims made in the trace are supported by facts
recomputed from the generated answer. This helps identify unsupported or
incorrect statements, but does not by itself determine whether the trace fully
accounts for the change realized in the answer.

\textbf{$D$ captures say--do consistency.}
It compares the declared edit with the change actually realized by the answer,
while enforcing the relevant preservation and validity conditions. This makes
$D$ the closest match to the quantity of interest: whether the model does what
its trace says. Because the comparison is made against the model's own output
rather than a reference target, it remains distinct from task success. We
therefore report $D$ as the main faithfulness metric and use $C$ and $K$ as
complementary diagnostics.

\textbf{Which errors can a high $D$ miss?}
A model can execute the stated edit and still misreport one of its effects.
In \Cref{fig:complex_mumo_example}, the output realizes the structural
edit ($D=1$), but the trace reports a change of $-10$ heavy atoms when
the molecule loses only two ($K=2/3$). Among outputs with $D\geq0.9$,
at least one claim fails a $K$ check in $0.33\%$ of Structure outputs and
$5.16\%$ of MUMO outputs (\Cref{tab:high_d_k_checks}). We test whether
$K$ helps distinguish such candidates in \Cref{app:tt_selector}.

\begin{table}[!ht]
\centering
\small
\setlength{\tabcolsep}{5.5pt}
\renewcommand{\arraystretch}{1.10}
\caption{\textbf{Claim-check failures among high-$D$ outputs.}
High $D$ means $D\geq0.9$; $K=1$ means that all checks covered by $K$
pass. Structure contains 900 requests with 32 candidates each; MUMO
contains 3,000 requests with three candidates each, covering three property
combinations and seen/unseen splits. Error rates use high-$D$ outputs as
their denominator.}
\label{tab:high_d_k_checks}
\begin{tabular}{lrr}
\toprule
Statistic & Structure & MUMO \\
\midrule
All outputs & 28,800 & 9,000 \\
High-$D$ outputs & 19,411 & 4,105 \\
Mean $K$ at high $D$ & 0.996703 & 0.957770 \\
Mean $D$ at high $D$ & 1.000000 & 0.999951 \\
High-$D$ outputs with $K<1$ & 64 & 212 \\
Rate with $K<1$ at high $D$ & 0.33\% & 5.16\% \\
\bottomrule
\end{tabular}
\end{table}

\subsubsection{Say--Do Consistency Across Scale}
\label{app:faithfulness_scale}

The joint score increases with model size on both TOMG task families
before and after GRPO (\Cref{tab:faithfulness_cross_scale}). After GRPO,
$D$ also increases with scale on Structure. On MolOpt, however, the 4B
model has the highest $D$ ($0.756$), while the 8B model has the highest
joint score ($0.6508$). We next examine when these two measures agree
on individual outputs.

\begin{table}[!htbp]
\centering
\small
\setlength{\tabcolsep}{5.5pt}
\renewcommand{\arraystretch}{1.15}

\caption{\textbf{Say--do consistency and editing performance across scale.}
Say--do $D$ and family-average per-sample
$\mathrm{SR}\!\times\!\mathrm{Sim}$ for TRACE on TOMG-Bench.
$D$ is evaluated on generation seed~42; outcome values are averaged over
generation seeds 42/43/44.}
\label{tab:faithfulness_cross_scale}

\begin{tabular}{ll cc cc}
\toprule
& &
\multicolumn{2}{c}{SFT-TRACE} &
\multicolumn{2}{c}{SFT-TRACE$+$GRPO} \\
\cmidrule(lr){3-4}\cmidrule(l){5-6}
Backbone & Family
& $D$ & SR$\times$Sim
& $D$ & SR$\times$Sim \\
\midrule

\multirow{2}{*}{Qwen3-1.7B}
  & \textsc{MolOpt}    & 0.586 & 0.4333 & 0.332 & 0.6079 \\
  & \textsc{Structure} & 0.574 & 0.4170 & 0.648 & 0.5445 \\
\midrule

\multirow{2}{*}{Qwen3-4B}
  & \textsc{MolOpt}    & 0.622 & 0.4742 & 0.756 & 0.6174 \\
  & \textsc{Structure} & 0.657 & 0.4702 & 0.665 & 0.5710 \\
\midrule

\multirow{2}{*}{Qwen3-8B}
  & \textsc{MolOpt}    & 0.626 & 0.4825 & 0.359 & 0.6508 \\
  & \textsc{Structure} & 0.690 & 0.4927 & 0.698 & 0.5924 \\

\bottomrule
\end{tabular}
\end{table}

\subsubsection{Say--Do \texorpdfstring{$D$}{D} as a Failure/Audit Signal}
\label{app:d_validation}

\textbf{Low $D$ identifies invalid and unchanged outputs.}
We pool $30{,}000$ MolOpt generations from the Qwen3-1.7B SFT-TRACE and
SFT-TRACE$+$GRPO checkpoints at decoding seed $42$. All $1{,}868$ invalid
outputs and $2{,}503$ unchanged molecules fall in the low-$D$ group
(\Cref{tab:d_validation}). The task failure rate is $56.4\%$ in this
group, compared with $34.4\%$ and $35.1\%$ in the middle and high groups.
The rank correlation between $D$ and task failure is weak
(Spearman $\rho=-0.21$). Even a correctly executed edit can move the
property in the wrong direction.

\begin{table}[!ht]
  \centering
  \small
  \setlength{\tabcolsep}{5.5pt}
  \renewcommand{\arraystretch}{1.10}
  \caption{\textbf{Low say--do $D$ concentrates execution failures on MolOpt.}
  Qwen3-1.7B MolOpt generations ($30{,}000$ total from SFT-TRACE and
  SFT-TRACE$+$GRPO; seed $42$) are grouped into low ($D<0.5$), middle
  ($0.5\leq D<0.9$), and high ($D\geq0.9$) levels. Because $[0.2,0.5)$ and
  $[0.8,0.9)$ are empty on this panel, these groups contain the exact same
  samples as the $[0,0.2)$, $[0.2,0.8)$, and $[0.8,1]$ bins in
  \Cref{fig:verifier_utility}a. All $1{,}868$ invalid outputs and $2{,}503$
  no-ops fall in the low-$D$ group.}
  \label{tab:d_validation}
  \begin{tabular}{l r rrrr}
    \toprule
    $D$ group & Outputs & Task failure & Invalid & No-op & Mean Sim \\
    \midrule
    Low ($D<0.5$)            & 14,767 & 0.5638 & 0.1265 & 0.1695 & 0.6364 \\
    Middle ($0.5\leq D<0.9$) &    323 & 0.3437 & 0.0000 & 0.0000 & 0.6111 \\
    High ($D\geq0.9$)        & 14,910 & 0.3510 & 0.0000 & 0.0000 & 0.7343 \\
    \bottomrule
  \end{tabular}
\end{table}

\textbf{Conditioning on feasibility explains this pattern.}
Let $E$ denote the event that the answer is valid and changed, $F$ whether it
faithfully executes the declared edit, and $G$ whether that edit moves the
requested property in the correct direction. Schematically,
\begin{equation}
  D \simeq E\,F,
  \qquad
  r_{\mathrm{out}} \simeq E\,G.
  \label{eq:d_shared_gate}
\end{equation}
Both scores therefore fall when the answer is invalid or unchanged. Once
feasibility is fixed, however, they measure different things: $D$ asks whether
the stated edit was executed, while the task oracle asks whether that edit was
useful.

This separation becomes clear among the $25{,}629$ valid, changed outputs.
Here, $D$ ranks a successful edit above a wrong-direction edit with pooled AUC
$0.515$ (\Cref{tab:d_conditional_alignment}), and the fraction with
$D\geq0.8$ is similar for successful and wrong-direction edits
($59.3\%$ vs.\ $56.3\%$). The unconditional association between $D$ and task
outcome is therefore driven largely by their shared sensitivity to infeasible
outputs. Among feasible edits, $D$ primarily reflects execution consistency
rather than whether the edit improves the requested property.

\begin{table}[!ht]
  \centering
  \small
  \setlength{\tabcolsep}{5.5pt}
  \renewcommand{\arraystretch}{1.10}
  \caption{\textbf{Say--do $D$ after conditioning on feasibility.}
  Qwen3-1.7B MolOpt outputs are restricted to valid, changed molecules, so the
  remaining failures are wrong-direction edits. AUC measures whether $D$
  ranks a successful edit above a wrong-direction edit; $0.5$ is chance.}
  \label{tab:d_conditional_alignment}
  \begin{tabular}{l r ccc}
    \toprule
    Arm & $n$ & $\mathbb{E}[D\mid\text{success}]$
        & $\mathbb{E}[D\mid\text{wrong dir.}]$ & AUC \\
    \midrule
    SFT-TRACE        & 11,618 & 0.566 & 0.578 & 0.494 \\
    SFT-TRACE$+$GRPO & 14,011 & 0.623 & 0.560 & 0.532 \\
    \midrule
    Pooled           & 25,629 & 0.601 & 0.571 & 0.515 \\
    \bottomrule
  \end{tabular}
\end{table}

\textbf{Multi-property editing and diffuse redesign.}
We apply the same $D$ thresholds to valid MUMO and TDC outputs that
change the input. In all six tasks, the high-$D$ group achieves the
highest joint score (\Cref{tab:d_difficult_tasks}). The order of the
other two groups varies. On TDC, for instance, the middle group scores
above the low group on LogP and DRD2 but below it on QED.

These tasks also test the use of aggregate claims when the input and
output differ at several sites (\Cref{app:mumo_instantiation,app:tdc_instantiation}).
Across all outputs, TRACE improves the mean joint score over Answer-only
from $0.2220$ to $0.2824$ on MUMO ($+27.21\%$) and from $0.6541$ to
$0.6886$ on TDC ($+5.27\%$) (\Cref{tab:main_mumo_1p7b,tab:main_tdc_1p7b}).

\begin{table}[!ht]
\centering
\small
\setlength{\tabcolsep}{5.5pt}
\renewcommand{\arraystretch}{1.10}
\caption{\textbf{Joint scores by $D$ group on difficult editing tasks.}
We score valid outputs that change the input. The low, middle, and
high groups correspond to $D<0.5$, $0.5\leq D<0.9$, and $D\geq0.9$,
respectively. Bold entries mark the highest joint score in each task.}
\label{tab:d_difficult_tasks}
\begin{tabular}{lrrr}
\toprule
\multicolumn{4}{c}{\textbf{MUMO: multi-property editing}} \\
\midrule
$D$ group & \makecell{BBBP + DRD2\\+ pLogP}
  & \makecell{BBBP + DRD2\\+ QED} & \makecell{BBBP + pLogP\\+ QED} \\
\midrule
Low & 0.296698 & 0.307319 & 0.234537 \\
Middle & 0.302995 & 0.306683 & 0.360600 \\
\textbf{High} & \textbf{0.382891} & \textbf{0.346494} & \textbf{0.458485} \\
\midrule
\multicolumn{4}{c}{\textbf{TDC: diffuse molecular redesign}} \\
\midrule
$D$ group & LogP & QED & DRD2 \\
\midrule
Low & 0.707815 & 0.566810 & 0.775522 \\
Middle & 0.749890 & 0.509590 & 0.827530 \\
\textbf{High} & \textbf{0.775455} & \textbf{0.603414} & \textbf{0.844780} \\
\bottomrule
\end{tabular}
\end{table}

\subsubsection{Process-Reward Faithfulness Ablation}
\label{app:prm_kd_ablation}

The previous MolOpt conditional analysis shows that, once feasibility is fixed, $D$ primarily
tracks whether the declared edit is executed rather than whether that edit is
useful. We next test this distinction interventionally by optimizing the
verifier signal during RL. Starting from the same TRACE-SFT initialization and
outcome reward, we compare outcome-only GRPO with additive and token-split
process rewards.

\textbf{Additive process reward.}
The additive variant defines
\[
s_{P}(\hat{\mathbf{t}},\hat{\mathbf{s}})
=0.2C+0.3K+0.5D
\]
and adds it to the answer-level reward:
\begin{equation}
\label{eq:prm_add}
r_{\mathrm{add}}(q,\hat{\mathbf{t}},\hat{\mathbf{s}})
=
r_{\mathrm{out}}(q,\hat{\mathbf{s}})
+
\lambda\,s_{P}(\hat{\mathbf{t}},\hat{\mathbf{s}}),
\qquad \lambda=0.3.
\end{equation}
The resulting group-normalized advantage is applied to the full rollout;
setting $\lambda=0$ recovers the main outcome-only objective.

\textbf{Token-split process reward.}
The token-split variant keeps the group-normalized outcome advantage
$\widehat A^{\mathrm{out}}_g$ on all tokens and adds a group-centered process
advantage only to the trace:
\begin{equation}
\label{eq:prm_split}
\widehat A_{g,k}=
\begin{cases}
\widehat A^{\mathrm{out}}_g,
& o_{g,k}\in\hat{\mathbf{s}}_g \quad \text{(answer)},\\[2pt]
\widehat A^{\mathrm{out}}_g+\epsilon\widehat A^P_g,
& o_{g,k}\in\hat{\mathbf{t}}_g \quad \text{(trace)},
\end{cases}
\end{equation}
with $\epsilon=0.1$. MolOpt uses the binary process signal
$\mathbf{1}[CKD\geq0.8]$ before group centering, whereas Structure uses
$CK(0.6D_{\mathrm{op}}+0.4D_{\mathrm{preserve}})$ before group normalization.
The two families therefore share the same token-routing scheme but use
task-specific verifier signals.

\begin{table}[!ht]
    \centering
    \small
    \setlength{\tabcolsep}{5pt}
    \renewcommand{\arraystretch}{1.15}
    \caption{\textbf{Symbolic process-reward ablation on TOMG-Bench.}
    Qwen3-1.7B arms share the same SFT initialization and outcome
    reward, differing only in the verifier term. Rows pair per-sample
    SR$\times$Sim with $D_{\text{faith}}$; cells are mean$\pm$std over
    generation seeds 42/43/44.}
    \label{tab:prm_kd_ablation}
    \begin{tabular}{ll ccc}
    \toprule
    Task & Metric
    & \makecell[c]{B+GRPO}
    & \makecell[c]{+PRM(add)}
    & \makecell[c]{+PRM(split)} \\
    \midrule
    \multirow{2}{*}{MolOpt} & SR$\times$Sim   & $\mathbf{0.6079}_{\pm 0.0007}$ & $0.5986_{\pm 0.0007}$ & $0.6071_{\pm 0.0003}$ \\
                            & $D_{\text{faith}}$ & $0.3374_{\pm 0.0066}$ & $\mathbf{0.8277}_{\pm 0.0013}$ & $0.4168_{\pm 0.0089}$ \\
    \cmidrule(lr){1-5}
    \multirow{2}{*}{Struct} & SR$\times$Sim   & $0.5445_{\pm 0.0005}$ & $0.5342_{\pm 0.0006}$ & $\mathbf{0.5475}_{\pm 0.0002}$ \\
                            & $D_{\text{faith}}$ & $0.6477_{\pm 0.0009}$ & $\mathbf{0.6942}_{\pm 0.0014}$ & $0.6821_{\pm 0.0008}$ \\
    \bottomrule
    \end{tabular}
\end{table}

The results show a clear separation between faithfulness and task performance.
The additive process reward raises $D_{\mathrm{faith}}$ from $0.3374$ to
$0.8277$ on MolOpt and from $0.6477$ to $0.6942$ on Structure, while
$\mathrm{SR}\!\times\!\mathrm{Sim}$ is slightly lower in both families
(\Cref{tab:prm_kd_ablation}). The token-split variant produces a smaller
increase in $D_{\mathrm{faith}}$ and leaves task performance close to the
outcome-only baseline. Thus the verifier signal can be optimized directly, but
neither process-reward variant yields a consistent improvement in task outcome.

\begin{figure}[ht]
\centering
\includegraphics[width=0.8\linewidth]{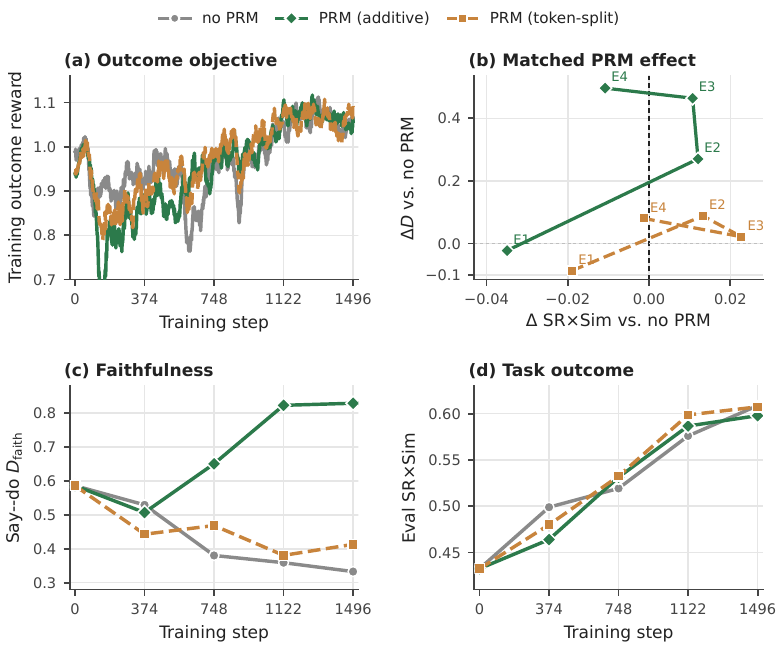}
\caption{\textbf{Training dynamics with verifier-based process rewards on TOMG MolOpt.}
Matched runs differ only in the process objective. The additive reward strongly
raises $D$ with little outcome gain, while the token-split variant produces a
smaller faithfulness change. E1--E4 denote checkpoints after epochs 1--4.}
\label{fig:prm_curves}
\end{figure}

The training trajectories show the same separation. Outcome-only GRPO improves
editing while $D$ declines, whereas the additive process reward drives $D$
upward without a matching gain in task performance; the token-split variant
produces a milder change (\Cref{fig:prm_curves}). Together with the
generation-level analysis above, these results show that execution consistency
can be improved directly without a corresponding improvement in edit quality.

\subsubsection{Verifier-Guided Selection}
\label{app:tt_selector}

Since directly optimizing $D$ does not reliably improve task outcome, we next
test whether it can instead help select among candidate generations. We focus
on the Structure subtasks, where the verifier directly checks whether the
requested graph operation is executed under the stated preservation
constraints. Using the Qwen3-1.7B \textsc{SFT-TRACE+GRPO} checkpoint, we sample
up to $N=32$ candidates per prompt at temperature $0.9$ and select the one with
the highest $D$. We compare this rule with random selection, majority voting
over canonical answer SMILES, and a task-check oracle that maximizes
$\mathrm{SR}\!\times\!\mathrm{Sim}$ from the input, request, and candidate output. Bootstrap intervals measure prompt-level
variation within the fixed candidate pools.

\textbf{Verifier-based selection improves steadily as the candidate pool grows.} At
$N=32$, $\mathrm{SR}\!\times\!\mathrm{Sim}$ increases from $0.539$ to $0.596$,
nearly matching the oracle value of $0.597$
(\Cref{fig:verifier_utility}c,d). This recovers $97\%$ of the oracle
Best-of-$N$ improvement, while validity rises from $0.932$ to $0.988$. These
results show that $D$ provides a strong reference-answer-free signal for ranking
candidate outputs.

\textbf{Breaking ties with $D$.}
A task check gives the same score to two candidates that produce the same
molecule, even if their traces describe different edits. For each of the
$900$ Structure requests, Oracle$+D$ first maximizes the task score among
$32$ candidates and then uses $D$ to break ties. This raises mean $D$ from
$0.768$ to $0.792$ at the same SR and joint score
(\Cref{tab:same_pool_selection}). In $22$ requests, the selected trace
describes the edit more accurately while the molecule stays the same.

\begin{table}[!ht]
\centering
\small
\setlength{\tabcolsep}{5.5pt}
\renewcommand{\arraystretch}{1.10}
\caption{\textbf{Selection from identical Structure candidate pools.}
All rules select one candidate for each of the same 900 requests, with
32 candidates per request. The task-check oracle maximizes per-example
success $\times$ similarity, computed from the input, request, and candidate
output without a reference answer. Oracle+$D$ first maximizes this task
score, then uses $D$ to break ties.}
\label{tab:same_pool_selection}
\begin{tabular}{lrrr}
\toprule
Selection rule & Joint & SR & Mean $D$ \\
\midrule
Random & 0.536237 & 0.721111 & 0.675556 \\
Majority & 0.549232 & 0.737778 & 0.717778 \\
Task-check oracle & 0.597270 & 0.798889 & 0.767778 \\
$D$-only & 0.595556 & 0.796667 & 0.796667 \\
Oracle+$D$ & 0.597270 & 0.798889 & 0.792222 \\
\bottomrule
\end{tabular}
\end{table}

\textbf{Combining claim accuracy and execution consistency.}
For each MUMO request, we rank the same three candidates by $D$ alone or
by $K+D$. Adding $K$ raises the fraction passing every $K$ check from
$81.07\%$ to $83.80\%$. The joint score rises from $0.2905$ to $0.2920$,
while mean $D$ falls from $0.805$ to $0.796$ (\Cref{tab:mumo_kd_selection}).
On Structure, all $900$ candidates selected by $D$ already have $K=1$,
and both rules select the same outputs.

\begin{table}[!ht]
\centering
\small
\setlength{\tabcolsep}{5.5pt}
\renewcommand{\arraystretch}{1.10}
\caption{\textbf{Complementary $K$ and $D$ selection on MUMO.}
Each rule selects one output from the same three-candidate pool for each
of 3,000 requests. $D$-only maximizes $D$; $K+D$ maximizes the combined
score with equal weights. The $K=1$ rate denotes passing all checks
covered by $K$.}
\label{tab:mumo_kd_selection}
\begin{tabular}{lrrrrr}
\toprule
Selection & Mean $K$ & Mean $D$ & $K=1$ rate & Joint & SR \\
\midrule
$D$-only & 0.844252 & 0.805042 & 81.07\% & 0.290540 & 0.625667 \\
$K+D$ & 0.861606 & 0.795761 & 83.80\% & 0.291977 & 0.630667 \\
\bottomrule
\end{tabular}
\end{table}

\begin{figure}[!ht]
  \centering
  \includegraphics[width=0.8\linewidth]{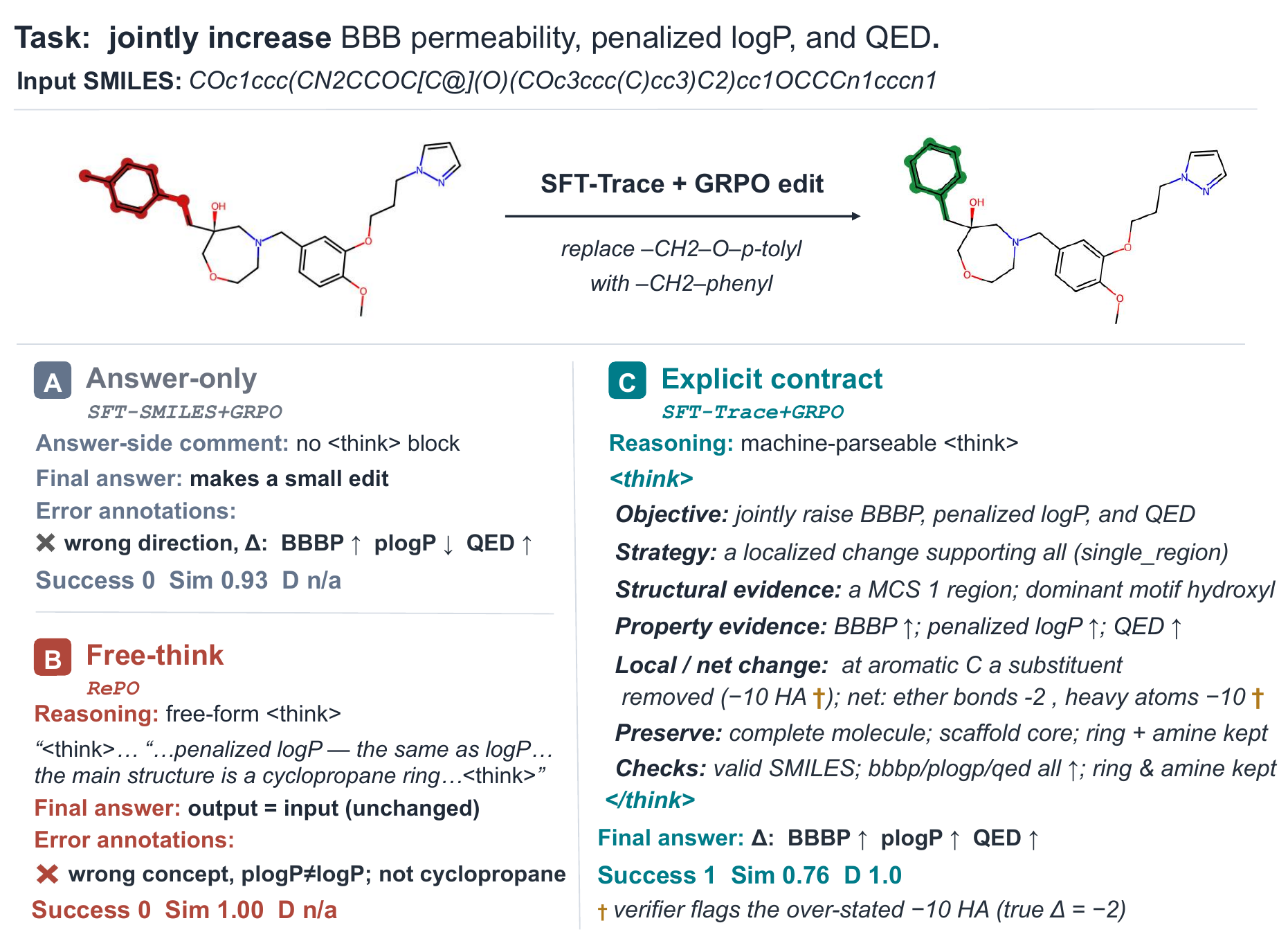}
  \caption{\textbf{Successful outcome with a faulty edit claim.}
  On a $35$-heavy-atom multi-property case, \textsc{SFT-SMILES+GRPO} edits in
  the wrong direction, \textsc{RePO} returns the input, and
  \textsc{SFT-TRACE+GRPO} succeeds while the verifier flags an overstated
  heavy-atom delta.}
  \label{fig:complex_mumo_example}
\end{figure}

\subsubsection{Successful Outcome with an Auditable Claim Error}
\label{app:worked_examples}

Complementing the TOMG example in the main text,
\Cref{fig:complex_mumo_example} shows a successful MUMO edit with an incorrect
trace claim. The model satisfies the task objective but reports a heavy-atom
change of $-10$ instead of the recomputed $-2$, which the verifier detects
through $K$. The example illustrates that successful editing and accurate
edit claims can be audited separately.

\subsection{Trace Surface Controls}
\label{app:trace_controls}

We next examine whether TRACE's benefits depend on how the contract is exposed,
represented, and constructed. Three controls address complementary questions:

\begin{itemize}
    \item \textbf{Learning requirement.}
    Can the contract provide comparable benefits when supplied only through
    prompting, or does it need to be learned through training?

    \item \textbf{Supervision surface.}
    When training is used, how does the typed TRACE contract compare with the
    more conventional approach of using a stronger LLM to generate free-form
    reasoning supervision~\citep{mukherjee2023orca}, including explicit but
    untyped operation cues?

    \item \textbf{Construction backend.}
    If deterministic domain tools are unavailable, can a frontier LLM still
    instantiate the TRACE contract directly from input--target examples?
\end{itemize}
We then use additional controls to examine native verification, trace length,
and reproduction fidelity against RePO.

\subsubsection{Prompting the Contract Without Training}
\label{app:promptonly}

Our first control asks whether TRACE must be learned through training, or whether
exposing the same contract at inference time is already sufficient.

\textbf{Setup.}
We evaluate the untrained Qwen3-1.7B base model under three conditions: a bare
answer-only prompt, the TRACE system prompt used for SFT-TRACE, and the same
prompt with two held-out, subtask-matched worked examples. The two-shot setting
provides a stronger in-context learning baseline. All conditions use the same
user prompts, evaluator, and generation seeds 42/43/44.

\begin{table}[t]
  \centering\small
  \caption{\textbf{Prompt-only baseline on TOMG with Qwen3-1.7B.}
Prompt-only TRACE is compared with trained TRACE using the same evaluation
protocol. Outcome metrics average seeds 42/43/44; audit statistics use seed~42.
Here, n/a indicates that no contract is produced.}
  \label{tab:promptonly_tomg_1p7b}
  \begin{tabular}{lccccc}
    \toprule
     & \multicolumn{3}{c}{base Qwen3-1.7B (prompt-only)}
     & \multicolumn{2}{c}{trained TRACE} \\
    \cmidrule(lr){2-4}\cmidrule(lr){5-6}
    Metric & answer-only & contract 0-shot & contract 2-shot
    & SFT-TRACE & +GRPO \\
    \midrule
    SR                              & $0.2494$ & $0.2610$ & $0.2642$ & $0.6320$ & $0.7564$ \\
    Sim                             & $0.1311$ & $0.2189$ & $0.3615$ & $0.6399$ & $0.7528$ \\
    $\mathrm{SR}\times\mathrm{Sim}$ & $0.0339$ & $0.0511$ & $0.0759$ & $\mathbf{0.4251}$ & $\mathbf{0.5762}$ \\
    \midrule
    $C$                             & n/a & $0.000$ & $0.000$ & $1.000$ & $1.000$ \\
    $K$                             & n/a & $0.000$ & $0.000$ & $0.797$ & $0.668$ \\
    $D$                             & n/a & $0.000$ & $0.000$ & $0.580$ & $0.490$ \\
    valid \texttt{<answer>} (\%)    & $0.0$ & $0.0$ & $28.5$ & $82.3$ & $95.5$ \\
    \bottomrule
  \end{tabular}
\end{table}

\textbf{Prompting helps preserve the input.}
Two demonstrations raise mean similarity from $0.1311$ to $0.3615$, while
SR rises from $0.2494$ to $0.2642$ (\Cref{tab:promptonly_tomg_1p7b}).
The resulting joint score of $0.0759$ is $17.9\%$ of the score after
supervised training with TRACE. Two-shot prompting also raises the share
of outputs with a valid \texttt{<answer>} block from zero to $28.5\%$.
Neither prompting condition produces a valid typed contract.

\subsubsection{Closed-Source Narrative Controls}
\label{app:trace_formulation}

Can a model learn the same edits from free-form rationales
\citep{mukherjee2023orca}? We compare three ways of presenting the same
edit facts on TOMG. We fix the prompts, target molecules, training
settings, rewards, and decoding protocol.

\textbf{Supervision.}
For \emph{Narrative}, Opus~4.8 describes the edit in prose.
\emph{Narrative$+$ops} adds explicit operation cues such as
\texttt{add O} or \texttt{remove F} to the rationale. \emph{TRACE}
binds each change to a site, specifies the fragments before and after the
edit, and states which properties to preserve.
\Cref{fig:tomg_trace_surface_example} shows all three versions for one input.

\begin{figure}[!ht]
    \centering
    \scriptsize
    \newcommand{\tracecard}[3]{%
        {\setlength{\fboxsep}{0pt}\setlength{\fboxrule}{0.35pt}%
        \fbox{\begin{minipage}[t]{\dimexpr#1-2\fboxrule\relax}
            \colorbox{black}{\makebox[\linewidth][l]{\rule[-2.2pt]{0pt}{10pt}\hspace{3pt}\color{white}\sffamily\bfseries #2}}
            \vspace{2pt}
            \hspace{3pt}\begin{minipage}{\dimexpr\linewidth-6pt\relax}
            #3
            \end{minipage}
            \vspace{3pt}
        \end{minipage}}}%
    }

    \tracecard{0.99\linewidth}{Shared TOMG row: \texttt{sub\_component\_0499}}{%
        \ttfamily\fontsize{6.6}{7.4}\selectfont
        Prompt: Modify the molecule provided below (as SMILES) by substituting a halo with a thiol.\\
        Input:  CCOc1ccc(CC(=O)N2CCC(NC(=O)C(C)Cl)CC2)cc1\\
        Answer: CCOc1ccc(CC(=O)N2CCC(NC(=O)C(C)S)CC2)cc1
    }

    \vspace{4pt}
    \begin{minipage}[t]{0.485\linewidth}
        \tracecard{\linewidth}{Natural-language narrative}{%
            \ttfamily\fontsize{6.3}{7.1}\selectfont
            \textless think\textgreater\\
            Step 1: Substitute the chlorine on the carbon (atom 17) with a thiol group.\\
            Reason: replaces the chlorine with the thiol at the same edited site.\\[2pt]
            Summary: the edit removes one halo and installs one thiol at the edited molecular site, completing the requested group substitution.\\
            \textless/think\textgreater
        }

        \vspace{4pt}
        \tracecard{\linewidth}{Natural-language narrative + atom ops}{%
            \ttfamily\fontsize{6.3}{7.1}\selectfont
            \textless think\textgreater\\
            Step 1: Substitute the chlorine on the carbon (atom 17) with a thiol group.\\
            Reason: replaces the chlorine with the thiol at the same edited site.\\
            Ops: remove atoms 19; add S (n19) onto atom 17\\[2pt]
            Summary: the edit removes one halo and installs one thiol at the edited molecular site, completing the requested group substitution.\\
            \textless/think\textgreater
        }
    \end{minipage}
    \hfill
    \begin{minipage}[t]{0.485\linewidth}
        \tracecard{\linewidth}{Explicit contract / TRACE}{%
            \ttfamily\fontsize{6.0}{6.75}\selectfont
            \textless think\textgreater\\
            Objective: Replace one halogen with thiol on the full parent molecule.\\[1pt]
            Strategy: Swap the local motif at one anchor without deleting unrelated scaffold.\\[1pt]
            Local edits:\\
            \hspace*{1em}Site: aliphatic C\\
            \hspace*{1em}Before: CCl\\
            \hspace*{1em}After:  CS\\
            \hspace*{1em}Check: halogen is replaced by thiol at the same parent molecule site\\[1pt]
            Chemical intent: The substitution changes halogen to thiol at one local site while preserving scaffold context.\\[1pt]
            Preserve:\\
            - Output the complete edited molecule, not a detached group or local fragment.\\
            - Keep unchanged aromatic scaffold, unchanged ring system, benzene ring, amide unchanged.\\[1pt]
            Checks:\\
            - valid full-molecule SMILES\\
            - all local edits applied\\
            - parent scaffold retained\\
            - no unrelated scaffold deletion\\
            - halogen decreases by 1 and thiol increases by 1\\
            \textless/think\textgreater
        }
    \end{minipage}

    \caption{\textbf{Same TOMG sample, three raw trace surfaces.}
    The answer is fixed; only the trace surface changes. TRACE expresses the
    edit through typed Goal/Local-Edit/Safeguard roles that can be parsed and
    replayed.}
    \label{fig:tomg_trace_surface_example}
\end{figure}

\begin{table}[!ht]
    \centering
    \scriptsize
    \setlength{\tabcolsep}{2.8pt}
    \renewcommand{\arraystretch}{1.08}
    \caption{
    \textbf{Trace formulation by TOMG task family.}
    Natural-language narratives, operation-insert narratives, and the explicit
    contract are compared on Qwen3-1.7B. Cells are per-sample
    $\mathrm{SR}\!\times\!\mathrm{Sim}$ mean$\pm$std over generation seeds
    42/43/44; bold/underline are within each stage block.
    }
    \label{tab:ablation_trace_task_family}
    \resizebox{\textwidth}{!}{
    \begin{tabular}{ccc ccc ccc}
    \toprule
    \makecell[c]{Task\\Type}
    & Task
    & Metric
    & \multicolumn{3}{c}{SFT only}
    & \multicolumn{3}{c}{$+$GRPO} \\
    \cmidrule(lr){4-6} \cmidrule(lr){7-9}
    & &
    & Narrative & \makecell{Narrative\\+ops} & Contract
    & Narrative & \makecell{Narrative\\+ops} & Contract \\
    \midrule

    \multirow{9}{*}{\makecell[c]{Property\\Optimization}}
    & \multirow{3}{*}{LogP}
    & SR
    & $0.6337_{\pm 0.0288}$ & $\underline{0.6458}_{\pm 0.0229}$ & $\mathbf{0.7434}_{\pm 0.0053}$
    & $\underline{0.8685}_{\pm 0.0057}$ & $0.8647_{\pm 0.0025}$ & $\mathbf{0.9425}_{\pm 0.0019}$ \\
    & & Sim
    & $\underline{0.7027}_{\pm 0.0057}$ & $\mathbf{0.7028}_{\pm 0.0053}$ & $0.6392_{\pm 0.0048}$
    & $\mathbf{0.7905}_{\pm 0.0003}$ & $0.7496_{\pm 0.0010}$ & $\underline{0.7737}_{\pm 0.0019}$ \\
    & & SR$\times$Sim
    & $0.4468_{\pm 0.0213}$ & $\underline{0.4535}_{\pm 0.0199}$ & $\mathbf{0.4803}_{\pm 0.0031}$
    & $\underline{0.6872}_{\pm 0.0048}$ & $0.6719_{\pm 0.0019}$ & $\mathbf{0.7374}_{\pm 0.0007}$ \\
    \cmidrule(lr){2-9}
    & \multirow{3}{*}{MR}
    & SR
    & $\underline{0.7119}_{\pm 0.0045}$ & $0.6839_{\pm 0.0104}$ & $\mathbf{0.7321}_{\pm 0.0027}$
    & $0.7826_{\pm 0.0017}$ & $\mathbf{0.8511}_{\pm 0.0013}$ & $\underline{0.7992}_{\pm 0.0020}$ \\
    & & Sim
    & $\underline{0.6768}_{\pm 0.0046}$ & $\mathbf{0.6862}_{\pm 0.0030}$ & $0.6342_{\pm 0.0034}$
    & $\mathbf{0.7719}_{\pm 0.0004}$ & $0.7338_{\pm 0.0039}$ & $\underline{0.7638}_{\pm 0.0029}$ \\
    & & SR$\times$Sim
    & $\mathbf{0.4740}_{\pm 0.0018}$ & $0.4614_{\pm 0.0044}$ & $\underline{0.4669}_{\pm 0.0040}$
    & $0.5971_{\pm 0.0014}$ & $\mathbf{0.6197}_{\pm 0.0037}$ & $\underline{0.6183}_{\pm 0.0002}$ \\
    \cmidrule(lr){2-9}
    & \multirow{3}{*}{QED}
    & SR
    & $\mathbf{0.5625}_{\pm 0.0098}$ & $0.5361_{\pm 0.0143}$ & $\underline{0.5387}_{\pm 0.0033}$
    & $\mathbf{0.6373}_{\pm 0.0031}$ & $0.5885_{\pm 0.0047}$ & $\underline{0.6003}_{\pm 0.0020}$ \\
    & & Sim
    & $\underline{0.6719}_{\pm 0.0014}$ & $\mathbf{0.6797}_{\pm 0.0027}$ & $0.6453_{\pm 0.0032}$
    & $\underline{0.7674}_{\pm 0.0004}$ & $0.7528_{\pm 0.0041}$ & $\mathbf{0.7713}_{\pm 0.0005}$ \\
    & & SR$\times$Sim
    & $\mathbf{0.3833}_{\pm 0.0061}$ & $\underline{0.3675}_{\pm 0.0120}$ & $0.3528_{\pm 0.0024}$
    & $\mathbf{0.4932}_{\pm 0.0022}$ & $0.4515_{\pm 0.0034}$ & $\underline{0.4681}_{\pm 0.0019}$ \\

    \midrule

    \multirow{9}{*}{\makecell[c]{Structure\\Optimization}}
    & \multirow{3}{*}{Add}
    & SR
    & $\underline{0.6301}_{\pm 0.0019}$ & $0.6048_{\pm 0.0047}$ & $\mathbf{0.6348}_{\pm 0.0018}$
    & $0.7053_{\pm 0.0014}$ & $\mathbf{0.7419}_{\pm 0.0013}$ & $\underline{0.7085}_{\pm 0.0011}$ \\
    & & Sim
    & $\mathbf{0.6734}_{\pm 0.0014}$ & $\underline{0.6588}_{\pm 0.0005}$ & $0.6462_{\pm 0.0016}$
    & $\mathbf{0.7678}_{\pm 0.0004}$ & $\underline{0.7673}_{\pm 0.0011}$ & $0.7603_{\pm 0.0021}$ \\
    & & SR$\times$Sim
    & $\underline{0.4408}_{\pm 0.0013}$ & $0.4243_{\pm 0.0029}$ & $\mathbf{0.4449}_{\pm 0.0012}$
    & $\underline{0.5462}_{\pm 0.0012}$ & $\mathbf{0.5743}_{\pm 0.0009}$ & $0.5427_{\pm 0.0008}$ \\
    \cmidrule(lr){2-9}
    & \multirow{3}{*}{Del}
    & SR
    & $\mathbf{0.5689}_{\pm 0.0070}$ & $0.5627_{\pm 0.0029}$ & $\underline{0.5657}_{\pm 0.0008}$
    & $\mathbf{0.7673}_{\pm 0.0089}$ & $0.7519_{\pm 0.0046}$ & $\underline{0.7558}_{\pm 0.0007}$ \\
    & & Sim
    & $\underline{0.6123}_{\pm 0.0063}$ & $\mathbf{0.6224}_{\pm 0.0062}$ & $0.5788_{\pm 0.0023}$
    & $0.6885_{\pm 0.0028}$ & $\mathbf{0.7087}_{\pm 0.0016}$ & $\underline{0.6947}_{\pm 0.0003}$ \\
    & & SR$\times$Sim
    & $\mathbf{0.3713}_{\pm 0.0041}$ & $\underline{0.3709}_{\pm 0.0021}$ & $0.3674_{\pm 0.0005}$
    & $\underline{0.5355}_{\pm 0.0060}$ & $0.5329_{\pm 0.0028}$ & $\mathbf{0.5368}_{\pm 0.0005}$ \\
    \cmidrule(lr){2-9}
    & \multirow{3}{*}{Sub}
    & SR
    & $\underline{0.6217}_{\pm 0.0006}$ & $\mathbf{0.6743}_{\pm 0.0014}$ & $0.5775_{\pm 0.0018}$
    & $0.6785_{\pm 0.0004}$ & $\mathbf{0.7335}_{\pm 0.0002}$ & $\underline{0.7319}_{\pm 0.0004}$ \\
    & & Sim
    & $\underline{0.7329}_{\pm 0.0004}$ & $\mathbf{0.7483}_{\pm 0.0010}$ & $0.6958_{\pm 0.0003}$
    & $\underline{0.7611}_{\pm 0.0002}$ & $\mathbf{0.7682}_{\pm 0.0006}$ & $0.7528_{\pm 0.0004}$ \\
    & & SR$\times$Sim
    & $\underline{0.4717}_{\pm 0.0003}$ & $\mathbf{0.5123}_{\pm 0.0013}$ & $0.4386_{\pm 0.0012}$
    & $0.5181_{\pm 0.0003}$ & $\mathbf{0.5611}_{\pm 0.0002}$ & $\underline{0.5540}_{\pm 0.0003}$ \\

    \midrule

    \multirow{3}{*}{\makecell[c]{All\\Tasks}}
    & \multirow{3}{*}{Avg}
    & SR
    & $\underline{0.6215}_{\pm 0.0040}$ & $0.6179_{\pm 0.0025}$ & $\mathbf{0.6320}_{\pm 0.0011}$
    & $0.7399_{\pm 0.0023}$ & $\underline{0.7553}_{\pm 0.0013}$ & $\mathbf{0.7564}_{\pm 0.0007}$ \\
    & & Sim
    & $\underline{0.6783}_{\pm 0.0014}$ & $\mathbf{0.6830}_{\pm 0.0011}$ & $0.6399_{\pm 0.0021}$
    & $\mathbf{0.7579}_{\pm 0.0004}$ & $0.7467_{\pm 0.0012}$ & $\underline{0.7528}_{\pm 0.0009}$ \\
    & & SR$\times$Sim
    & $\underline{0.4313}_{\pm 0.0024}$ & $\mathbf{0.4317}_{\pm 0.0019}$ & $0.4251_{\pm 0.0005}$
    & $0.5629_{\pm 0.0017}$ & $\underline{0.5686}_{\pm 0.0016}$ & $\mathbf{0.5762}_{\pm 0.0004}$ \\

    \bottomrule
    \end{tabular}
    }
\end{table}

\textbf{Edit descriptions improve the joint score.}
After GRPO, Narrative reaches $0.5629$ and Narrative$+$ops reaches
$0.5686$, compared with $0.5165$ for Answer-only and $0.5762$ for TRACE
(\Cref{tab:ablation_trace_task_family,tab:supervision_controls}).
The ranking varies by subtask. For example, Narrative$+$ops scores higher
than TRACE on addition and substitution, while TRACE scores higher on
deletion.

\textbf{Separating content from format.}
The All-shuffled control keeps the $G/L/S$ format, prompts, target answers,
and total training token budget fixed. We shuffle each field independently
across tasks, breaking the link between the input and all three fields.
By comparison, the within-task control in \Cref{app:mechanism_training}
replaces only Local Edit, leaving Goal and Safeguard intact.

\begin{table}[!ht]
\centering
\small
\setlength{\tabcolsep}{5.5pt}
\renewcommand{\arraystretch}{1.10}
\caption{\textbf{Edit supervision and the structured contract.}
For each method, we evaluate a fixed Qwen3-1.7B checkpoint after
SFT and GRPO. We average over six TOMG tasks and three decoding seeds.
Both percentage changes are relative to Answer-only.}
\label{tab:supervision_controls}
\begin{tabular}{lrrrr}
\toprule
Method & SR & $\Delta$SR (\%) & Joint & $\Delta$Joint (\%) \\
\midrule
Answer-only & 0.6709 & --- & 0.5165 & --- \\
Narrative & 0.7399 & $+10.28$ & 0.5629 & $+8.98$ \\
Narrative+ops & 0.7553 & $+12.58$ & 0.5686 & $+10.09$ \\
All-shuffled G/L/S & 0.6829 & $+1.79$ & 0.5236 & $+1.37$ \\
\textbf{Full TRACE} & \textbf{0.7564} & $\mathbf{+12.74}$
  & \textbf{0.5762} & $\mathbf{+11.56}$ \\
\bottomrule
\end{tabular}
\end{table}

\textbf{Variation across training runs.}
We train TRACE and Narrative$+$ops with the same SFT settings within
each training seed. For each model, we average the joint score across
three decoding seeds before comparing the training runs.
\Cref{tab:training_seed_stability} reports each paired difference and
separate results for MolOpt and Structure.

\begin{table}[!ht]
\centering
\small
\setlength{\tabcolsep}{5.5pt}
\renewcommand{\arraystretch}{1.10}
\caption{\textbf{TOMG joint scores across independent training runs.}
The upper panel averages each model's scores over six tasks and three
decoding seeds. The lower panel shows the mean and standard deviation
across training seeds for each task family. Differences are TRACE minus
Narrative$+$ops.}
\label{tab:training_seed_stability}
\begin{tabular}{lrrr}
\toprule
Training seed & TRACE & Narrative+ops & Difference \\
\midrule
42 & 0.576234 & 0.568567 & $+0.007667$ \\
43 & 0.568404 & 0.564357 & $+0.004047$ \\
44 & 0.580333 & 0.571176 & $+0.009157$ \\
Mean & 0.574990 & 0.568033 & $+0.006957$ \\
\midrule
Task family & \multicolumn{1}{c}{TRACE, mean $\pm$ SD}
  & \multicolumn{1}{c}{Narrative+ops, mean $\pm$ SD} & Mean difference \\
\midrule
MolOpt & $0.603065 \pm 0.012977$ & $0.597850 \pm 0.025243$ & $+0.005215$ \\
Structure & $0.546916 \pm 0.002102$ & $0.538216 \pm 0.031500$ & $+0.008700$ \\
\bottomrule
\end{tabular}
\end{table}

\subsubsection{Constructing TRACE Without Domain Tools}
\label{app:notool_trace}

We next keep the contract format fixed and change who writes it.
Can a language model infer the edit from the instruction and the
input--target pair without a task-specific extractor?

\textbf{Setup.}
Our main TOMG corpus uses deterministic chemistry tools to extract executable
facts and render TRACE contracts. To isolate the role of construction-time
domain tools, the no-tool control replaces this pipeline with Opus~4.8
\citep{anthropic2026claudeopus48}, which instantiates the same
Goal--Local Edit--Safeguard schema directly from the instruction, task
metadata, input SMILES, and target SMILES. It produces schema-complete traces
for all $2{,}992$ rows without access to tool-derived graph differences, MCS,
local fragments, atom operations, property values, or preservation facts.
All downstream SFT, GRPO, reward, and evaluation settings remain unchanged.

\begin{table}[!ht]
    \centering
    \scriptsize
    \setlength{\tabcolsep}{2.7pt}
    \renewcommand{\arraystretch}{1.08}
    \caption{\textbf{Three-way construction control on TOMG-Bench
(Qwen3-1.7B).}
We compare SMILES-only supervision, no-tool TRACE generated by Opus~4.8, and
tool-built TRACE. Entries report per-sample
$\mathrm{SR}\!\times\!\mathrm{Sim}$, mean$\pm$std over generation seeds
42/43/44. After SFT$+$GRPO, performance follows
SMILES-only $<$ no-tool TRACE $<$ tool-built TRACE.}
    \label{tab:notool_trace_outcome}
    \resizebox{\textwidth}{!}{
    \begin{tabular}{c*{6}{c}}
        \toprule
        & \multicolumn{3}{c}{SFT only}
        & \multicolumn{3}{c}{SFT$+$GRPO} \\
        \cmidrule(lr){2-4}\cmidrule(lr){5-7}
        Task
        & SMILES-only & No-tool TRACE & Tool-built TRACE
        & SMILES-only & No-tool TRACE & Tool-built TRACE \\
        \midrule
        LogP & $0.3966_{\pm 0.0059}$ & $0.387_{\pm 0.004}$ & $0.4803_{\pm 0.0031}$
             & $0.6504_{\pm 0.0006}$ & $0.573_{\pm 0.002}$ & $0.7374_{\pm 0.0007}$ \\
        MR   & $0.4249_{\pm 0.0362}$ & $0.454_{\pm 0.005}$ & $0.4669_{\pm 0.0040}$
             & $0.5347_{\pm 0.0005}$ & $0.575_{\pm 0.003}$ & $0.6183_{\pm 0.0002}$ \\
        QED  & $0.3098_{\pm 0.0059}$ & $0.326_{\pm 0.006}$ & $0.3528_{\pm 0.0024}$
             & $0.3782_{\pm 0.0008}$ & $0.457_{\pm 0.002}$ & $0.4681_{\pm 0.0019}$ \\
        Add  & $0.3979_{\pm 0.0022}$ & $0.332_{\pm 0.004}$ & $0.4449_{\pm 0.0012}$
             & $0.5391_{\pm 0.0005}$ & $0.544_{\pm 0.003}$ & $0.5427_{\pm 0.0008}$ \\
        Del  & $0.3802_{\pm 0.0111}$ & $0.363_{\pm 0.005}$ & $0.3674_{\pm 0.0005}$
             & $0.4736_{\pm 0.0004}$ & $0.531_{\pm 0.002}$ & $0.5368_{\pm 0.0005}$ \\
        Sub  & $0.4714_{\pm 0.0030}$ & $0.483_{\pm 0.003}$ & $0.4386_{\pm 0.0012}$
             & $0.5232_{\pm 0.0003}$ & $0.514_{\pm 0.002}$ & $0.5540_{\pm 0.0003}$ \\
        \midrule
        Avg  & $0.3968$ & $0.391$ & $0.4251$
             & $0.5165$ & $\underline{0.532}$ & $\mathbf{0.5762}$ \\
        \bottomrule
    \end{tabular}}
\end{table}

\textbf{Outcome and checkability.}
At SFT, no-tool TRACE performs similarly to the SMILES-only baseline. After
GRPO, it reaches $0.532$ SR$\times$Sim, improving over SMILES-only training
($0.5165$) and All-shuffled ($0.5236$) while remaining below
tool-built TRACE ($0.5762$)
(\Cref{tab:notool_trace_outcome}). The remaining gap is largest on LogP,
whereas several other subtasks are much closer.

\begin{table}[!ht]
\centering
\small
\setlength{\tabcolsep}{5pt}
\renewcommand{\arraystretch}{1.05}
\caption{\textbf{Checkability of no-tool and tool-built TRACE.}
Seed-42 SFT$+$GRPO generations ($5{,}000$ per subtask), audited against the
model's own answer. $C/K/D$ denote contract completeness, claim correctness,
and say--do consistency.}
\label{tab:notool_trace_ckd}
\begin{tabular}{llccc}
\toprule
Task family & Constructor & $C$ & $K$ & $D$ \\
\midrule
\multirow{2}{*}{\textsc{MolOpt}}
& No-tool Opus~4.8 & $1.000$ & $0.148$ & $0.142$ \\
& Deterministic tools & $1.000$ & $0.337$ & $0.332$ \\
\midrule
\multirow{2}{*}{\textsc{Structure}}
& No-tool Opus~4.8 & $1.000$ & $0.000$ & $0.612$ \\
& Deterministic tools & $1.000$ & $0.998$ & $0.648$ \\
\midrule
\multirow{2}{*}{TOMG Avg.}
& No-tool Opus~4.8 & $1.000$ & $0.074$ & $0.377$ \\
& Deterministic tools & $1.000$ & $0.668$ & $0.490$ \\
\bottomrule
\end{tabular}
\end{table}

Both constructors produce complete schemas ($C=1.000$), but the no-tool traces
align less closely with the deterministic checker
(\Cref{tab:notool_trace_ckd}). Averaged across TOMG, no-tool TRACE obtains
$K/D=0.074/0.377$, compared with $0.668/0.490$ for tool-built TRACE.
The gap is most pronounced in MolOpt, while Structure remains much closer in
execution consistency ($D=0.612$ vs.\ $0.648$). Part of the mismatch reflects
representation: Opus~4.8 often produces larger human-readable fragments,
whereas the checker expects minimal canonical fragments or exact operation
keywords.

\textbf{Improving the annotations.}
Some discrepancies reflect errors in the underlying edit description.
We asked GPT-6 Astra to reannotate $50$ examples in which Opus~4.8
misidentified the change. Against the tool-derived facts, the new
annotations corrected $43$ errors ($86\%$). This pilot suggests that
a stronger teacher could supply more accurate contracts when a
specialized extractor is unavailable.

\textbf{Which steps require tools?}
The language model replaces the extractor during label construction.
The GRPO reward, task evaluation, and contract checks still use the same
domain tools in both training conditions. This distinction allows us to
compare how well the two teachers describe the edit under a common
verification protocol.

\subsubsection{Outcome-Competitive Free-Form Traces Lack Native Verification}
\label{app:retrofit}

The narrative controls show that free-form reasoning can remain competitive on
task outcome. We next ask whether this supervision also provides the native
verification interface available to TRACE.

\textbf{Setup.}
We pool all six TOMG subtasks at seed~42, and audit TRACE, SMILES-only, RePO, narrative,
and narrative+ops. The native verifier requires typed \textsc{Local edits},
an answer-derived edit set, and replayable \textsc{Preserve} and
\textsc{Checks} conditions (\Cref{eq:ckd_generic}). TRACE exposes these fields
directly, so native say--do $D$ is well defined. RePO, narrative, and
narrative+ops do not expose this contract, making native $D$ undefined rather
than low.

To characterize how much information can nevertheless be recovered from these
free-form traces, we additionally apply a permissive post-hoc parser to coarse
count or group claims:
\begin{align*}
\tilde C &= \Pr[\text{claim extracted}],\\
\tilde K &= \Pr[\text{claim correct}\mid \text{extracted}],\\
\tilde U &= \Pr[\text{extracted and correct}]
          = \tilde C\tilde K .
\end{align*}
This proxy measures recoverable factual content, but unlike $D$ does not test
edit-set recall, site binding, or execution of the declared
\textsc{Preserve}/\textsc{Checks} conditions.

\begin{table}[!ht]
  \centering
  \small
  \setlength{\tabcolsep}{7pt}
  \caption{\textbf{Native $C/K/D$ and post-hoc retrofit verifiability.}
  Qwen3-1.7B, all six TOMG-Bench subtasks pooled, seed 42,
  $n{=}30{,}000$ per arm. Tilded metrics use the permissive parser.}
  \label{tab:retrofit}
  \begin{tabular}{l ccc ccc}
    \toprule
    Trace type & $C$ & $K$ & $D$
      & $\tilde C$ & $\tilde K$ & $\tilde U$ \\
    \midrule
    \textbf{\textsc{TRACE}}
      & 1.000 & 0.668 & 0.490
      & -- & -- & -- \\
    narrative
      & 0.00 & N/A & N/A
      & 0.622 & 0.690 & 0.429 \\
    narrative+ops
      & 0.00 & N/A & N/A
      & 0.708 & 0.626 & 0.443 \\
    \textbf{RePO}
      & 0.00 & N/A & N/A
      & 0.327 & 0.424 & 0.139 \\
    \textsc{SMILES}
      & 0.00 & N/A & N/A
      & 0.000 & -- & 0.000 \\
    \bottomrule
  \end{tabular}
\end{table}

\textbf{Free-form traces contain recoverable claims but no native audit interface.}
The permissive parser extracts a coarse claim from
$62.2\%/70.8\%/32.7\%$ of narrative, narrative+ops, and RePO outputs,
respectively, yielding all-row
$\tilde U=0.429/0.443/0.139$ (\Cref{tab:retrofit}). Thus free-form traces often
contain factual information that can be recovered after generation, but this
requires a separate parser and remains weaker than native contract
verification.

\textbf{Conclusion.}
Competitive task performance therefore does not imply native checkability.
TRACE exposes its claims in a structured form that can be verified directly,
whereas free-form traces require post-hoc extraction before even a weaker
faithfulness proxy can be computed.
\subsubsection{Audit Signal Tracks Contract Structure, Not Trace Length}
\label{app:length_quality}

\begin{figure}[!ht]
  \centering
  \includegraphics[width=\linewidth]{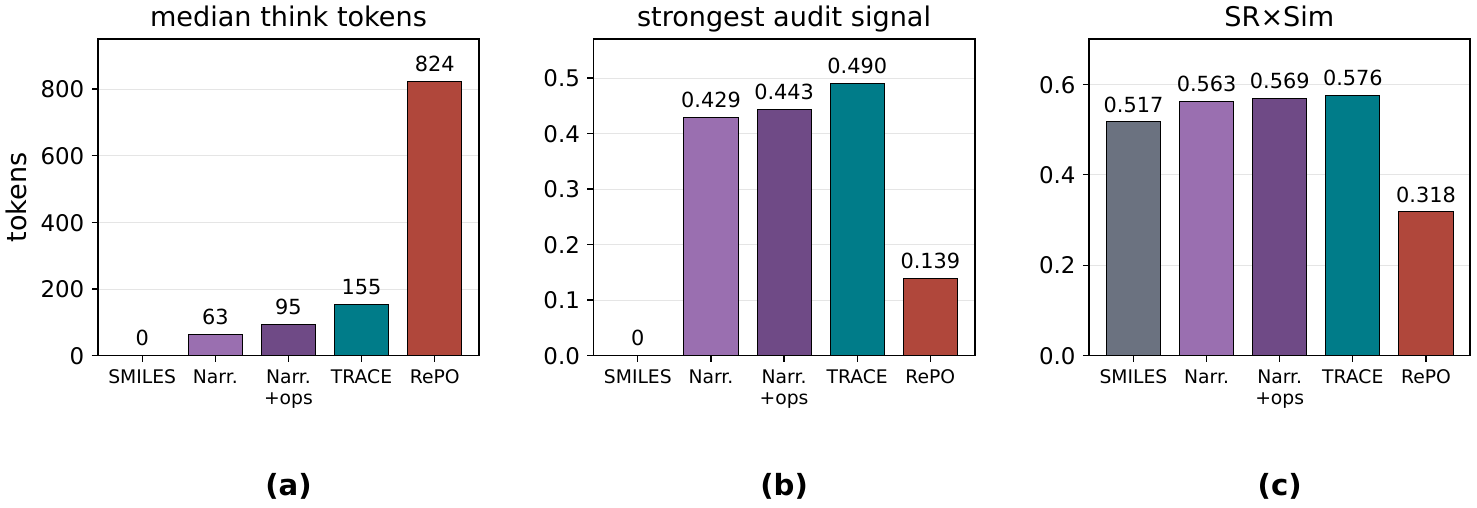}
  \caption{\textbf{Audit signal does not track trace length.}
  Median trace length, available audit signal, and
  $\mathrm{SR}\!\times\!\mathrm{Sim}$ across five supervision surfaces.
  Native $D$ is reported for TRACE and retrofit $\tilde U$ for non-contract
  traces; the two audit metrics are not equivalent.}
  \label{fig:length_quality}
\end{figure}

Trace length does not account for the audit differences in
\Cref{fig:length_quality}. RePO is the longest surface, with a median of
$824$ think tokens; narrative and narrative+ops are much shorter at $63$ and
$95$, while TRACE lies in between at $155$. Neither audit signal nor task
outcome follows this ordering.

Panel~(b) reports native $D$ for TRACE, retrofit $\tilde U$ for non-contract
reasoning, and zero for SMILES-only, which contains no trace. These quantities
are not directly comparable: $\tilde U$ captures only post-hoc recovery of
coarse claims, whereas $D$ measures native replayable say--do consistency.
The figure therefore rules out trace length as a simple explanation for the
observed audit differences.

\subsubsection{Reproduction Fidelity Against RePO}
\label{app:uniform_grpo_collapse}

We finally verify that our RePO implementation provides a reasonable reference
for the main comparisons. RePO Table~1
\citep{li2026referenceguidedpolicyoptimizationmolecular} reports
$\mathrm{SR}\!\times\!\mathrm{Sim}$ for RePO and an SFT-initialized
\textsc{SFT+GRPO} baseline on TOMG.

\textbf{Setup.}
Our RePO runs follow the public implementation-level reward and training recipe, while matching the surrounding trainer
and evaluation settings to our pipeline where applicable.

\begin{table}[!ht]
\centering
\setlength{\tabcolsep}{3.0pt}
\renewcommand{\arraystretch}{1.15}
\caption{\textbf{Reproduction fidelity against RePO Table~1 on TOMG.}
Published Qwen-2.5-3B results are compared with our Qwen3-1.7B reproduction.
For \textsc{SFT+GRPO}, our column uses the task-specific outcome reward from
the main pipeline.}
\label{tab:uniform_grpo_external}
\begin{tabular}{@{}lcc|cc@{}}
\toprule
& \multicolumn{2}{c|}{\textsc{RePO}} & \multicolumn{2}{c}{\textsc{SFT}$+$\textsc{GRPO}} \\
\cmidrule(lr){2-3}\cmidrule(l){4-5}
SR$\times$Sim
& \makecell{Tab.~1\\(3B)} & \makecell{Ours\\(1.7B)}
& \makecell{Tab.~1\\(3B)} & \makecell{Ours\\(1.7B)} \\
\midrule
\textsc{LogP} & 0.297 & 0.295 & 0.183 & 0.650 \\
\textsc{MR}   & 0.294 & 0.356 & 0.225 & 0.535 \\
\textsc{QED}  & 0.236 & 0.303 & 0.192 & 0.378 \\
\midrule
\textsc{Add} & 0.239 & 0.349 & 0.156 & 0.539 \\
\textsc{Del} & 0.140 & 0.267 & 0.176 & 0.474 \\
\textsc{Sub} & 0.344 & 0.340 & 0.299 & 0.523 \\
\bottomrule
\end{tabular}
\end{table}

\textbf{RePO performance.}
With Qwen3-1.7B, our reproduction exceeds the published RePO scores on
\textsc{MR}, \textsc{QED}, \textsc{Add}, and \textsc{Del} and differs by at
most $0.005$ on \textsc{LogP} and \textsc{Sub}
(\Cref{tab:uniform_grpo_external}). The published SFT$+$GRPO baseline
uses a different reward. For our comparison with TRACE, we train the
answer-only model with the same task-specific outcome reward as TRACE.

\begin{table}[!ht]
    \centering
    \small
    \setlength{\tabcolsep}{6pt}
    \renewcommand{\arraystretch}{1.05}
    \caption{
\textbf{Wall-clock training cost with Qwen3-1.7B.}
All runs use a single 4$\times$A100 node. Times are reported in \texttt{hh:mm:ss}.
Total time sums SFT and the two
task-family GRPO runs; the final column reports average
$\mathrm{SR}\!\times\!\mathrm{Sim}$.
}
    \label{tab:repo_runtime_1p7b}
    \begin{tabular}{l cccc c}
    \toprule
    Arm
    & SFT
    & GRPO MolOpt
    & GRPO Structure
    & Total
    & Avg SR$\times$Sim \\
    \midrule
    RePO                & ---           & 12:32:05 & 12:11:02 & 24:43:07 & 0.3184 \\
    \midrule
    SFT-SMILES$+$GRPO   & 00:25:53      &  4:20:08 &  3:48:33 &  8:34:34 & 0.5165 \\
    SFT-TRACE$+$GRPO   & 00:28:49      &  5:47:55 &  5:56:22 & 12:13:06 & 0.5762 \\
    \bottomrule
    \end{tabular}
\end{table}

\textbf{Elapsed training time on A100 GPUs.}
On a single node with four A100s, training takes 12:13:06 for TRACE,
8:34:34 for Answer-only, and 24:43:07 for RePO
(\Cref{tab:repo_runtime_1p7b}). RePO takes about twice as long as TRACE.
These times measure elapsed time on a fixed node. The H200 comparison
below accounts for the number of GPUs used at each stage.

\subsubsection{Construction, Training, and Inference Costs}
\label{app:revision_costs}

\textbf{Constructing supervision.}
TRACE converts existing input--target pairs into contracts locally.
For $15{,}000$ pairs, this takes about three minutes on $16$ CPU cores.
For Narrative$+$ops, we estimate annotation time and API charges from
a separate pilot on $100$ examples with Opus~5
(\Cref{tab:construction_cost}). Annotating $15{,}000$ examples serially
would take $62.5$ hours and cost \$1{,}031.78--\$2{,}670.53. Parallel requests
can reduce elapsed time. The estimate includes follow-up requests for
difficult examples. We use Opus~4.8 for the training rationales in
\Cref{app:trace_formulation}.

\begin{table}[!ht]
\centering
\small
\setlength{\tabcolsep}{5.5pt}
\renewcommand{\arraystretch}{1.10}
\caption{\textbf{Contract construction costs.}
TRACE runs locally on 16 CPU cores. We project serial annotation time
and API charges for Narrative$+$ops from a 100-example Opus~5 pilot.
The range covers the standard workflow and additional calls for harder
examples. Charges include input, reasoning, and output tokens.}
\label{tab:construction_cost}
\begin{tabularx}{\linewidth}{@{}>{\raggedright\arraybackslash}Xrrr@{}}
\toprule
Construction cost & 5,000 examples & 10,000 examples & 15,000 examples \\
\midrule
TRACE time (16 CPU cores) & 63.08 s & 129.15 s & 181.23 s \\
TRACE API cost (USD) & 0 & 0 & 0 \\
Narrative$+$ops serial time & 20 h 50 min & 41 h 40 min & 62 h 30 min \\
Narrative$+$ops API cost (USD) & 343.93--890.18 & 687.85--1,780.35 & 1,031.78--2,670.53 \\
\bottomrule
\end{tabularx}
\end{table}

\begin{table}[!ht]
\centering
\small
\setlength{\tabcolsep}{5.5pt}
\renewcommand{\arraystretch}{1.10}
\caption{\textbf{H200 training cost and TOMG performance.}
All methods use Qwen3-1.7B and the same 2,992 training pairs.
Training cost is the mean number of H200 GPU-hours per run across
training seeds 42, 43, and 44. For SR and joint score, we evaluate the
main checkpoints and average over six tasks and three decoding seeds.}
\label{tab:h200_training_cost}
\begin{tabular}{lrrrc}
\toprule
Method & \makecell{Training\\(GPU$\cdot$h)} & SR & Joint & \makecell{Native\\$C/K/D$ audit} \\
\midrule
Answer-only & 3.9340 & 0.6709 & 0.5165 & No \\
Narrative$+$ops & 3.9816 & 0.7553 & 0.5686 & No \\
TRACE & 4.0390 & 0.7564 & 0.5762 & Yes \\
RePO & 22.5442 & 0.4673 & 0.3184 & No \\
\bottomrule
\end{tabular}
\end{table}

\begin{table}[!ht]
\centering
\small
\setlength{\tabcolsep}{5.5pt}
\renewcommand{\arraystretch}{1.10}
\caption{\textbf{H200 generation time on 300 TOMG prompts.}
We use one H200, batch size 10, temperature $0.1$, decoding seed 42,
and a limit of 1,024 tokens per output. Timings exclude loading and
warm-up. The third column gives the additional time relative to Answer-only.}
\label{tab:h200_inference_cost}
\begin{tabular}{lrrc}
\toprule
Method & \makecell{Generation time\\(s / 300 prompts)}
  & \makecell{Additional\\time (s)} & \makecell{Native\\$C/K/D$ audit} \\
\midrule
Answer-only & 11.176 & --- & No \\
Narrative$+$ops & 19.191 & $+8.015$ & No \\
TRACE & 21.653 & $+10.477$ & Yes \\
RePO & 95.582 & $+84.406$ & No \\
\bottomrule
\end{tabular}
\end{table}

\textbf{Training.}
We sum GPU-hours across training stages, counting the shared SFT run
once and the MolOpt and Structure runs separately. Each stage contributes
its duration in hours multiplied by the number of H200 GPUs it uses.
We average the totals over training seeds $42$, $43$, and $44$
(\Cref{tab:h200_training_cost}). TRACE uses $0.1050$ more GPU-hours than
Answer-only and $0.0574$ more than Narrative$+$ops. It uses $17.92\%$
of the GPU-hours required by RePO.

\textbf{Generation.}
Each model answers the same $300$ prompts, split evenly between MolOpt and
Structure. We time generation on one H200 after warm-up
(\Cref{tab:h200_inference_cost}). Generating a TRACE contract and an answer
takes an additional $10.477$ seconds per $300$ prompts relative to Answer-only
and $2.462$ seconds relative to Narrative$+$ops. TRACE uses $22.65\%$ of
RePO's generation time.

\subsection{Where the Gains Come From: Local Edit in the TRACE Contract}
\label{app:mechanism_appendix}

We next ask why TRACE improves constrained editing. TRACE places a structured
Goal--Local Edit--Safeguard trace before the final answer, but the three fields
play different roles. Goal specifies the desired outcome, Safeguard specifies
what should be preserved, and Local Edit is the only field that describes the
input-specific transformation the model is supposed to carry out. If TRACE
helps bridge the say--do gap by placing an executable edit before the answer,
Local Edit should therefore carry the most direct action signal.

We test this hypothesis through matched training interventions, component
ablations, and controlled forced-prefix interventions. These experiments ask,
respectively, whether the supervised edit must match the current input, whether
Local Edit is sufficient on its own, and whether the trained decoder uses it
when producing the answer. We complement these interventions with a descriptive
attention analysis and a failure taxonomy of the resulting outputs.
\subsubsection{The Supervised Edit Must Match the Input}
\label{app:mechanism_training}

We first test whether TRACE benefits simply from having structured edit text, or
from providing the correct edit for the current input.

\textbf{Setup.}
On Qwen3-1.7B across all six TOMG subtasks, prompts and
\texttt{<answer>} spans are byte-identical, and only the supervised
\texttt{<think>} surface changes. \emph{Remove} replaces the complete Local
Edit block with a fixed placeholder. \emph{Shuffled} replaces it with a
no-self-donor edit from another example in the same subtask and requested
direction or canonical operation, preserving task compatibility while breaking
its correspondence to the current input. Evaluation uses generation seeds
42/43/44.

\begin{table}[H]
  \centering
  \small
  \setlength{\tabcolsep}{4.0pt}
  \renewcommand{\arraystretch}{1.12}
  \caption{\textbf{Partial-factorial contract ablation.}
  All arms share prompt--answer pairs, training recipe, reward, and training
  seed. Scores are six-task per-sample $\mathrm{SR}\!\times\!\mathrm{Sim}$
  means over generation seeds 42/43/44; unlisted combinations were not run.}
  \label{tab:mechanism_training_intervention}
  \label{tab:trace_component_ablation}
  \begin{adjustbox}{max width=\linewidth}
  \begin{tabular}{llccccr}
    \toprule
    Slice & Arm & Goal & Local Edit & Safeguard
      & Avg. $\mathrm{SR}\!\times\!\mathrm{Sim}$ & $\Delta$ vs. Full \\
    \midrule
    Shared & Full TRACE & yes & sample-specific & yes & $\mathbf{0.5762}$ & -- \\
    \midrule
    \multirow{2}{*}{Local Edit}
      & \emph{Shuffled} & yes & stratified donor & yes & $0.5537$ & $-0.0225$ \\
      & \emph{Remove}   & yes & placeholder & yes & $0.5459$ & $-0.0303$ \\
    \midrule
    \multirow{3}{*}{Contract}
      & $L$ only       & no  & sample-specific & no  & $0.5591$ & $-0.0171$ \\
      & $-$Safeguard   & yes & sample-specific & no  & $0.5534$ & $-0.0228$ \\
      & $-$Goal        & no  & sample-specific & yes & $0.5458$ & $-0.0304$ \\
    \midrule
    No trace & SMILES & no & none & no & $0.5165$ & $-0.0597$ \\
    \bottomrule
  \end{tabular}
  \end{adjustbox}
\end{table}

\textbf{Input-matched Local Edit provides the strongest supervision.}
Full TRACE reaches $0.5762$ average
$\mathrm{SR}\!\times\!\mathrm{Sim}$, compared with $0.5459$ for
\emph{Remove} and $0.5537$ for \emph{Shuffled}
(\Cref{tab:mechanism_training_intervention}). The shuffled edit retains some of
the benefit of providing a task-compatible transformation, but does not recover
the full TRACE result. In a single-seed MolOpt trajectory, both Full and
Shuffled also show fewer late wrong-direction failures than Remove and
SMILES-only supervision. Together, these results indicate that useful edit
content matters, while matching that edit to the current input is needed for
the full gain.

\subsubsection{The Contract Is Not Reducible to Local Edit}
\label{app:mechanism_contract}

Given the benefit of an input-matched Local Edit, we next ask whether it is
sufficient on its own.

\textbf{Setup.}
We ablate Goal, Safeguard, or both under the same matched SFT$\to$GRPO recipe.
The partial-factorial design compares $L$ only, $L{+}S$ ($-$Goal), $G{+}L$
($-$Safeguard), and the full $G{+}L{+}S$ contract. Because these component
arms use one training seed, we treat the comparison as an interaction
diagnostic rather than a general estimate of component effect sizes.

\textbf{Local Edit carries most of the signal, but the full contract performs best.}
The $L$-only arm is the strongest incomplete variant at $0.5591$, but remains
$0.0171$ below Full TRACE (\Cref{tab:trace_component_ablation}). Adding Goal
or Safeguard alone does not improve over $L$ only, whereas the complete
$G{+}L{+}S$ contract reaches $0.5762$. This is consistent with Local Edit
specifying the transformation, while Goal and Safeguard provide complementary
objective and preservation constraints around it.

The effect also varies by subtask. Removing Goal improves LogP and MR, where
edit direction is already explicit in the prompt, but hurts SubComponent and
DelComponent, where the requested group must be disambiguated. Local Edit is
therefore the dominant component, but its benefit is strongest within the full
contract rather than in isolation.

\subsubsection{The Decoder Reads Local Edit at Inference Time}
\label{app:mechanism_intervention_sec}

The training ablations show what information is useful during learning. We next
test whether the trained decoder also depends on Local Edit when generating the
answer.

\textbf{Checking the control.}
We sample $100$ prompts per TOMG subtask for which Qwen3-1.7B generates
a parseable contract. To isolate the effect of changing a field, we first
restart decoding at the answer boundary with the original prefix token
IDs. This avoids changing the prefix through retokenization. With greedy
decoding, the continuation reproduces the original answer token for token.
At temperature $0.1$, both procedures yield the same family-level SR and
joint score (\Cref{tab:prefix_equivalence}).

\begin{table}[!ht]
\centering
\small
\setlength{\tabcolsep}{6pt}
\renewcommand{\arraystretch}{1.10}
\caption{\textbf{Restarting from the original prefix preserves the aggregate scores.}
Free generation and clean continuation use the same $300$ inputs per TOMG
task family, checkpoint, and decoding temperature ($0.1$).}
\label{tab:prefix_equivalence}
\begin{tabular}{lrrrr}
\toprule
Task family & Free SR & Clean SR & Free joint & Clean joint \\
\midrule
MolOpt    & 0.753333 & 0.753333 & 0.592446 & 0.592446 \\
Structure & 0.760000 & 0.760000 & 0.569072 & 0.569072 \\
\bottomrule
\end{tabular}
\end{table}

\textbf{Changing the prefix.}
We either remove a field or swap in text from another example in the
same task. Swaps can replace a single field or the entire contract.
We generate a new answer and compare it with the clean continuation for
the same input. We retain swaps that change the field and exclude Local
Edit donors that specify the same normalized operation. As a control,
we also swap the Goal field, which is identical within each task. We compute $95\%$ confidence intervals
using $5{,}000$ paired bootstrap resamples.

\begin{table}[!ht]
\centering
\small
\setlength{\tabcolsep}{5.5pt}
\renewcommand{\arraystretch}{1.10}
\caption{\textbf{Paired TRACE-field interventions.}
Changes are relative to clean continuation (MolOpt clean SR $0.7533$, joint
$0.5924$; Structure clean SR $0.7600$, joint $0.5691$), with 95\% confidence
intervals from 5,000 paired bootstrap resamples. Local Edit interventions are
bolded.}
\label{tab:mechanism_intervention}
\begin{tabular}{lcc}
\toprule
\multicolumn{3}{c}{\textbf{MolOpt}} \\
\midrule
Intervention & $\Delta$SR [95\% CI] & $\Delta$joint [95\% CI] \\
\midrule
Remove Goal & $+0.000\;[-0.020,+0.020]$ & $+0.001\;[-0.013,+0.016]$ \\
\textbf{Remove Local Edit}
  & $\mathbf{-0.150\;[-0.200,-0.100]}$ & $\mathbf{-0.130\;[-0.170,-0.090]}$ \\
Remove Safeguard & $-0.013\;[-0.033,+0.003]$ & $-0.011\;[-0.026,+0.004]$ \\
Swap Goal & $+0.000\;[-0.000,+0.000]$ & $-0.000\;[-0.000,+0.000]$ \\
\textbf{Swap Local Edit}
  & $\mathbf{-0.075\;[-0.115,-0.035]}$ & $\mathbf{-0.060\;[-0.092,-0.028]}$ \\
Swap Safeguard & $+0.000\;[-0.013,+0.013]$ & $-0.000\;[-0.010,+0.009]$ \\
Swap full TRACE & $-0.025\;[-0.070,+0.021]$ & $-0.017\;[-0.050,+0.017]$ \\
\midrule
\multicolumn{3}{c}{\textbf{Structure}} \\
\midrule
Intervention & $\Delta$SR [95\% CI] & $\Delta$joint [95\% CI] \\
\midrule
Remove Goal & $-0.010\;[-0.027,+0.003]$ & $-0.010\;[-0.021,-0.001]$ \\
\textbf{Remove Local Edit}
  & $\mathbf{-0.240\;[-0.290,-0.190]}$ & $\mathbf{-0.190\;[-0.230,-0.150]}$ \\
Remove Safeguard & $+0.003\;[-0.007,+0.017]$ & $+0.001\;[-0.006,+0.009]$ \\
Swap Goal & $+0.000\;[+0.000,+0.000]$ & $+0.000\;[+0.000,+0.000]$ \\
\textbf{Swap Local Edit}
  & $\mathbf{-0.092\;[-0.133,-0.047]}$ & $\mathbf{-0.070\;[-0.102,-0.038]}$ \\
Swap Safeguard & $+0.000\;[-0.011,+0.011]$ & $-0.001\;[-0.009,+0.005]$ \\
Swap full TRACE & $-0.052\;[-0.086,-0.019]$ & $-0.037\;[-0.061,-0.015]$ \\
\bottomrule
\end{tabular}
\end{table}

\textbf{The decoder uses the content of Local Edit.}
Removing $L$ lowers SR by $15.0$ and $24.0$ percentage points in MolOpt
and Structure, respectively. Swapping $L$ lowers SR by $7.5$ and $9.2$
points. Both interventions also lower joint score, with intervals below
zero for both metrics in both families (\Cref{tab:mechanism_intervention}).
Most Goal and Safeguard intervals include zero. Removing Goal in Structure
lowers joint score. Swapping the full contract lowers both scores in
Structure, while the MolOpt intervals include zero.

\subsubsection{Attention Provides a Descriptive Readout}
\label{app:attention_routing}

The forced-prefix interventions show that Local Edit affects answer generation.
We next complement these results with an attention analysis of where answer
tokens focus within the generated contract.

\textbf{Setup.}
On the main-table Qwen3-1.7B checkpoints, we run forced decoding on each
policy's own evaluation generations and measure self-attention from answer
tokens. Because TRACE fields differ in length, we compare per-token attention
density within each trace rather than absolute attention mass across arms. The
probe uses $100$ test rows per subtask ($300$ per family).

\begin{figure}[!ht]
    \centering
    \includegraphics[width=0.43\linewidth]{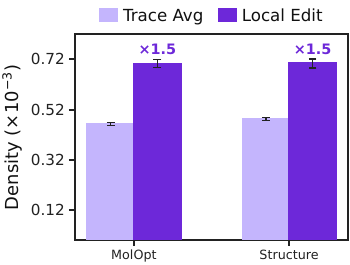}
    \caption{\textbf{Answer tokens attend most densely to Local Edit.}
    Per-token attention density within TRACE for Qwen3-1.7B; $n=300$ per
    family. Local Edit receives about $1.5\times$ the full-trace average.}
    \label{fig:attn_routing}
\end{figure}

\textbf{Answer tokens attend most densely to Local Edit.}
Across the TRACE SFT and GRPO checkpoints, Local Edit receives about
$1.4$--$1.8\times$ the average per-token attention density of the full trace
(\Cref{fig:attn_routing}). This is consistent with the intervention results and
further localizes the answer-generation signal to Local Edit, while the
attention analysis itself remains descriptive.

\FloatBarrier

\subsubsection{Where the Gains Land}
\label{app:failure_taxonomy}

The preceding analyses support Local Edit as the main action-bearing field. We
finally examine how this advantage appears in the model's observable failure
modes.

\textbf{Setup.}
We re-score the generated outputs from all six TOMG subtasks
($5{,}000$ per subtask) for \textsc{SFT-SMILES+GRPO}, \textsc{RePO}, and
\textsc{TRACE+GRPO} across generation seeds 42/43/44.

Failure categories are
mutually exclusive under a fixed precedence rule. \emph{Invalid} denotes an
unparseable or chemically invalid output; \emph{No-op} denotes an unchanged molecule;
and \emph{Wrong direction} denotes a MolOpt edit that moves the requested property in
the wrong direction. For Structure, \emph{Wrong operation} means that the
requested structural edit is not realized, \emph{Preservation/fragment}
captures violations of the required preservation constraints, and
\emph{Low similarity} denotes an otherwise valid edit that falls below the
task similarity criterion. The \textsc{Success} matches the reported SR.
\begin{table}[!htbp]
\centering
\small
\setlength{\tabcolsep}{5.2pt}
\renewcommand{\arraystretch}{1.12}
\caption{\textbf{Mutually exclusive TOMG failure taxonomy.}
Rates are mean$_{\pm}$std over generation seeds
42/43/44, and \textsc{Success} equals the main-table SR.}
\label{tab:failure_taxonomy}
\begin{tabular}{llrrr}
\toprule
Family & Outcome category & \textsc{SMILES+GRPO} & \textsc{RePO} & \textsc{TRACE+GRPO} \\
\midrule
\multirow{4}{*}{\textsc{MolOpt}}
 & Invalid                & $0.060_{\pm0.000}$ & $0.002_{\pm0.000}$ & $0.028_{\pm0.001}$ \\
 & No-op                  & $0.027_{\pm0.000}$ & $0.031_{\pm0.000}$ & $0.001_{\pm0.000}$ \\
 & Wrong direction        & $0.252_{\pm0.000}$ & $0.483_{\pm0.002}$ & $0.190_{\pm0.001}$ \\
 & Success                & $0.661_{\pm0.000}$ & $0.485_{\pm0.003}$ & $0.781_{\pm0.001}$ \\
\midrule
\multirow{6}{*}{\textsc{Structure}}
 & Invalid                & $0.059_{\pm0.000}$ & $0.017_{\pm0.001}$ & $0.026_{\pm0.001}$ \\
 & No-op                  & $0.020_{\pm0.000}$ & $0.064_{\pm0.001}$ & $0.013_{\pm0.000}$ \\
 & Preservation/fragment  & $0.008_{\pm0.000}$ & $0.127_{\pm0.002}$ & $0.023_{\pm0.001}$ \\
 & Low similarity         & $0.003_{\pm0.000}$ & $0.033_{\pm0.001}$ & $0.002_{\pm0.000}$ \\
 & Wrong operation        & $0.229_{\pm0.000}$ & $0.310_{\pm0.001}$ & $0.204_{\pm0.001}$ \\
 & Success                & $0.681_{\pm0.000}$ & $0.450_{\pm0.001}$ & $0.732_{\pm0.001}$ \\
\bottomrule
\end{tabular}
\end{table}

\begin{table}[!htbp]
\centering
\small
\setlength{\tabcolsep}{5.5pt}
\renewcommand{\arraystretch}{1.12}
\caption{\textbf{Where successful edits occur.}
Entries are percentages of all rows that both succeed and fall in each
similarity bin, using the same checkpoints as \Cref{tab:failure_taxonomy}.}
\label{tab:useful_edit_distribution}
\begin{tabular}{llrrrrr}
\toprule
Family & Arm & $[0,0.1)$ & $[0.1,0.4)$ & $[0.4,0.6)$ & $[0.6,0.8)$ & $[0.8,1]$ \\
\midrule
\multirow{2}{*}{\textsc{MolOpt}}
 & \textsc{SMILES+GRPO} & $0.00_{\pm0.00}$ & $0.03_{\pm0.00}$ & $1.77_{\pm0.00}$ & $29.44_{\pm0.04}$ & $34.82_{\pm0.02}$ \\
 & \textsc{TRACE+GRPO}  & $1.25_{\pm0.09}$ & $0.17_{\pm0.03}$ & $1.21_{\pm0.07}$ & $34.16_{\pm0.14}$ & $41.28_{\pm0.07}$ \\
\midrule
\multirow{2}{*}{\textsc{Structure}}
 & \textsc{SMILES+GRPO} & $0.00_{\pm0.00}$ & $0.00_{\pm0.00}$ & $3.22_{\pm0.03}$ & $44.11_{\pm0.02}$ & $20.80_{\pm0.01}$ \\
 & \textsc{TRACE+GRPO}  & $0.00_{\pm0.00}$ & $0.00_{\pm0.00}$ & $4.19_{\pm0.04}$ & $49.62_{\pm0.05}$ & $19.39_{\pm0.00}$ \\
\bottomrule
\end{tabular}
\end{table}

\textbf{TRACE primarily reduces ineffective or misdirected edits.}
On MolOpt, TRACE substantially reduces wrong-direction outputs and nearly
eliminates no-op generations, while also lowering the invalid rate relative to
SMILES+GRPO. On Structure, the largest reductions are in wrong-operation,
invalid, and no-op failures, together with a small reduction in low-similarity
outputs (\Cref{tab:failure_taxonomy}). Preservation/fragment failures increase
slightly, indicating that the gain is not uniform across all error types. The
additional successes nevertheless occur mainly at moderate-to-high similarity
(\Cref{tab:useful_edit_distribution}), suggesting that the improvement comes
primarily from carrying out the requested transformation more reliably rather
than from allowing larger departures from the input.

\textbf{Conclusion.}
Taken together, these analyses support Local Edit as the main action-bearing
component through which TRACE narrows the say--do gap. Its supervision is most
effective when matched to the current input, the trained decoder relies on it
when generating the answer, and answer tokens attend to it most densely within
the contract. Local Edit is nevertheless not sufficient on its own: the full
Goal--Local Edit--Safeguard contract performs best. Consistent with this mechanism,
TRACE's gains appear primarily as fewer no-op, wrong-direction, and
wrong-operation outputs, rather than as less constrained departures from the
input.

\section{Expanded Related Work}
\label{app:related_full}

This section expands \Cref{sec:related_work} along five lines: molecular
editing and design, outcome and process supervision, reasoning-data
construction, chain-of-thought faithfulness, and executable verification.

\noindent\textbf{Molecule editing and optimization with LLMs.}
Text-conditioned models learn mappings between molecules and
language~\citep{edwards2022translationmoleculesnaturallanguage,
edwards-etal-2021-text2mol}, generate molecules from descriptions
~\citep{Li_2024,liu2023molxptwrappingmoleculestext}, and perform
instruction-guided property editing
~\citep{ye2023drugassistlargelanguagemodel,
dey2025gellmogeneralizinglargelanguage}. TOMG and MUMO provide controlled
settings for constrained molecular editing with explicit optimization and
preservation criteria
~\citep{li2026speaktostructureevaluatingllmsopendomain,
dey2025gellmogeneralizinglargelanguage}. RePO further applies
reference-guided RL to molecular editing while generating free-form reasoning
~\citep{li2026referenceguidedpolicyoptimizationmolecular}, connecting this
setting to broader work that distills reasoning from stronger LLMs or optimizes
it with process rewards
~\citep{mukherjee2023orca,lightman2023letsverifystepstep}.
SMDD-Bench places related operations, including lead optimization and scaffold
hopping, inside longer-horizon workflows with protein targets and tool use
~\citep{han2026smddbench}. TRACE differs in representing the declared
transformation as a typed edit contract that can be checked directly against
the generated object. We therefore use molecular editing as a controlled
testbed for whether a model can carry out a requested change while preserving
the relevant parts of the input, rather than as a complete simulation of
hit-to-lead discovery.

\noindent\textbf{Outcome, rubric, and process rewards.}
RLVR improves reasoning and generation by rewarding checkable final answers
~\citep{lambert2025tulu3pushingfrontiers,Guo_2025}. Common optimizers include
GRPO~\citep{shao2024deepseekmathpushinglimitsmathematical},
REINFORCE-style objectives
~\citep{ahmadian2024basicsrevisitingreinforcestyle,
zheng2025groupsequencepolicyoptimization,
minimax2025minimaxm1scalingtesttimecompute}, and
PPO~\citep{schulman2017proximalpolicyoptimizationalgorithms,
ouyang2022traininglanguagemodelsfollow}. In molecular editing,
RePO~\citep{li2026referenceguidedpolicyoptimizationmolecular} couples GRPO to a
similarity-aware property reward and generates a free-form
\texttt{<think>} trace before the molecule. Its reward evaluates the final
molecule rather than requiring the intermediate trace to expose claims that can
be replayed against the answer.

Post-training can also supervise intermediate reasoning. Process reward models
score intermediate steps
~\citep{lightman2023letsverifystepstep,
wang2024mathshepherdverifyreinforcellms,
uesato2022solvingmathwordproblems}. Rubrics as Rewards evaluates outputs
against instance-specific criteria using an LLM grader
~\citep{gunjal2026rubricsrewards}, while step-wise rubrics localize this
feedback to individual reasoning steps~\citep{xie2026stepwiserubrics}.
TRACE differs in defining a typed claim space with task-specific execution
semantics: the checker recomputes whether those claims are realized in the
generated answer, rather than assigning a score directly to unrestricted
reasoning text.

\noindent\textbf{Language-model-authored reasoning data.}
Reasoning supervision can be distilled from explanations generated by stronger
closed-source models, as in Orca's use of GPT-4 and ChatGPT traces
~\citep{mukherjee2023orca}. Models can also bootstrap their own supervision:
STaR iteratively trains on rationales associated with correct answers
~\citep{zelikman2022starbootstrappingreasoningreasoning}, while ReST alternates
generation, filtering, and fine-tuning
~\citep{gulcehre2023reinforcedselftrainingrestlanguage}. These approaches can
provide useful intermediate supervision, but LLM-authored rationales are
typically generated independently for each example and need not be grounded in
a fixed set of task facts or edit semantics. Construction can also be costly at
scale because every training example requires additional model inference,
especially when a frontier LLM is used as the teacher.

TRACE instead renders supervision from a fixed task-specific fact layer into a
shared typed contract. When domain tools are available, this construction is
deterministic and does not require frontier-model inference for every training
example. The narrative controls in \Cref{app:trace_formulation} compare this
fact-derived contract with frontier-LLM-authored free-form reasoning under
matched downstream training. The no-tool control in
\Cref{app:notool_trace} holds the TRACE schema fixed while replacing
deterministic fact extraction with frontier-LLM construction. These experiments
separate the representation of the supervision from the method and cost of
constructing it.

\noindent\textbf{Chain-of-thought faithfulness and the say--do gap.}
A reasoning trace is useful for oversight only to the extent that its stated
content corresponds to the behavior that produces the answer
~\citep{jacovi-goldberg-2020-towards}. Prior work studies this relationship
through cue interventions, trace perturbations, and monitoring analyses.
Free-form CoT can omit information that determines the answer
~\citep{turpin2023languagemodelsdontsay}, remain stable when its stated
reasoning is perturbed~\citep{lanham2023measuringfaithfulnesschain}, and remain
unfaithful under natural prompts
~\citep{arcuschin2026chainofthoughtreasoningwildfaithful}. Related failures
persist in RL-trained reasoning models
~\citep{chen2025reasoningmodelsdontsay}, motivating methods that inspect or
supervise intermediate reasoning rather than relying on final-answer accuracy
alone~\citep{korbak2025chainthoughtmonitorabilitynew,
baker2025monitoringreasoningmodelsmisbehavior}.

\citet{yu2026outcomerewardsguaranteeverifiable} further show that improving
answer accuracy under outcome-only RLVR does not reliably increase the causal
importance or informational sufficiency of the generated trace. TRACE targets
a narrower, directly testable relationship: whether the generated object
carries out the edit declared in the trace. Typed edit claims give this
relationship explicit execution semantics, allowing $D$ to measure say--do
consistency directly against the generated answer. We do not equate this with
complete causal faithfulness; it tests the more specific question of whether
the model does what its trace says.

\noindent\textbf{Executable reasoning and validation artifacts.}
Tool-augmented agents such as ChemCrow and ReAct ground generation through
external actions
~\citep{bran2023chemcrowaugmentinglargelanguagemodels,
yao2023reactsynergizingreasoningacting}; PoT and PAL execute model-produced
programs~\citep{chen2023programthoughtspromptingdisentangling,
gao2023palprogramaidedlanguagemodels}. Faithful CoT executes a symbolic chain
with a deterministic solver~\citep{lyu2023faithfulchainofthoughtreasoning}.
VeryTrace translates free-form traces into a compilable DSL and combines
mechanical checks with targeted LLM audits
~\citep{zhong2026verytrace}. HarnessLLM trains a model to generate executable
test harnesses that validate program outputs and support test-time selection
~\citep{liu2025harnessllm}.

These methods expose different executable interfaces. Tool-using agents execute
external actions, program-based reasoning executes intermediate computations,
and test harnesses validate program behavior. TRACE instead connects a
declarative edit contract to a separately generated structured answer and asks
whether the latter realizes the former. This trace--answer interface allows the
same task-specific checker to support construction auditing, optional process
feedback, and reference-answer-free test-time selection.

The same edit semantics connect the three stages: we extract edit facts
from training pairs, teach the model to state them before the answer,
and recompute them on the generated object for verification.
\Cref{tab:verification_targets} compares what each approach checks.

\begin{table}[!ht]
\centering
\small
\setlength{\tabcolsep}{5.5pt}
\renewcommand{\arraystretch}{1.10}
\caption{\textbf{Verification targets and their relation to the answer.}}
\label{tab:verification_targets}
\begin{tabularx}{\linewidth}{
    >{\raggedright\arraybackslash}p{0.24\linewidth}
    >{\raggedright\arraybackslash}p{0.25\linewidth}
    >{\raggedright\arraybackslash}X}
\toprule
Method & What is verified & Relation to the answer \\
\midrule
Faithful CoT~\citep{lyu2023faithfulchainofthoughtreasoning}
& Executable symbolic reasoning
& A solver executes the reasoning program to produce the answer. \\
VeryTrace~\citep{zhong2026verytrace}
& Formalized reasoning traces
& Reasoning steps are translated into a DSL for verification and repair. \\
HarnessLLM~\citep{liu2025harnessllm}
& Program behavior
& Generated test harnesses validate program outputs. \\
TRACE
& Declared versus executed edits
& The generated answer is checked against the preceding edit contract. \\
\bottomrule
\end{tabularx}
\end{table}
\FloatBarrier

\section{Detailed Result Tables}
\label{sec:appendix}
\suppressfloats[t]%
\vspace{-5pt}

The tables below give the complete per-task results for the remaining molecular
settings.\label{app:full_tables}

\begin{table}[!htbp]
    \centering
    \scriptsize
    \setlength{\tabcolsep}{3.2pt}
    \renewcommand{\arraystretch}{1.08}
    \caption{
    \textbf{Per-task TOMG-Bench results with Qwen3-4B.}
    Rows report SR, Sim, and per-sample $\mathrm{SR}\!\times\!\mathrm{Sim}$; cells are mean$\pm$std over generation seeds 42/43/44.
    }
    \label{tab:main_tomg_4b}
    \resizebox{\textwidth}{!}{
    \begin{tabular}{ccc*{5}{c}}
    \toprule
    \makecell[c]{Task\\Type}
    & Task
    & Metric
    & \makecell[c]{SFT-SMILES}
    & \makecell[c]{SFT-Trace}
    & \makecell[c]{RePO}
    & \makecell[c]{SFT-SMILES\\+GRPO}
    & \makecell[c]{SFT-Trace\\+GRPO} \\
    \midrule

    \multirow{9}{*}{\makecell[c]{Property\\Optimization}}
    & \multirow{3}{*}{LogP}
    & SR
    & $0.7195_{\pm 0.0092}$ & $\underline{0.8395}_{\pm 0.0021}$ & $0.5919_{\pm 0.0021}$ & $0.7129_{\pm 0.0010}$ & $\mathbf{0.9011}_{\pm 0.0001}$ \\
    & & Sim
    & $0.7058_{\pm 0.0045}$ & $0.6367_{\pm 0.0028}$ & $0.6478_{\pm 0.0024}$ & $\underline{0.7089}_{\pm 0.0006}$ & $\mathbf{0.7704}_{\pm 0.0002}$ \\
    & & SR$\times$Sim
    & $0.5025_{\pm 0.0048}$ & $\underline{0.5479}_{\pm 0.0020}$ & $0.3834_{\pm 0.0019}$ & $0.4990_{\pm 0.0014}$ & $\mathbf{0.7024}_{\pm 0.0003}$ \\

    \cmidrule(lr){2-8}

    & \multirow{3}{*}{MR}
    & SR
    & $0.7244_{\pm 0.0081}$ & $\underline{0.7870}_{\pm 0.0041}$ & $0.8044_{\pm 0.0035}$ & $0.7177_{\pm 0.0014}$ & $\mathbf{0.8421}_{\pm 0.0016}$ \\
    & & Sim
    & $0.7165_{\pm 0.0103}$ & $0.6347_{\pm 0.0012}$ & $0.6307_{\pm 0.0009}$ & $\underline{0.7235}_{\pm 0.0004}$ & $\mathbf{0.7594}_{\pm 0.0017}$ \\
    & & SR$\times$Sim
    & $0.5026_{\pm 0.0051}$ & $\underline{0.5067}_{\pm 0.0031}$ & $0.5070_{\pm 0.0017}$ & $0.4980_{\pm 0.0013}$ & $\mathbf{0.6471}_{\pm 0.0000}$ \\

    \cmidrule(lr){2-8}

    & \multirow{3}{*}{QED}
    & SR
    & $0.5061_{\pm 0.0045}$ & $\underline{0.5571}_{\pm 0.0060}$ & $0.5451_{\pm 0.0038}$ & $0.5030_{\pm 0.0029}$ & $\mathbf{0.6542}_{\pm 0.0007}$ \\
    & & Sim
    & $0.7015_{\pm 0.0063}$ & $0.6434_{\pm 0.0029}$ & $0.6422_{\pm 0.0024}$ & $\underline{0.7059}_{\pm 0.0006}$ & $\mathbf{0.7669}_{\pm 0.0012}$ \\
    & & SR$\times$Sim
    & $0.3538_{\pm 0.0024}$ & $\underline{0.3681}_{\pm 0.0036}$ & $0.3520_{\pm 0.0023}$ & $0.3519_{\pm 0.0018}$ & $\mathbf{0.5028}_{\pm 0.0008}$ \\

    \midrule

    \multirow{9}{*}{\makecell[c]{Structure\\Optimization}}
    & \multirow{3}{*}{Add}
    & SR
    & $0.5982_{\pm 0.0166}$ & $0.6629_{\pm 0.0003}$ & $0.6305_{\pm 0.0046}$ & $\underline{0.6905}_{\pm 0.0003}$ & $\mathbf{0.7290}_{\pm 0.0003}$ \\
    & & Sim
    & $0.6965_{\pm 0.0032}$ & $0.6531_{\pm 0.0010}$ & $0.6194_{\pm 0.0009}$ & $\underline{0.7608}_{\pm 0.0001}$ & $\mathbf{0.7645}_{\pm 0.0003}$ \\
    & & SR$\times$Sim
    & $0.4200_{\pm 0.0118}$ & $0.4649_{\pm 0.0002}$ & $0.4340_{\pm 0.0033}$ & $\underline{0.5230}_{\pm 0.0004}$ & $\mathbf{0.5667}_{\pm 0.0003}$ \\

    \cmidrule(lr){2-8}

    & \multirow{3}{*}{Del}
    & SR
    & $0.6411_{\pm 0.0086}$ & $0.6659_{\pm 0.0015}$ & $0.5021_{\pm 0.0038}$ & $\underline{0.7595}_{\pm 0.0010}$ & $\mathbf{0.8138}_{\pm 0.0009}$ \\
    & & Sim
    & $0.6692_{\pm 0.0079}$ & $0.5840_{\pm 0.0013}$ & $0.5563_{\pm 0.0019}$ & $\mathbf{0.6968}_{\pm 0.0002}$ & $\underline{0.6773}_{\pm 0.0007}$ \\
    & & SR$\times$Sim
    & $0.4225_{\pm 0.0046}$ & $0.4313_{\pm 0.0009}$ & $0.3262_{\pm 0.0023}$ & $\underline{0.5349}_{\pm 0.0007}$ & $\mathbf{0.5726}_{\pm 0.0007}$ \\

    \cmidrule(lr){2-8}

    & \multirow{3}{*}{Sub}
    & SR
    & $0.6306_{\pm 0.0052}$ & $0.6849_{\pm 0.0002}$ & $0.4561_{\pm 0.0007}$ & $\underline{0.6985}_{\pm 0.0004}$ & $\mathbf{0.7590}_{\pm 0.0010}$ \\
    & & Sim
    & $0.7310_{\pm 0.0012}$ & $0.7048_{\pm 0.0004}$ & $0.6021_{\pm 0.0004}$ & $\mathbf{0.7597}_{\pm 0.0002}$ & $\underline{0.7485}_{\pm 0.0007}$ \\
    & & SR$\times$Sim
    & $0.4767_{\pm 0.0036}$ & $0.5145_{\pm 0.0002}$ & $0.3416_{\pm 0.0004}$ & $\underline{0.5315}_{\pm 0.0003}$ & $\mathbf{0.5737}_{\pm 0.0007}$ \\

    \midrule

    \multirow{3}{*}{\makecell[c]{All\\Tasks}}
    & \multirow{3}{*}{Avg}
    & SR
    & $0.6366_{\pm 0.0085}$ & $\underline{0.6995}_{\pm 0.0005}$ & $0.5883_{\pm 0.0012}$ & $0.6804_{\pm 0.0007}$ & $\mathbf{0.7832}_{\pm 0.0006}$ \\
    & & Sim
    & $0.7034_{\pm 0.0041}$ & $0.6428_{\pm 0.0007}$ & $0.6164_{\pm 0.0009}$ & $\underline{0.7259}_{\pm 0.0003}$ & $\mathbf{0.7478}_{\pm 0.0002}$ \\
    & & SR$\times$Sim
    & $0.4463_{\pm 0.0052}$ & $0.4722_{\pm 0.0002}$ & $0.3907_{\pm 0.0011}$ & $\underline{0.4897}_{\pm 0.0005}$ & $\mathbf{0.5942}_{\pm 0.0003}$ \\

    \bottomrule
    \end{tabular}
    }
\end{table}
\vspace{-5pt}

\begin{table}[!htbp]
    \centering
    \scriptsize
    \setlength{\tabcolsep}{3.0pt}
    \renewcommand{\arraystretch}{1.08}
    \caption{
    \textbf{Per-task TOMG-Bench results with Qwen3-8B.}
    Rows report SR, Sim, and per-sample $\mathrm{SR}\!\times\!\mathrm{Sim}$; cells are mean$\pm$std over generation seeds 42/43/44.
    }
    \label{tab:main_tomg_8b}
    \resizebox{\textwidth}{!}{
    \begin{tabular}{ccc*{5}{c}}
    \toprule
    \makecell[c]{Task\\Type}
    & Task
    & Metric
    & \makecell[c]{SFT-SMILES}
    & \makecell[c]{SFT-Trace}
    & \makecell[c]{RePO}
    & \makecell[c]{SFT-SMILES\\+GRPO}
    & \makecell[c]{SFT-Trace\\+GRPO} \\
    \midrule

    \multirow{9}{*}{\makecell[c]{Property\\Optimization}}
    & \multirow{3}{*}{LogP}
    & SR
    & $0.7781_{\pm 0.0008}$ & $\underline{0.8370}_{\pm 0.0026}$ & $0.6295_{\pm 0.0025}$ & $0.8237_{\pm 0.0004}$ & $\mathbf{0.9279}_{\pm 0.0008}$ \\
    & & Sim
    & $0.6932_{\pm 0.0002}$ & $0.6437_{\pm 0.0019}$ & $0.6451_{\pm 0.0018}$ & $\underline{0.7512}_{\pm 0.0004}$ & $\mathbf{0.7892}_{\pm 0.0007}$ \\
    & & SR$\times$Sim
    & $0.5364_{\pm 0.0004}$ & $0.5489_{\pm 0.0032}$ & $0.4063_{\pm 0.0015}$ & $\underline{0.6148}_{\pm 0.0002}$ & $\mathbf{0.7377}_{\pm 0.0007}$ \\
    \cmidrule(lr){2-8}
    & \multirow{3}{*}{MR}
    & SR
    & $0.7463_{\pm 0.0010}$ & $\underline{0.8110}_{\pm 0.0017}$ & $0.6964_{\pm 0.0048}$ & $0.6995_{\pm 0.0007}$ & $\mathbf{0.9030}_{\pm 0.0026}$ \\
    & & Sim
    & $0.7053_{\pm 0.0006}$ & $0.6469_{\pm 0.0024}$ & $0.6407_{\pm 0.0030}$ & $\mathbf{0.7688}_{\pm 0.0001}$ & $\underline{0.7536}_{\pm 0.0026}$ \\
    & & SR$\times$Sim
    & $0.5172_{\pm 0.0011}$ & $\underline{0.5292}_{\pm 0.0030}$ & $0.4442_{\pm 0.0023}$ & $0.5270_{\pm 0.0004}$ & $\mathbf{0.6833}_{\pm 0.0029}$ \\
    \cmidrule(lr){2-8}
    & \multirow{3}{*}{QED}
    & SR
    & $0.4939_{\pm 0.0006}$ & $\underline{0.5565}_{\pm 0.0060}$ & $0.5163_{\pm 0.0012}$ & $0.5064_{\pm 0.0002}$ & $\mathbf{0.6791}_{\pm 0.0017}$ \\
    & & Sim
    & $0.6930_{\pm 0.0001}$ & $0.6506_{\pm 0.0030}$ & $0.6508_{\pm 0.0008}$ & $\underline{0.7533}_{\pm 0.0002}$ & $\mathbf{0.7686}_{\pm 0.0015}$ \\
    & & SR$\times$Sim
    & $0.3410_{\pm 0.0002}$ & $0.3693_{\pm 0.0035}$ & $0.3320_{\pm 0.0007}$ & $\underline{0.3802}_{\pm 0.0001}$ & $\mathbf{0.5313}_{\pm 0.0009}$ \\
    \midrule
    \multirow{9}{*}{\makecell[c]{Structure\\Optimization}}
    & \multirow{3}{*}{Add}
    & SR
    & $0.6473_{\pm 0.0007}$ & $\underline{0.7779}_{\pm 0.0010}$ & $0.6069_{\pm 0.0004}$ & $0.6981_{\pm 0.0001}$ & $\mathbf{0.8249}_{\pm 0.0118}$ \\
    & & Sim
    & $0.6979_{\pm 0.0002}$ & $0.6468_{\pm 0.0012}$ & $0.5815_{\pm 0.0018}$ & $\mathbf{0.7705}_{\pm 0.0001}$ & $\underline{0.7456}_{\pm 0.0010}$ \\
    & & SR$\times$Sim
    & $0.4514_{\pm 0.0005}$ & $\underline{0.5406}_{\pm 0.0008}$ & $0.4130_{\pm 0.0010}$ & $0.5372_{\pm 0.0001}$ & $\mathbf{0.6239}_{\pm 0.0089}$ \\
    \cmidrule(lr){2-8}
    & \multirow{3}{*}{Del}
    & SR
    & $0.7046_{\pm 0.0010}$ & $0.6908_{\pm 0.0014}$ & $0.4953_{\pm 0.0044}$ & $\underline{0.7407}_{\pm 0.0010}$ & $\mathbf{0.8417}_{\pm 0.0023}$ \\
    & & Sim
    & $0.6504_{\pm 0.0005}$ & $0.5903_{\pm 0.0009}$ & $0.5368_{\pm 0.0019}$ & $\mathbf{0.6951}_{\pm 0.0004}$ & $\underline{0.6869}_{\pm 0.0003}$ \\
    & & SR$\times$Sim
    & $0.4595_{\pm 0.0006}$ & $0.4460_{\pm 0.0007}$ & $0.3165_{\pm 0.0025}$ & $\underline{0.5235}_{\pm 0.0007}$ & $\mathbf{0.5937}_{\pm 0.0016}$ \\
    \cmidrule(lr){2-8}
    & \multirow{3}{*}{Sub}
    & SR
    & $0.6761_{\pm 0.0003}$ & $0.6514_{\pm 0.0019}$ & $0.4731_{\pm 0.0017}$ & $\underline{0.7181}_{\pm 0.0002}$ & $\mathbf{0.7383}_{\pm 0.0007}$ \\
    & & Sim
    & $0.7389_{\pm 0.0004}$ & $0.7197_{\pm 0.0004}$ & $0.5954_{\pm 0.0016}$ & $\mathbf{0.7590}_{\pm 0.0003}$ & $\underline{0.7420}_{\pm 0.0009}$ \\
    & & SR$\times$Sim
    & $0.5106_{\pm 0.0002}$ & $0.4915_{\pm 0.0012}$ & $0.3486_{\pm 0.0009}$ & $\underline{0.5468}_{\pm 0.0002}$ & $\mathbf{0.5597}_{\pm 0.0005}$ \\
    \midrule
    \multirow{3}{*}{\makecell[c]{All\\Tasks}}
    & \multirow{3}{*}{Avg}
    & SR
    & $0.6744_{\pm 0.0001}$ & $\underline{0.7208}_{\pm 0.0013}$ & $0.5696_{\pm 0.0008}$ & $0.6978_{\pm 0.0003}$ & $\mathbf{0.8191}_{\pm 0.0023}$ \\
    & & Sim
    & $0.6965_{\pm 0.0002}$ & $0.6497_{\pm 0.0008}$ & $0.6084_{\pm 0.0004}$ & $\mathbf{0.7497}_{\pm 0.0002}$ & $\underline{0.7477}_{\pm 0.0002}$ \\
    & & SR$\times$Sim
    & $0.4693_{\pm 0.0002}$ & $0.4876_{\pm 0.0002}$ & $0.3767_{\pm 0.0006}$ & $\underline{0.5216}_{\pm 0.0001}$ & $\mathbf{0.6216}_{\pm 0.0016}$ \\
    \bottomrule
    \end{tabular}
    }
\end{table}

\begin{table}[!ht]
    \centering
    \scriptsize
    \setlength{\tabcolsep}{3.2pt}
    \renewcommand{\arraystretch}{1.08}
    \caption{
    \textbf{TOMG-Bench results with Gemma-3-12B-LoRA ($r=256$, $\alpha=512$).}
    Rows report SR, Sim, and per-sample $\mathrm{SR}\!\times\!\mathrm{Sim}$; cells are mean$\pm$std over generation seeds 42/43/44.
    }
    \label{tab:main_tomg_gemma12b}
    \resizebox{\textwidth}{!}{
    \begin{tabular}{ccc*{5}{c}}
    \toprule
    \makecell[c]{Task\\Type}
    & Task
    & Metric
    & \makecell[c]{SFT-SMILES}
    & \makecell[c]{SFT-Trace}
    & \makecell[c]{RePO}
    & \makecell[c]{SFT-SMILES\\+GRPO}
    & \makecell[c]{SFT-Trace\\+GRPO} \\
    \midrule

    \multirow{9}{*}{\makecell[c]{Property\\Optimization}}
    & \multirow{3}{*}{LogP}
    & SR
    & $0.8011_{\pm 0.0023}$ & $0.8398_{\pm 0.0042}$ & $0.6535_{\pm 0.0052}$ & $\underline{0.8418}_{\pm 0.0016}$ & $\mathbf{0.9485}_{\pm 0.0008}$ \\
    & & Sim
    & $0.7080_{\pm 0.0011}$ & $0.6554_{\pm 0.0032}$ & $0.6501_{\pm 0.0010}$ & $\mathbf{0.7718}_{\pm 0.0005}$ & $\underline{0.7204}_{\pm 0.0005}$ \\
    & & SR$\times$Sim
    & $0.5601_{\pm 0.0011}$ & $0.5542_{\pm 0.0043}$ & $0.4258_{\pm 0.0040}$ & $\underline{0.6472}_{\pm 0.0014}$ & $\mathbf{0.6916}_{\pm 0.0004}$ \\

    \cmidrule(lr){2-8}

    & \multirow{3}{*}{MR}
    & SR
    & $0.7115_{\pm 0.0019}$ & $0.7737_{\pm 0.0039}$ & $0.6519_{\pm 0.0081}$ & $\underline{0.7929}_{\pm 0.0010}$ & $\mathbf{0.8368}_{\pm 0.0020}$ \\
    & & Sim
    & $0.7203_{\pm 0.0004}$ & $0.6487_{\pm 0.0077}$ & $0.6530_{\pm 0.0017}$ & $\mathbf{0.7867}_{\pm 0.0004}$ & $\underline{0.7221}_{\pm 0.0018}$ \\
    & & SR$\times$Sim
    & $0.4999_{\pm 0.0011}$ & $0.5013_{\pm 0.0035}$ & $0.4261_{\pm 0.0024}$ & $\mathbf{0.6219}_{\pm 0.0009}$ & $\underline{0.6024}_{\pm 0.0013}$ \\

    \cmidrule(lr){2-8}

    & \multirow{3}{*}{QED}
    & SR
    & $0.5275_{\pm 0.0006}$ & $\underline{0.5436}_{\pm 0.0104}$ & $0.5095_{\pm 0.0034}$ & $0.4968_{\pm 0.0023}$ & $\mathbf{0.6594}_{\pm 0.0027}$ \\
    & & Sim
    & $0.7073_{\pm 0.0003}$ & $0.6498_{\pm 0.0009}$ & $0.6541_{\pm 0.0028}$ & $\mathbf{0.7940}_{\pm 0.0004}$ & $\underline{0.7156}_{\pm 0.0017}$ \\
    & & SR$\times$Sim
    & $0.3708_{\pm 0.0007}$ & $0.3565_{\pm 0.0086}$ & $0.3333_{\pm 0.0027}$ & $\underline{0.3931}_{\pm 0.0017}$ & $\mathbf{0.4869}_{\pm 0.0029}$ \\

    \midrule

    \multirow{9}{*}{\makecell[c]{Structure\\Optimization}}
    & \multirow{3}{*}{Add}
    & SR
    & $0.6343_{\pm 0.0017}$ & $\underline{0.6922}_{\pm 0.0019}$ & $0.6543_{\pm 0.0022}$ & $0.6741_{\pm 0.0010}$ & $\mathbf{0.7795}_{\pm 0.0017}$ \\
    & & Sim
    & $0.7007_{\pm 0.0004}$ & $0.6763_{\pm 0.0004}$ & $0.6282_{\pm 0.0020}$ & $\mathbf{0.7548}_{\pm 0.0002}$ & $\underline{0.7216}_{\pm 0.0014}$ \\
    & & SR$\times$Sim
    & $0.4433_{\pm 0.0016}$ & $0.4876_{\pm 0.0016}$ & $0.4468_{\pm 0.0020}$ & $\underline{0.5073}_{\pm 0.0007}$ & $\mathbf{0.5939}_{\pm 0.0012}$ \\

    \cmidrule(lr){2-8}

    & \multirow{3}{*}{Del}
    & SR
    & $0.6514_{\pm 0.0030}$ & $0.6530_{\pm 0.0024}$ & $0.5771_{\pm 0.0036}$ & $\underline{0.6910}_{\pm 0.0005}$ & $\mathbf{0.7488}_{\pm 0.0012}$ \\
    & & Sim
    & $0.6530_{\pm 0.0004}$ & $0.5935_{\pm 0.0004}$ & $0.5417_{\pm 0.0037}$ & $\mathbf{0.7038}_{\pm 0.0006}$ & $\underline{0.6697}_{\pm 0.0003}$ \\
    & & SR$\times$Sim
    & $0.4256_{\pm 0.0020}$ & $0.4204_{\pm 0.0013}$ & $0.3652_{\pm 0.0024}$ & $\underline{0.4857}_{\pm 0.0005}$ & $\mathbf{0.5178}_{\pm 0.0010}$ \\

    \cmidrule(lr){2-8}

    & \multirow{3}{*}{Sub}
    & SR
    & $0.6051_{\pm 0.0011}$ & $\underline{0.6863}_{\pm 0.0011}$ & $0.4097_{\pm 0.0030}$ & $\mathbf{0.7085}_{\pm 0.0008}$ & $0.6446_{\pm 0.0007}$ \\
    & & Sim
    & $\underline{0.7421}_{\pm 0.0001}$ & $0.7278_{\pm 0.0007}$ & $0.5951_{\pm 0.0025}$ & $\mathbf{0.7515}_{\pm 0.0002}$ & $0.7334_{\pm 0.0014}$ \\
    & & SR$\times$Sim
    & $0.4574_{\pm 0.0008}$ & $\underline{0.5145}_{\pm 0.0007}$ & $0.3011_{\pm 0.0020}$ & $\mathbf{0.5345}_{\pm 0.0005}$ & $0.4899_{\pm 0.0006}$ \\

    \midrule

    \multirow{3}{*}{\makecell[c]{All\\Tasks}}
    & \multirow{3}{*}{Avg}
    & SR
    & $0.6552_{\pm 0.0011}$ & $0.6981_{\pm 0.0016}$ & $0.5760_{\pm 0.0016}$ & $\underline{0.7008}_{\pm 0.0002}$ & $\mathbf{0.7696}_{\pm 0.0002}$ \\
    & & Sim
    & $0.7052_{\pm 0.0002}$ & $0.6586_{\pm 0.0015}$ & $0.6204_{\pm 0.0013}$ & $\mathbf{0.7605}_{\pm 0.0003}$ & $\underline{0.7138}_{\pm 0.0002}$ \\
    & & SR$\times$Sim
    & $0.4595_{\pm 0.0006}$ & $0.4724_{\pm 0.0021}$ & $0.3830_{\pm 0.0005}$ & $\underline{0.5316}_{\pm 0.0001}$ & $\mathbf{0.5637}_{\pm 0.0001}$ \\

    \bottomrule
    \end{tabular}
    }
\end{table}

\begin{table}[!ht]
    \centering
    \scriptsize
    \setlength{\tabcolsep}{3.2pt}
    \renewcommand{\arraystretch}{1.08}
    \caption{
    \textbf{TOMG-Bench results with Llama-3.1-8B-Instruct.}
    This full-fine-tuning run is a cross-backbone robustness check, not a Qwen
    scaling point. Rows report SR, Sim, and per-sample
    $\mathrm{SR}\!\times\!\mathrm{Sim}$; cells are mean$\pm$std over generation
    seeds 42/43/44.
    }
    \label{tab:main_tomg_llama8b}
    \resizebox{\textwidth}{!}{
    \begin{tabular}{ccc*{5}{c}}
    \toprule
    \makecell[c]{Task\\Type}
    & Task
    & Metric
    & \makecell[c]{SFT-SMILES}
    & \makecell[c]{SFT-Trace}
    & \makecell[c]{RePO}
    & \makecell[c]{SFT-SMILES\\+GRPO}
    & \makecell[c]{SFT-Trace\\+GRPO} \\
    \midrule

    \multirow{9}{*}{\makecell[c]{Property\\Optimization}}
    & \multirow{3}{*}{LogP}
    & SR
    & $0.7029_{\pm 0.0013}$ & $0.8313_{\pm 0.0058}$ & $0.6545_{\pm 0.0063}$ & $\underline{0.8640}_{\pm 0.0006}$ & $\mathbf{0.9105}_{\pm 0.0022}$ \\
    & & Sim
    & $0.6899_{\pm 0.0001}$ & $0.6422_{\pm 0.0037}$ & $0.5477_{\pm 0.0014}$ & $\mathbf{0.7529}_{\pm 0.0003}$ & $\underline{0.7243}_{\pm 0.0032}$ \\
    & & SR$\times$Sim
    & $0.4771_{\pm 0.0010}$ & $0.5446_{\pm 0.0021}$ & $0.3647_{\pm 0.0039}$ & $\underline{0.6494}_{\pm 0.0004}$ & $\mathbf{0.6725}_{\pm 0.0011}$ \\
    \cmidrule(lr){2-8}
    & \multirow{3}{*}{MR}
    & SR
    & $0.7004_{\pm 0.0012}$ & $\underline{0.7660}_{\pm 0.0029}$ & $0.7202_{\pm 0.0040}$ & $0.7075_{\pm 0.0019}$ & $\mathbf{0.8308}_{\pm 0.0013}$ \\
    & & Sim
    & $\underline{0.7236}_{\pm 0.0009}$ & $0.6171_{\pm 0.0060}$ & $0.5399_{\pm 0.0028}$ & $\mathbf{0.7846}_{\pm 0.0003}$ & $0.7162_{\pm 0.0009}$ \\
    & & SR$\times$Sim
    & $0.4844_{\pm 0.0008}$ & $0.4800_{\pm 0.0031}$ & $0.3869_{\pm 0.0032}$ & $\underline{0.5352}_{\pm 0.0013}$ & $\mathbf{0.5954}_{\pm 0.0007}$ \\
    \cmidrule(lr){2-8}
    & \multirow{3}{*}{QED}
    & SR
    & $0.4987_{\pm 0.0032}$ & $\underline{0.5553}_{\pm 0.0067}$ & $0.4975_{\pm 0.0038}$ & $0.5457_{\pm 0.0022}$ & $\mathbf{0.5658}_{\pm 0.0029}$ \\
    & & Sim
    & $0.6931_{\pm 0.0002}$ & $0.6312_{\pm 0.0046}$ & $0.5295_{\pm 0.0039}$ & $\mathbf{0.7659}_{\pm 0.0001}$ & $\underline{0.7288}_{\pm 0.0019}$ \\
    & & SR$\times$Sim
    & $0.3430_{\pm 0.0022}$ & $0.3619_{\pm 0.0065}$ & $0.2776_{\pm 0.0010}$ & $\underline{0.4167}_{\pm 0.0015}$ & $\mathbf{0.4217}_{\pm 0.0017}$ \\
    \midrule

    \multirow{9}{*}{\makecell[c]{Structure\\Optimization}}
    & \multirow{3}{*}{Add}
    & SR
    & $0.6151_{\pm 0.0016}$ & $\underline{0.6465}_{\pm 0.0008}$ & $0.5223_{\pm 0.0049}$ & $0.5243_{\pm 0.0012}$ & $\mathbf{0.6984}_{\pm 0.0006}$ \\
    & & Sim
    & $0.6907_{\pm 0.0008}$ & $0.6450_{\pm 0.0014}$ & $0.5467_{\pm 0.0012}$ & $\underline{0.7301}_{\pm 0.0003}$ & $\mathbf{0.7552}_{\pm 0.0004}$ \\
    & & SR$\times$Sim
    & $0.4301_{\pm 0.0011}$ & $\underline{0.4540}_{\pm 0.0002}$ & $0.3511_{\pm 0.0024}$ & $0.3940_{\pm 0.0009}$ & $\mathbf{0.5293}_{\pm 0.0006}$ \\
    \cmidrule(lr){2-8}
    & \multirow{3}{*}{Del}
    & SR
    & $\underline{0.6346}_{\pm 0.0014}$ & $0.6217_{\pm 0.0014}$ & $0.4266_{\pm 0.0024}$ & $0.5565_{\pm 0.0014}$ & $\mathbf{0.7459}_{\pm 0.0015}$ \\
    & & Sim
    & $0.6605_{\pm 0.0002}$ & $0.5607_{\pm 0.0010}$ & $0.4797_{\pm 0.0028}$ & $\mathbf{0.7213}_{\pm 0.0003}$ & $\underline{0.6761}_{\pm 0.0005}$ \\
    & & SR$\times$Sim
    & $\underline{0.4133}_{\pm 0.0010}$ & $0.4022_{\pm 0.0012}$ & $0.2702_{\pm 0.0017}$ & $0.3926_{\pm 0.0010}$ & $\mathbf{0.5194}_{\pm 0.0010}$ \\
    \cmidrule(lr){2-8}
    & \multirow{3}{*}{Sub}
    & SR
    & $0.6563_{\pm 0.0001}$ & $\underline{0.6885}_{\pm 0.0008}$ & $0.2943_{\pm 0.0057}$ & $0.4201_{\pm 0.0006}$ & $\mathbf{0.7665}_{\pm 0.0006}$ \\
    & & Sim
    & $\underline{0.7380}_{\pm 0.0002}$ & $0.7204_{\pm 0.0005}$ & $0.4868_{\pm 0.0009}$ & $\mathbf{0.7397}_{\pm 0.0002}$ & $0.7361_{\pm 0.0007}$ \\
    & & SR$\times$Sim
    & $0.4965_{\pm 0.0002}$ & $\underline{0.5157}_{\pm 0.0004}$ & $0.2128_{\pm 0.0036}$ & $0.3203_{\pm 0.0005}$ & $\mathbf{0.5787}_{\pm 0.0004}$ \\
    \midrule

    \multirow{3}{*}{\makecell[c]{All\\Tasks}}
    & \multirow{3}{*}{Avg}
    & SR
    & $0.6347_{\pm 0.0007}$ & $\underline{0.6849}_{\pm 0.0003}$ & $0.5192_{\pm 0.0018}$ & $0.6030_{\pm 0.0007}$ & $\mathbf{0.7530}_{\pm 0.0012}$ \\
    & & Sim
    & $0.6993_{\pm 0.0003}$ & $0.6361_{\pm 0.0016}$ & $0.5217_{\pm 0.0007}$ & $\mathbf{0.7491}_{\pm 0.0001}$ & $\underline{0.7228}_{\pm 0.0010}$ \\
    & & SR$\times$Sim
    & $0.4407_{\pm 0.0005}$ & $\underline{0.4597}_{\pm 0.0008}$ & $0.3106_{\pm 0.0015}$ & $0.4514_{\pm 0.0005}$ & $\mathbf{0.5528}_{\pm 0.0005}$ \\

    \bottomrule
    \end{tabular}
    }
\end{table}

\begin{table}[!ht]
    \centering
    \scriptsize
    \setlength{\tabcolsep}{2.8pt}
    \renewcommand{\arraystretch}{1.08}
    \caption{
    \textbf{MuMOInstruct multi-property optimization with Qwen3-1.7B.}
    BDP, BDQ, and BPQ jointly optimize three properties on seen and unseen
    instruction splits; \textsc{Avg} averages all six split--task cells. Cells
    are mean$\pm$std over generation seeds 42/43/44.
    }
    \label{tab:main_mumo_1p7b}
    \resizebox{\textwidth}{!}{
    \begin{tabular}{ccc*{5}{c}}
    \toprule
    \makecell[c]{Split}
    & Task
    & Metric
    & \makecell[c]{SFT-SMILES}
    & \makecell[c]{SFT-Trace}
    & \makecell[c]{RePO}
    & \makecell[c]{SFT-SMILES\\+GRPO}
    & \makecell[c]{SFT-Trace\\+GRPO} \\
    \midrule

    \multirow{9}{*}{\textsc{Seen}}
    & \multirow{3}{*}{BDP}
    & SR & $0.4920_{\pm 0.0053}$ & $0.4387_{\pm 0.0595}$ & $0.5373_{\pm 0.0031}$ & $\mathbf{0.7667}_{\pm 0.0081}$ & $\underline{0.6240}_{\pm 0.0122}$ \\
    & & Sim & $0.5750_{\pm 0.0095}$ & $\underline{0.5847}_{\pm 0.0823}$ & $\mathbf{0.6346}_{\pm 0.0045}$ & $0.3767_{\pm 0.0007}$ & $0.4667_{\pm 0.0108}$ \\
    & & SR$\times$Sim & $0.2514_{\pm 0.0014}$ & $0.2338_{\pm 0.0138}$ & $\mathbf{0.2881}_{\pm 0.0032}$ & $0.2642_{\pm 0.0036}$ & $\underline{0.2726}_{\pm 0.0027}$ \\
    \cmidrule(lr){2-8}
    & \multirow{3}{*}{BDQ}
    & SR & $0.2560_{\pm 0.0060}$ & $0.3220_{\pm 0.0120}$ & $0.3840_{\pm 0.0060}$ & $\underline{0.4420}_{\pm 0.0144}$ & $\mathbf{0.5493}_{\pm 0.0117}$ \\
    & & Sim & $\mathbf{0.6674}_{\pm 0.0107}$ & $0.5271_{\pm 0.0262}$ & $\underline{0.6423}_{\pm 0.0057}$ & $0.4910_{\pm 0.0053}$ & $0.4504_{\pm 0.0043}$ \\
    & & SR$\times$Sim & $0.1538_{\pm 0.0015}$ & $0.1476_{\pm 0.0040}$ & $\underline{0.2039}_{\pm 0.0039}$ & $0.1919_{\pm 0.0060}$ & $\mathbf{0.2311}_{\pm 0.0053}$ \\
    \cmidrule(lr){2-8}
    & \multirow{3}{*}{BPQ}
    & SR & $0.5040_{\pm 0.0053}$ & $0.4887_{\pm 0.0064}$ & $0.5887_{\pm 0.0042}$ & $\mathbf{0.8873}_{\pm 0.0012}$ & $\underline{0.7547}_{\pm 0.0103}$ \\
    & & Sim & $\underline{0.5990}_{\pm 0.0027}$ & $0.5539_{\pm 0.0529}$ & $\mathbf{0.6003}_{\pm 0.0043}$ & $0.2656_{\pm 0.0088}$ & $0.4679_{\pm 0.0042}$ \\
    & & SR$\times$Sim & $0.2838_{\pm 0.0016}$ & $0.2578_{\pm 0.0231}$ & $\underline{0.3134}_{\pm 0.0033}$ & $0.2164_{\pm 0.0078}$ & $\mathbf{0.3421}_{\pm 0.0052}$ \\

    \midrule

    \multirow{9}{*}{\textsc{Unseen}}
    & \multirow{3}{*}{BDP}
    & SR & $0.5033_{\pm 0.0031}$ & $0.4707_{\pm 0.0081}$ & $0.5180_{\pm 0.0072}$ & $\mathbf{0.7727}_{\pm 0.0031}$ & $\underline{0.6153}_{\pm 0.0081}$ \\
    & & Sim & $\underline{0.5685}_{\pm 0.0064}$ & $0.5539_{\pm 0.0480}$ & $\mathbf{0.6371}_{\pm 0.0083}$ & $0.3743_{\pm 0.0017}$ & $0.4743_{\pm 0.0115}$ \\
    & & SR$\times$Sim & $0.2545_{\pm 0.0044}$ & $0.2425_{\pm 0.0084}$ & $\mathbf{0.2728}_{\pm 0.0077}$ & $0.2615_{\pm 0.0038}$ & $\underline{0.2686}_{\pm 0.0043}$ \\
    \cmidrule(lr){2-8}
    & \multirow{3}{*}{BDQ}
    & SR & $0.2547_{\pm 0.0042}$ & $0.3207_{\pm 0.0293}$ & $0.3907_{\pm 0.0110}$ & $\underline{0.4400}_{\pm 0.0122}$ & $\mathbf{0.5393}_{\pm 0.0042}$ \\
    & & Sim & $\mathbf{0.6751}_{\pm 0.0063}$ & $0.5342_{\pm 0.0274}$ & $\underline{0.6403}_{\pm 0.0025}$ & $0.4880_{\pm 0.0027}$ & $0.4569_{\pm 0.0047}$ \\
    & & SR$\times$Sim & $0.1467_{\pm 0.0023}$ & $0.1580_{\pm 0.0175}$ & $\underline{0.2083}_{\pm 0.0043}$ & $0.1872_{\pm 0.0038}$ & $\mathbf{0.2323}_{\pm 0.0054}$ \\
    \cmidrule(lr){2-8}
    & \multirow{3}{*}{BPQ}
    & SR & $0.4967_{\pm 0.0145}$ & $0.5127_{\pm 0.0231}$ & $0.5720_{\pm 0.0092}$ & $\mathbf{0.8993}_{\pm 0.0042}$ & $\underline{0.7560}_{\pm 0.0072}$ \\
    & & Sim & $\underline{0.5906}_{\pm 0.0034}$ & $0.5496_{\pm 0.0666}$ & $\mathbf{0.6188}_{\pm 0.0054}$ & $0.2546_{\pm 0.0071}$ & $0.4733_{\pm 0.0035}$ \\
    & & SR$\times$Sim & $0.2734_{\pm 0.0080}$ & $0.2710_{\pm 0.0268}$ & $\underline{0.3039}_{\pm 0.0064}$ & $0.2109_{\pm 0.0047}$ & $\mathbf{0.3477}_{\pm 0.0046}$ \\

    \midrule

    \multirow{3}{*}{\textsc{Avg}}
    & & SR & $0.4178_{\pm 0.0027}$ & $0.4256_{\pm 0.0175}$ & $0.4984_{\pm 0.0032}$ & $\mathbf{0.7013}_{\pm 0.0052}$ & $\underline{0.6398}_{\pm 0.0022}$ \\
    & & Sim & $\underline{0.6126}_{\pm 0.0026}$ & $0.5505_{\pm 0.0328}$ & $\mathbf{0.6289}_{\pm 0.0014}$ & $0.3750_{\pm 0.0027}$ & $0.4649_{\pm 0.0037}$ \\
    & & SR$\times$Sim & $0.2273_{\pm 0.0019}$ & $0.2185_{\pm 0.0047}$ & $\underline{0.2651}_{\pm 0.0034}$ & $0.2220_{\pm 0.0033}$ & $\mathbf{0.2824}_{\pm 0.0030}$ \\

    \bottomrule
    \end{tabular}
    }
\end{table}

\begin{table}[!ht]
    \centering
    \scriptsize
    \setlength{\tabcolsep}{3.2pt}
    \renewcommand{\arraystretch}{1.08}
    \caption{
    \textbf{Generalization to TDC-PairMolGen with Qwen3-1.7B.}
    Rows report SR, Sim, and per-sample
    SR$\times$Sim for diffuse single-property redesigns; formatting follows
    \Cref{tab:main_tomg_1p7b}.
    }
    \label{tab:main_tdc_1p7b}
    \resizebox{\textwidth}{!}{
    \begin{tabular}{ccc*{5}{c}}
    \toprule
    \makecell[c]{Task\\Type} & Task & Metric
    & \makecell[c]{SFT-SMILES}
    & \makecell[c]{SFT-\\Trace}
    & \makecell[c]{RePO}
    & \makecell[c]{SFT-SMILES\\$+$GRPO}
    & \makecell[c]{SFT-Trace\\$+$GRPO} \\
    \midrule
    \multirow{9}{*}{\makecell[c]{Property\\Redesign}}
    & \multirow{3}{*}{QED}
    & SR
    & $\mathbf{0.8627}_{\pm 0.0034}$ & $0.8013_{\pm 0.0159}$ & $\underline{0.8320}_{\pm 0.0071}$ & $0.7780_{\pm 0.0016}$ & $0.8313_{\pm 0.0057}$ \\
    & & Sim
    & $0.4436_{\pm 0.0070}$ & $0.4240_{\pm 0.0030}$ & $0.5159_{\pm 0.0029}$ & $\mathbf{0.7006}_{\pm 0.0017}$ & $\underline{0.6728}_{\pm 0.0024}$ \\
    & & SR$\times$Sim
    & $0.3778_{\pm 0.0050}$ & $0.3326_{\pm 0.0063}$ & $0.4052_{\pm 0.0083}$ & $\underline{0.5475}_{\pm 0.0005}$ & $\mathbf{0.5552}_{\pm 0.0021}$ \\
    \cmidrule(lr){2-8}
    & \multirow{3}{*}{DRD2}
    & SR
    & $0.8947_{\pm 0.0052}$ & $0.8813_{\pm 0.0148}$ & $\mathbf{0.9453}_{\pm 0.0034}$ & $0.8407_{\pm 0.0034}$ & $\underline{0.9340}_{\pm 0.0043}$ \\
    & & Sim
    & $0.3863_{\pm 0.0017}$ & $0.3496_{\pm 0.0012}$ & $0.3549_{\pm 0.0031}$ & $\mathbf{0.8364}_{\pm 0.0001}$ & $\underline{0.8247}_{\pm 0.0008}$ \\
    & & SR$\times$Sim
    & $0.3433_{\pm 0.0027}$ & $0.3036_{\pm 0.0048}$ & $0.3221_{\pm 0.0007}$ & $\underline{0.6981}_{\pm 0.0026}$ & $\mathbf{0.7728}_{\pm 0.0041}$ \\
    \cmidrule(lr){2-8}
    & \multirow{3}{*}{LogP}
    & SR
    & $\underline{0.9173}_{\pm 0.0034}$ & $0.8620_{\pm 0.0147}$ & $0.8880_{\pm 0.0099}$ & $0.8933_{\pm 0.0019}$ & $\mathbf{0.9427}_{\pm 0.0009}$ \\
    & & Sim
    & $0.4445_{\pm 0.0033}$ & $0.4162_{\pm 0.0053}$ & $0.4641_{\pm 0.0013}$ & $\mathbf{0.8010}_{\pm 0.0003}$ & $\underline{0.7825}_{\pm 0.0003}$ \\
    & & SR$\times$Sim
    & $0.4004_{\pm 0.0018}$ & $0.3562_{\pm 0.0055}$ & $0.3894_{\pm 0.0070}$ & $\underline{0.7165}_{\pm 0.0014}$ & $\mathbf{0.7379}_{\pm 0.0010}$ \\
    \midrule
    \multirow{3}{*}{\makecell[c]{All\\Tasks}}
    & \multirow{3}{*}{Avg}
    & SR
    & $\underline{0.8916}_{\pm 0.0037}$ & $0.8482_{\pm 0.0064}$ & $0.8884_{\pm 0.0031}$ & $0.8373_{\pm 0.0005}$ & $\mathbf{0.9027}_{\pm 0.0014}$ \\
    & & Sim
    & $0.4248_{\pm 0.0025}$ & $0.3966_{\pm 0.0028}$ & $0.4450_{\pm 0.0002}$ & $\mathbf{0.7793}_{\pm 0.0005}$ & $\underline{0.7600}_{\pm 0.0009}$ \\
    & & SR$\times$Sim
    & $0.3738_{\pm 0.0007}$ & $0.3308_{\pm 0.0013}$ & $0.3722_{\pm 0.0014}$ & $\underline{0.6541}_{\pm 0.0005}$ & $\mathbf{0.6886}_{\pm 0.0004}$ \\
    \bottomrule
    \end{tabular}
    }
\end{table}

\end{document}